\pdfoutput=1

\documentclass[10pt,twocolumn,letterpaper]{article}

\usepackage[pagenumbers]{cvpr} %

\usepackage{xspace}

\newcommand{\method}{Revelio\xspace}

\newcommand{\klein}{Klein-9B\xspace}
\newcommand{\kontext}{Kontext\xspace}
\newcommand{\editanything}{EditAnything\xspace}
\newcommand{\ltx}{LTX-2\xspace}

\newcommand{\txt}{\bc}                                  %
\newcommand{\xout}{\bx}                                 %
\newcommand{\xref}{\by}                                 %
\newcommand{\xreflow}{\by^{\downarrow}}                 %
\newcommand{\xrefmix}{\by^{\mathrm{mix}}}               %
\newcommand{\noise}{\boldsymbol{\epsilon}}              %
\newcommand{\noiselow}{\boldsymbol{\epsilon}^{\downarrow}} %
\newcommand{\vel}{\bv}                                  %
\newcommand{\dit}{\bv_{\theta}}                         %
\newcommand{\mapnet}{g_{\phi}}                          %
\newcommand{\sparsenet}{\bv_{\psi}}                     %
\newcommand{\emap}{\mathbf{m}}                          %
\newcommand{\emaphat}{\hat{\mathbf{m}}}                 %
\newcommand{\activeset}{\mathcal{A}}                       %
\newcommand{\ntxt}{T_\mathrm{text}}                                 %
\newcommand{\nimg}{T_\mathrm{ref}}                                 %
\newcommand{\cat}[1]{\left[#1\right]}                   %
\newcommand{\BCE}{\operatorname{BCE}}

\definecolor{cvprblue}{rgb}{0.21,0.49,0.74}
\usepackage[pagebackref,breaklinks,colorlinks,allcolors=cvprblue]{hyperref}

\usepackage{lipsum}
\usepackage{float}
\usepackage{tikz}
\usepackage{graphicx}  
\usepackage{rotating}  
\usepackage{multirow}  
\usepackage{array}   
\usepackage{amsmath}
\usepackage{bm}
\usepackage{xcolor}
\usepackage{makecell}
\usepackage{stfloats}
\usepackage{algorithm}
\usepackage{algpseudocode}
\usepackage{booktabs}
\usepackage{xspace}

\newcommand{\multiTurnSpeedup}{2.6$\times$\xspace}  %
\newcommand{\multiTurnTokenPct}{35\xspace}  %
\newcommand{\oursSpeedupMax}{3.9$\times$\xspace}  %
\newcommand{\oursSpeedupMin}{2.8\xspace}  %
\newcommand{\vidClipsFine}{3{,}200\xspace}  %
\newcommand{\vidClipsFirst}{1{,}000\xspace}  %
\newcommand{\vidClipsPool}{800\xspace}  %
\newcommand{\presSuccessKlein}{666\xspace}  %
\newcommand{\presSuccessKontext}{365\xspace}  %

\newcommand{\suppref}[1]{Appendix~\ref{#1}}
\newcommand{\supprefs}[2]{Appendices~\ref{#1} and~\ref{#2}}
\newcommand{\supptabref}[1]{Tab.~\ref{#1}}

\def\confName{CVPR}
\def\confYear{2027}

\title{\textit{Fantastic Tokens and Where to Edit Them}:\\
Fast, Faithful Editing with Sparse Edit Maps}

\author{
    Chih-Hao Lin$^{1}$ \quad Jin Huang$^{2\dagger}$ \quad Haoxiang Li$^{2*}$ \quad Shenlong Wang$^{1}$ \\
    $^{1}$University of Illinois Urbana-Champaign \quad $^{2}$Pixocial \\[0.5em]
    \large{\href{https://chih-hao-lin.github.io/revelio-page/}{Project Website}}
}

\makeatletter
\patchcmd{\@maketitle}{\vskip .375in}{\vskip .1in}{}{}
\patchcmd{\endabstract}{\vspace*{12pt}}{\vspace{12pt}}{}{}
\makeatother

\begin{document}

\newcommand{\todocite}[1]{\textcolor{blue}{Citation needed []}}
\newcommand{\shenlongsay}[1]{\textcolor{blue}{[{\it Shenlong: #1}]}}
\newcommand{\jiabin}[1]{\textcolor{cyan}{[{\it Jia-Bin: #1}]}}

\newcommand{\mfigure}[2]{\includegraphics[width=#1\linewidth]{#2}}
\newcommand{\mpage}[2]
{
\begin{minipage}{#1\linewidth}\centering
#2
\end{minipage}
}

\newcolumntype{L}[1]{>{\raggedright\let\newline\\\arraybackslash\hspace{0pt}}m{#1}}
\newcolumntype{C}[1]{>{\centering\let\newline\\\arraybackslash\hspace{0pt}}m{#1}}
\newcolumntype{R}[1]{>{\raggedleft\let\newline\\\arraybackslash\hspace{0pt}}m{#1}}

\newcommand{\xpar}[1]{\noindent\textbf{#1}\ \ }
\newcommand{\vpar}[1]{\vspace{3mm}\noindent\textbf{#1}\ \ }

\newcommand{\ignorethis}[1]{}
\newcommand{\norm}[1]{\lVert#1\rVert}
\newcommand{\fcseven}{$\mbox{fc}_7$}

\newcommand{\topic}[1]
{
\vspace{1mm}\noindent\textbf{#1}
}

\def\naive{na\"{\i}ve\xspace}
\def\Naive{Na\"{\i}ve\xspace}

\makeatletter
\DeclareRobustCommand\onedot{\futurelet\@let@token\@onedot}
\def\@onedot{\ifx\@let@token.\else.\null\fi\xspace}

\def\iid{\emph{i.i.d}\onedot}
\def\eg{\emph{e.g}\onedot} \def\Eg{\emph{E.g}\onedot}
\def\ie{\emph{i.e}\onedot} \def\Ie{\emph{I.e}\onedot}
\def\cf{\emph{c.f}\onedot} \def\Cf{\emph{C.f}\onedot}
\def\etc{\emph{etc}\onedot} \def\vs{\emph{vs}\onedot}
\def\wrt{w.r.t\onedot} \def\dof{d.o.f\onedot}
\def\etal{et al\onedot}
\makeatother

\definecolor{citecolor}{RGB}{34,139,34}
\definecolor{mydarkblue}{rgb}{0,0.08,1}
\definecolor{mydarkgreen}{rgb}{0.02,0.6,0.02}
\definecolor{mydarkred}{rgb}{0.8,0.02,0.02}
\definecolor{mydarkorange}{rgb}{0.40,0.2,0.02}
\definecolor{mypurple}{RGB}{111,0,255}
\definecolor{myred}{rgb}{1.0,0.0,0.0}
\definecolor{mygold}{rgb}{0.75,0.6,0.12}
\definecolor{myblue}{rgb}{0,0.2,0.8}
\definecolor{mydarkgray}{rgb}{0.66,0.66,0.66}

\newcommand{\myparagraph}[1]{\vspace{-6pt}\paragraph{#1}}

\newcommand{\bbR}{{\mathbb{R}}}
\newcommand{\bK}{\mathbf{K}}
\newcommand{\bX}{\mathbf{X}}
\newcommand{\bY}{\mathbf{Y}}
\newcommand{\bk}{\mathbf{k}}
\newcommand{\bx}{\mathbf{x}}
\newcommand{\by}{\mathbf{y}}
\newcommand{\bhy}{\hat{\mathbf{y}}}
\newcommand{\bty}{\tilde{\mathbf{y}}}
\newcommand{\bG}{\mathbf{G}}
\newcommand{\bI}{\mathbf{I}}
\newcommand{\bg}{\mathbf{g}}
\newcommand{\bS}{\mathbf{S}}
\newcommand{\bs}{\mathbf{s}}
\newcommand{\bM}{\mathbf{M}}
\newcommand{\bw}{\mathbf{w}}
\newcommand{\eye}{\mathbf{I}}
\newcommand{\bU}{\mathbf{U}}
\newcommand{\bV}{\mathbf{V}}
\newcommand{\bW}{\mathbf{W}}
\newcommand{\bn}{\mathbf{n}}
\newcommand{\bv}{\mathbf{v}}
\newcommand{\bq}{\mathbf{q}}
\newcommand{\bR}{\mathbf{R}}
\newcommand{\bi}{\mathbf{i}}
\newcommand{\bj}{\mathbf{j}}
\newcommand{\bp}{\mathbf{p}}
\newcommand{\bt}{\mathbf{t}}
\newcommand{\bJ}{\mathbf{J}}
\newcommand{\bu}{\mathbf{u}}
\newcommand{\bB}{\mathbf{B}}
\newcommand{\bD}{\mathbf{D}}
\newcommand{\bz}{\mathbf{z}}
\newcommand{\bP}{\mathbf{P}}
\newcommand{\bC}{\mathbf{C}}
\newcommand{\bA}{\mathbf{A}}
\newcommand{\bZ}{\mathbf{Z}}
\newcommand{\bff}{\mathbf{f}}
\newcommand{\bF}{\mathbf{F}}
\newcommand{\bo}{\mathbf{o}}
\newcommand{\bc}{\mathbf{c}}
\newcommand{\bT}{\mathbf{T}}
\newcommand{\bQ}{\mathbf{Q}}
\newcommand{\bL}{\mathbf{L}}
\newcommand{\bl}{\mathbf{l}}
\newcommand{\ba}{\mathbf{a}}
\newcommand{\bE}{\mathbf{E}}
\newcommand{\be}{\mathbf{e}}
\newcommand{\bH}{\mathbf{H}}
\newcommand{\bd}{\mathbf{d}}
\newcommand{\br}{\mathbf{r}}
\newcommand{\bb}{\mathbf{b}}
\newcommand{\bh}{\mathbf{h}}

\newcommand{\btheta}{\bm{\theta}}
\newcommand{\bhh}{\hat{\mathbf{h}}}
\newcommand{\ci}{{\cal I}}
\newcommand{\ct}{{\cal T}}
\newcommand{\co}{{\cal O}}
\newcommand{\ck}{{\cal K}}
\newcommand{\cu}{{\cal U}}
\newcommand{\cS}{{\cal S}}
\newcommand{\cQ}{{\cal Q}}
\newcommand{\cT}{{\cal S}}
\newcommand{\cC}{{\cal C}}
\newcommand{\cE}{{\cal E}}
\newcommand{\cF}{{\cal F}}
\newcommand{\cL}{{\cal L}}
\newcommand{\X}{{\cal{X}}}
\newcommand{\Y}{{\cal Y}}
\newcommand{\cH}{{\cal H}}
\newcommand{\cP}{{\cal P}}
\newcommand{\cN}{{\cal N}}
\newcommand{\cU}{{\cal U}}
\newcommand{\cV}{{\cal V}}
\newcommand{\cX}{{\cal X}}
\newcommand{\cY}{{\cal Y}}
\newcommand{\graph}{{\cal H}}
\newcommand{\bayes}{{\cal B}}
\newcommand{\cx}{{\cal X}}
\newcommand{\cg}{{\cal G}}
\newcommand{\cm}{{\cal M}}
\newcommand{\cM}{{\cal M}}
\newcommand{\cG}{{\cal G}}
\newcommand{\cR}{\cal{R}}
\newcommand{\R}{\cal{R}}
\newcommand{\eig}{\mathrm{eig}}

\newcommand{\bbS}{\mathbb{S}}

\newcommand{\D}{{\cal D}}
\newcommand{\bfp}{{\bf p}}
\newcommand{\bfd}{{\bf d}}

\newcommand{\cv}{{\cal V}}
\newcommand{\ce}{{\cal E}}
\newcommand{\cy}{{\cal Y}}
\newcommand{\cz}{{\cal Z}}
\newcommand{\cb}{{\cal B}}
\newcommand{\cq}{{\cal Q}}
\newcommand{\cd}{{\cal D}}
\newcommand{\bcf}{{\cal F}}
\newcommand{\cI}{\mathcal{I}}

\newcommand{\ut}{^{(t)}}
\newcommand{\up}{^{(t-1)}}

\newcommand{\bpi}{\boldsymbol{\pi}}
\newcommand{\bphi}{\boldsymbol{\phi}}
\newcommand{\bPhi}{\boldsymbol{\Phi}}
\newcommand{\bmu}{\boldsymbol{\mu}}
\newcommand{\bSigma}{\boldsymbol{\Sigma}}
\newcommand{\bGamma}{\boldsymbol{\Gamma}}
\newcommand{\bbeta}{\boldsymbol{\beta}}
\newcommand{\bomega}{\boldsymbol{\omega}}
\newcommand{\blambda}{\boldsymbol{\lambda}}
\newcommand{\bkappa}{\boldsymbol{\kappa}}
\newcommand{\btau}{\boldsymbol{\tau}}
\newcommand{\balpha}{\boldsymbol{\alpha}}
\def\bgamma{\boldsymbol\gamma}

\newcommand{\prox}{{\mathrm{prox}}}

\newcommand{\pardev}[2]{\frac{\partial #1}{\partial #2}}
\newcommand{\dev}[2]{\frac{d #1}{d #2}}
\newcommand{\dw}{\delta\bw}
\newcommand{\lab}{\mathcal{L}}
\newcommand{\unlab}{\mathcal{U}}
\newcommand{\ind}{1{\hskip -2.5 pt}\hbox{I}}
\newcommand{\ff}[2]{   \cf_{\prec (#1 \rightarrow #2)}}
\newcommand{\vv}[2]{   \cv_{\prec (#1 \rightarrow #2)}}
\newcommand{\dd}[2]{   \delta_{#1 \rightarrow #2}}
\newcommand{\ld}[2]{   \lambda_{#1 \rightarrow #2}}
\newcommand{\en}[2]{  \bD(#1|| #2)}
\newcommand{\ex}[3]{  \bE_{#1 \sim #2}\left[ #3\right]} 
\newcommand{\exd}[2]{  \bE_{#1 }\left[ #2\right]}

\newcommand{\se}[1]{\mathfrak{se}(#1)}
\newcommand{\SE}[1]{\mathbb{SE}(#1)}
\newcommand{\so}[1]{\mathfrak{so}(#1)}
\newcommand{\SO}[1]{\mathbb{SO}(#1)}

\newcommand{\poselow}{\xi}
\newcommand{\pose}{\bm{\poselow}}
\newcommand{\linpose}{\pose^\ell}
\newcommand{\cbpose}{\pose^c}
\newcommand{\rateparam}{v_i}
\newcommand{\bapose}{\bm{\poselow}_i}
\newcommand{\trackingpose}{\bm{\poselow}}
\newcommand{\rotlow}{\omega}
\newcommand{\rot}{\bm{\rotlow}}
\newcommand{\translow}{v}
\newcommand{\trans}{\bm{\translow}}
\newcommand{\hnorm}[1]{\left\lVert#1\right\rVert_{\gamma}}
\newcommand{\lnorm}[1]{\left\lVert#1\right\rVert}
\newcommand{\barate}{v_i}
\newcommand{\trackingrate}{v}
\newcommand{\imgpt}{\mathbf{u}_{i,k,j}}
\newcommand{\mappt}{\mathbf{X}_{j}}
\newcommand{\timet}[1]{\bar{t}_{#1}}
\newcommand{\mf}[1]{\text{MF}_{#1}}
\newcommand{\kmf}[1]{\text{KMF}_{#1}}
\newcommand{\Exp}{\text{Exp}}
\newcommand{\Log}{\text{Log}}

\newcommand{\shiftleft}[2]{\makebox[0pt][r]{\makebox[#1][l]{#2}}}
\newcommand{\shiftright}[2]{\makebox[#1][r]{\makebox[0pt][l]{#2}}}
\twocolumn[{%
    \renewcommand\twocolumn[1][]{#1}%
    \maketitle  
    \begin{center}
        \centering
        \vspace{-10mm}
        \includegraphics[width=0.96\linewidth]{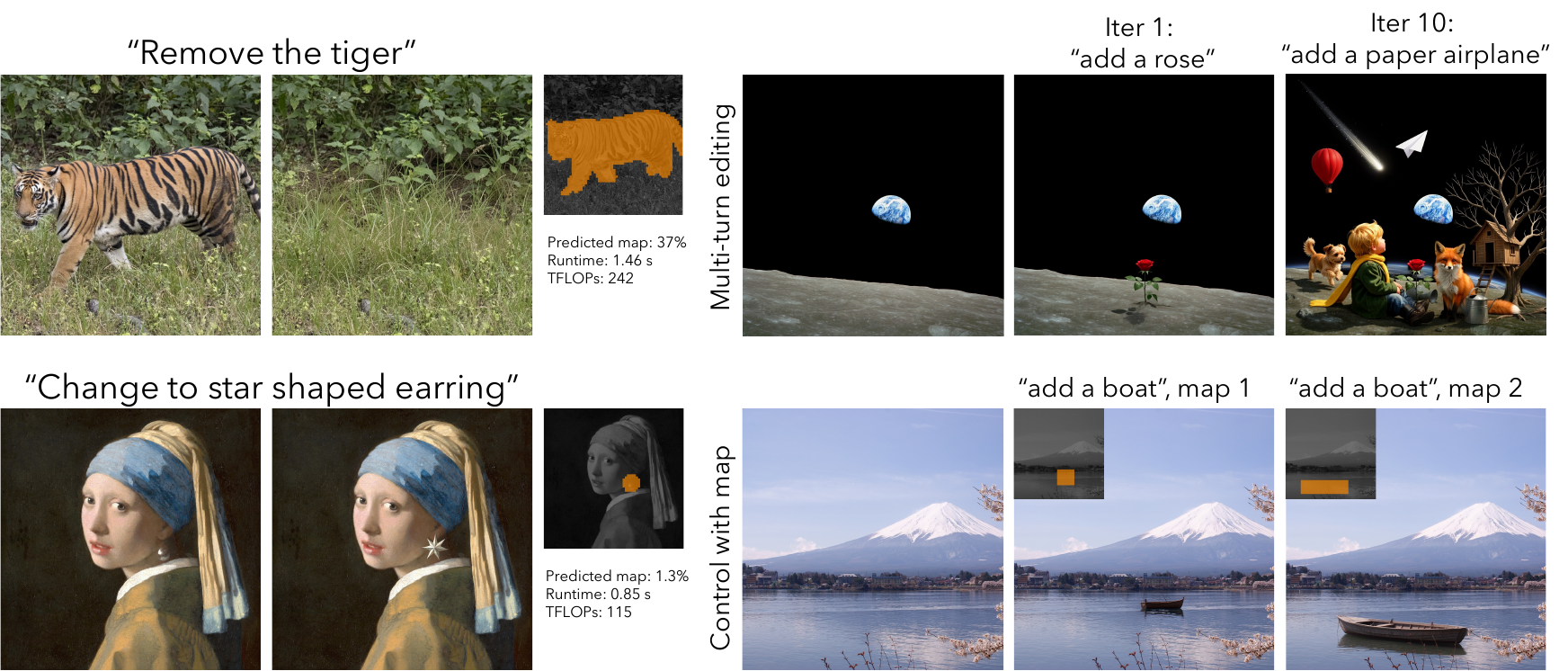}
        \captionof{figure}{Given an image/video and editing instruction, \method first predicts an edit map indicating ``where to edit'' (orange region), and precisely edits the specified regions.
        The smaller the region is, the faster the edit performs, and the better the original input is preserved. 
        The precise editing enables multi-turn editing without quality degradation, and controllable editing by relocating and resizing the edit maps.
        }
        \label{fig:teaser}
    \end{center}
    
}]

{\renewcommand{\thefootnote}{$\dagger$}\footnotetext{Now at Zeromatter. \quad $^*$Now at Inspiren.}}

\begin{abstract}
    Image and video editors regenerate every token, even for a local edit, so unedited content drifts and every edit pays the cost of a whole new image.
    We find that a local edit lives in a few latent tokens: pasting only these tokens into the input latent preserves the edit and leaves everything else intact.
    Inspired by this, we present \method, which edits only the tokens that should change.
    A map predictor, repurposed from the editing diffusion transformer, predicts a sparse edit map in a single forward step, and a sparse editor, fine-tuned from the same model, denoises only the marked tokens and copies the rest from the input.
    Unedited tokens are thus kept exactly, and compute follows the edit.
    Experiments on few-step and many-step image editors and a video editor show high-quality edits with \oursSpeedupMin to \oursSpeedupMax less diffusion transformer compute, more than prior region-skipping methods and superior content preservation. 
    The method further enables map-guided editing and drift-free multi-turn editing.
\end{abstract}

\section{Introduction}
\label{sec:intro}

You want to try a Halloween costume, so you ask an editing model to put you in a vampire cape. 
The cape looks great, but the face is no longer exactly yours.
You try again, and again, and wait each time.
The cause is simple: today's diffusion-based editors~\cite{rombach2022high, peebles2023scalable, labs2025flux, flux-2-2025, wu2025qwen, liu2025step1x, brooks2023instructpix2pix} regenerate everything, even when the edit is supposed to be local.
They repaint your face just to add a cape, and they pay the full cost of a new image every time. It is how they are all built.
An editor encodes the input into latent tokens.
It then denoises a full set of output tokens from noise~\cite{song2020denoising, ho2020denoising, lipman2022flow, liu2022flow} and decodes them.
Every output token is regenerated, whether the edit needs it or not.
Nothing keeps the unedited content unchanged.
And the compute does not depend on the size of the edit.

\begin{figure}[t]
    \centering
    \setlength{\tabcolsep}{0.5pt}
    \renewcommand{\arraystretch}{0.5}
    \begin{tabular}{cccc}
    \scriptsize Input &
    \scriptsize Base edit &
    \scriptsize Latent diff. &
    \scriptsize RGB diff. \\[1pt]
    \frame{\includegraphics[width=0.245\columnwidth]{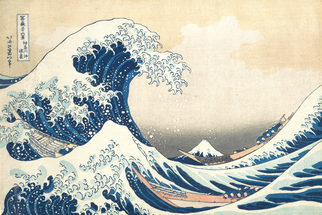}} &
    \frame{\includegraphics[width=0.245\columnwidth]{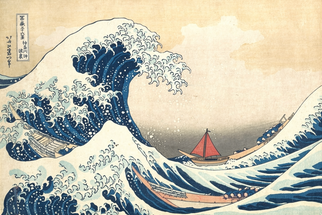}} &
    \frame{\includegraphics[width=0.245\columnwidth]{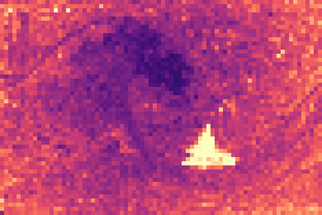}} &
    \frame{\includegraphics[width=0.245\columnwidth]{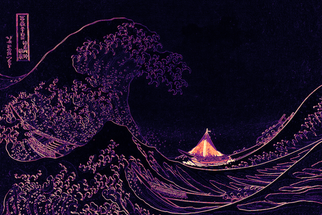}} \\[1pt]
    \scriptsize Mask &
    \scriptsize Latent paste &
    \scriptsize Latent diff. &
    \scriptsize RGB diff. \\[1pt]
    \frame{\includegraphics[width=0.245\columnwidth]{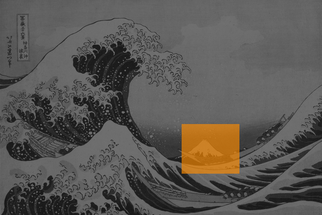}} &
    \frame{\includegraphics[width=0.245\columnwidth]{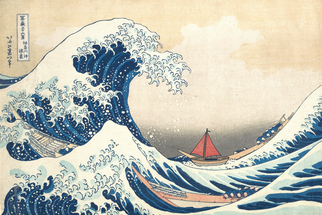}} &
    \frame{\includegraphics[width=0.245\columnwidth]{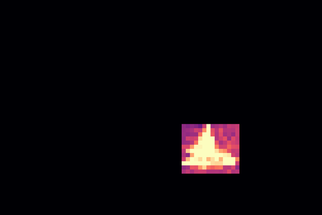}} &
    \frame{\includegraphics[width=0.245\columnwidth]{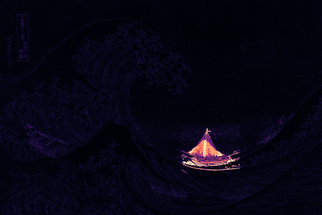}} \\
    \end{tabular}
    \caption{\textbf{Locality in latent editing.} 
    Instruction: ``Add a small red sailboat on the wave''. 
    The base model~\cite{flux-2-2025} regenerates every token, so it also changes the unedited regions (the whole image is slightly shifted). 
    Pasting only the tokens inside the rectangle (orange) from its output into the input latent and decoding keeps the edit, 
    while better preserving unedited regions of the input. 
    Latent diff.: per-token latent difference to the input; RGB diff.: per-pixel RGB difference to the input. 
    Mask: the pasted rectangle. 
    }
    \label{fig:motive}
\end{figure}

So we ask a simple question: {can we edit locally instead?}
We run a simple experiment in Fig.~\ref{fig:motive}. 
For an insertion task, the base Flux editor~\cite{flux-2-2025} changes tokens and pixels everywhere.
We paste only the edited tokens around the desired edit region into the input latent and decode.
Surprisingly, this just works.
The edit is intact, every other token is exactly the input's, and pixels outside the edit region are almost untouched.
This suggests {a local image edit could live in a few local latent tokens.}
It points to a different kind of editor: one that changes only the tokens that should change and copies the rest.
Preservation becomes a guarantee in latent space.

Success here will bring great value in practice: exact identity preservation in portrait and character editing, guaranteed fidelity for safety-critical driving simulation, and fast, drift-free multi-turn visual effects editing, since compute scales with the edit region rather than the image.
But the paste experiment is only an oracle.
Turning it into a method raises two questions:
\textbf{(1) Where to edit?}
The model must cheaply find the tokens that will change \emph{before} editing, including where new content, such as the cape, will appear.
\textbf{(2) How to edit only there?}
The model must generate the edited tokens without regenerating the rest.

Most methods answer neither question: standard editors~\cite{labs2025flux, wu2025qwen, liu2025step1x} regenerate every token.
Generative fill tools~\cite{adobe2023generativefill, avrahami2022blended} blend the result into the input in RGB under a user mask.
They preserve the background but save no compute, and they can leave seams.
Spatially sparse editors~\cite{li2022efficient, nitzan2024lazy, yan2025eedit, kahatapitiya2024object, litman2026editctrl} save compute but still need a given mask, which cannot mark where new content, such as the cape, will appear.
Region-skipping methods~\cite{chen2025regione, qin2026spotedit} find the region automatically. But they need several full denoising passes to find it, and their stale cached features hurt preservation or edit quality.
No prior method locates the edit automatically, keeps unedited tokens exactly, \emph{and} saves compute without losing quality.

In this work, we present \method, which answers both questions. At its core are two new components for diffusion-based image and video editing.
\textbf{Edit map prediction.}
We repurpose the editing DiT~\cite{peebles2023scalable} as a map predictor.
In a single forward step, it predicts which tokens the edit will change.
\textbf{Sparse editing.}
A sparse editor, fine-tuned from the same DiT, denoises only these tokens.
The remaining tokens never enter the network, as either input or output.
They are copied directly from the input.
Together, the two modules make compute follow the edit and keep unedited regions exact by construction.

We apply \method to various image editors~\cite{flux-2-2025, labs2025flux} and to a video editor~\cite{dosanjos2026editanything, hacohen2026ltx}.
Across public benchmarks~\cite{ye2026imgedit, labs2025flux, bai2026scaling}, it produces high-quality edits.
It also cuts DiT compute by \oursSpeedupMin{}--\oursSpeedupMax, more than prior region-skipping methods, and preserves unedited content better (see \supptabref{tab:pres_magicbrush}).
The predicted map also enables map-guided editing and multi-turn editing without drift.

Our contributions are:
\begin{itemize}
    \item We find that local edits live in a few latent tokens, enabling editors that regenerate only what changes.
    \item We repurpose a generative editor to predict its own edit map in a single forward pass.
    \item We present the first editor with both guaranteed preservation and edit-proportional compute, general across various image and video models.
\end{itemize}

\section{Related Works}
\label{sec:related}

\paragraph{Instruction-based Editing.}~Instruction-based editing models change an image according to a text instruction~\cite{brooks2023instructpix2pix, labs2025flux, flux-2-2025, wu2025qwen, liu2025step1x}.
Recent models are DiTs~\cite{peebles2023scalable} that encode the input image into reference tokens and process them together with the output tokens in one sequence~\cite{labs2025flux, wu2025qwen, liu2025step1x}, and video editing models likewise condition the generation on the source video~\cite{vace, bai2026scaling, xiao2026joyai}.
All of them generate every output latent token by denoising it from noise, even when the edit is local.
Since every token is regenerated, nothing keeps the unedited regions unchanged: they can drift, especially over multiple editing turns~\cite{labs2025flux, chen2026mt}, and the compute does not depend on the size of the edit.
Efficient models distill the editor into fewer denoising steps~\cite{xiao2026joyai}, start from the input image instead of noise~\cite{chadebec2025lbm, tan2026vision}, or sparsify the attention to the high-resolution input~\cite{song2026editbridge}, yet they still update every output token at every step.
In contrast, \method keeps the base editing model and changes which tokens it processes: only the tokens in the edit map are denoised, and the rest are copied from the input.

\paragraph{Edit Localization.}~Local editing changes part of an image and keeps the rest. Its core problem is localization: knowing where the edit should happen. Prior work differs in where the region comes from: the user or an external model, the editor's internal signals, or a learned predictor. Mask-based methods take the edit region as input~\cite{lugmayr2023inpainting, bfl2024fluxtools, zhu2025kv, levin2025differential}.
Other pipelines infer it with a separate model, such as a text-driven segmenter~\cite{huang2023region} or a (vision-)language planner~\cite{li2026brushedit, qu2026replan, ye2026agent}.
These regions do not come from the editor itself, and a segmenter marks only existing objects, not where new content will appear.
The region can also be read from the diffusion model, via cross-attention~\cite{hertz2022prompt}, noise-prediction differences~\cite{couairon2022diffedit}, or inversion--editing divergence~\cite{long2026follow}, at the cost of inversion or extra denoising passes.
For efficiency, RegionE~\cite{chen2025regione} and SpotEdit~\cite{qin2026spotedit} compare an early estimate of the edit with the input, and SpecEdit~\cite{yan2026specedit} runs a low-resolution draft edit.
These maps anticipate new content, but they need several full-resolution steps or a whole draft before the region is known.
Their hand-thresholded maps are also noisy, requiring morphological cleanup~\cite{chen2025regione} or trading fragmentation against missed tokens~\cite{qin2026spotedit}.
AdaptEdit~\cite{cai2026edit} predicts the region in one pass, but only to gate adapters; the full backbone still processes every token.
In contrast, we repurpose the editor as a map predictor via single-step, low-resolution generation, trained on its own edit maps (Sec.~\ref{sec:map}).

\paragraph{Accelerating Generation and Editing.}~General acceleration methods reuse or predict features across denoising steps~\cite{liu2025timestep, liu2025speca, liu2026linca, aliev2026recache}, merge or cache redundant tokens~\cite{bolya2023token, zou2024accelerating, he2026omnicache}, or sparsify attention~\cite{lin2026rapid, samuel2026fast}.
They are agnostic to the edit: every output token is still recomputed at regular steps.
Spatially sparse editing instead focuses compute on the edit region, but requires it as input, for images~\cite{li2022efficient, nitzan2024lazy, yan2025eedit} and videos~\cite{kahatapitiya2024object, litman2026editctrl}.
RegionE~\cite{chen2025regione} and SpotEdit~\cite{qin2026spotedit} remove this need without training.
The frozen model denoises only the edited tokens, while unedited tokens still enter attention through keys and values cached from full passes.
As the edit evolves, these cached keys and values go stale and degrade the result, so RegionE adds forced full steps and SpotEdit periodic cache resets, both costing extra compute. Moreover, the frozen model was never trained to edit from such partial inputs, which harms edit quality.
In contrast, our sparse editor is distilled to edit from the active tokens alone.
Unedited output tokens never enter the DiT or its attention, not even as cached keys and values; they are copied from the input (Sec.~\ref{sec:sparse}).

\section{Method}
\label{sec:method}

\subsection{Preliminary: Flow Matching Editing}
\label{sec:prelim}

Flow matching~\cite{lipman2022flow, liu2022flow} interpolates $\xout_t = (1 - t)\,\xout_0 + t\,\noise$ between data and noise $\noise \sim \cN(\mathbf{0}, \eye)$, and trains a network to predict the velocity $\noise - \xout_0$.
Our base editors, \klein~\cite{flux-2-2025}, \kontext~\cite{labs2025flux}, and \editanything~\cite{dosanjos2026editanything} on \ltx~\cite{hacohen2026ltx}, use a DiT~\cite{peebles2023scalable}.
A VAE encodes the input into $\nimg$ reference tokens $\xref$, aligned with the $\nimg$ output tokens $\xout_t$, and a text encoder encodes the instruction into $\ntxt$ text tokens $\txt$.
Each Euler step processes:
\begin{equation}
    \vel = \dit\!\left(\cat{\txt, \xout_t, \xref}, t\right), \qquad
    \xout_{t'} = \xout_t + (t' - t)\,\vel.
    \label{eq:dense}
\end{equation}
Every step costs $\ntxt + 2\nimg$ tokens, however small the edit.
Video model specific details are in \suppref{sec:supp_video}.

\subsection{Overview}
\label{sec:overview}

\begin{figure*}
    \centering
    \includegraphics[width=0.8\linewidth]{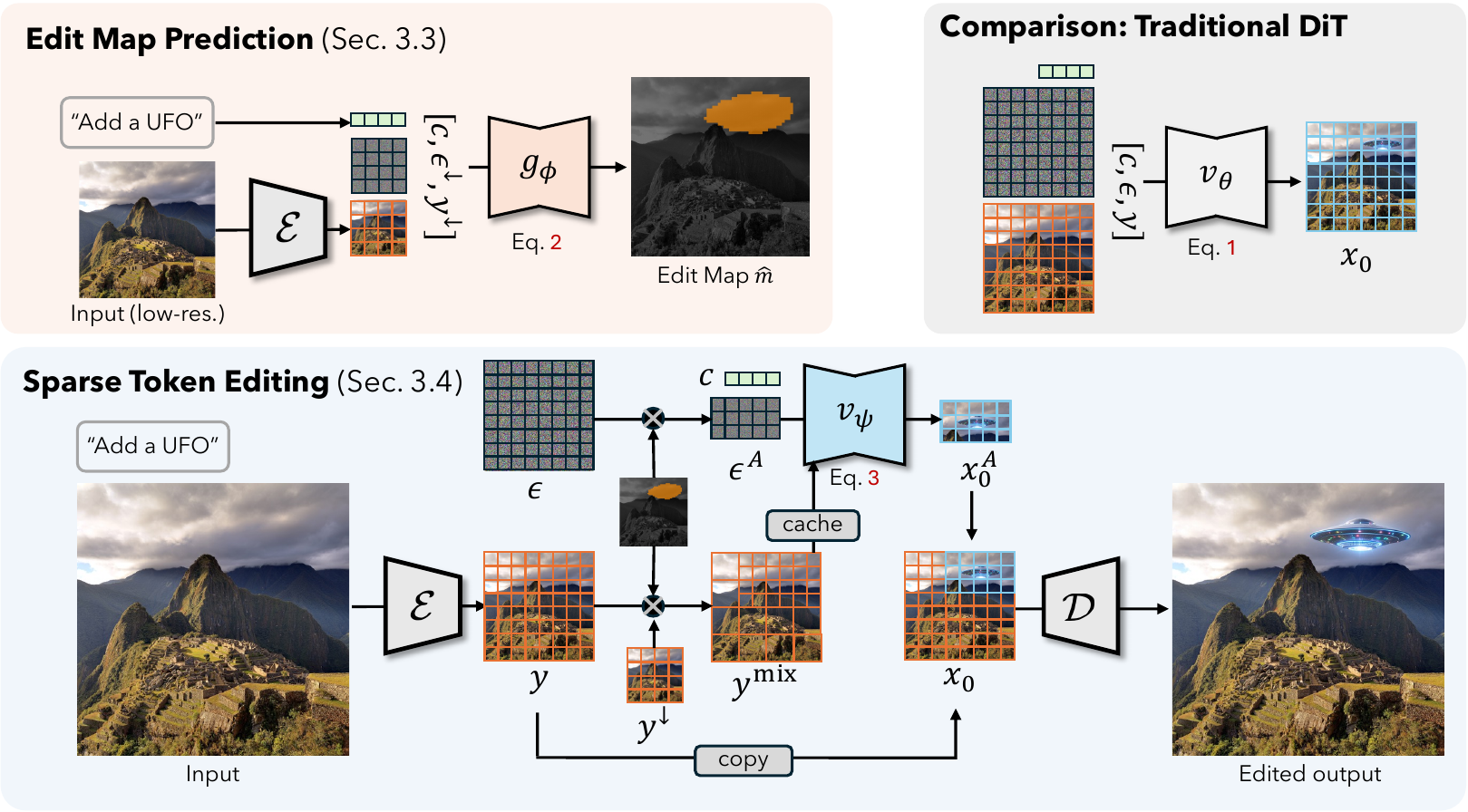}
    \vspace{-2mm}
    \caption{\textbf{Overview of \method.} Given the input and prompt, the edit map is predicted in one step, identifying tokens that should be edited (Sec.~\ref{sec:map}). Next, the sparse editor selects active tokens according to the map (black grids), updates the sparse tokens (blue grids), and copies unedited ones (orange grids) from the reference, decoding to the edited output (Sec.~\ref{sec:sparse}). The traditional DiT~\cite{peebles2023scalable} takes all reference and output tokens, which is expensive and unnecessary for local edits (Top-right block). Please note that one grid illustrates one token unit.}
    \label{fig:method}
    \vspace{-5mm}
\end{figure*}

A flow-matching editor changes the latent (thus image) everywhere, even when the desired edit is local. Yet, as Fig.~\ref{fig:motive} shows, pasting only a few edited tokens into the input latent yields a faithful edit.
This paste test is an oracle: it needs the full edit to know which tokens to paste.

\method turns this observation into a method by answering the two questions of Sec.~\ref{sec:intro} (Fig.~\ref{fig:method}).
\textbf{Where to edit.}
A map predictor $\mapnet$ outputs a sparse binary edit map in one low-resolution forward pass, marking the active tokens $\activeset$ (Sec.~\ref{sec:map}).
\textbf{How to edit only there.}
A sparse editor $\sparsenet$ denoises only $\activeset$ against a cached, mixed-resolution reference, and copies all other tokens from the input (Sec.~\ref{sec:sparse}).
Compute thus scales with the edit size, and unedited tokens are kept exactly by construction, which saves compute and guarantees preservation.
Since the frozen model does neither step well (Tab.~\ref{tab:ablation}), we fine-tune both modules as LoRA adapters~\cite{hu2021lora} on the same DiT, with edit maps labeled by the base model itself (Sec.~\ref{sec:labels}).

\subsection{Edit Map Prediction}
\label{sec:map}

The edit map is \emph{sparse} and \emph{coarse}, so it can be predicted far more cheaply than the edit itself.
Perception models such as SAM~3~\cite{carion2025sam3segmentconcepts} or DINOv3~\cite{simeoni2025dinov3} cannot do this: they see only existing content, not where inserted, moved, or re-posed content will appear.
The editing DiT can, since it generates exactly these tokens.
We therefore fine-tune the DiT as a map predictor $\mapnet$ that performs single-step generation.

\paragraph{Half resolution.}
A coarse map needs no fine detail, so $\mapnet$ runs at half resolution.
Its reference $\xreflow$ encodes the input downsampled by $2\times$, and its noise $\noiselow$ is $\noise$ pooled over $2 \times 2$ token blocks and rescaled to unit variance.
The sequence $\cat{\txt, \noiselow, \xreflow}$ thus holds $\ntxt + \nimg/2$ tokens instead of $\ntxt + 2\nimg$.
$\mapnet$ processes it once at $t = 1$ and reads map logits from its output projection in place of the velocity: each token predicts logits for the $2 \times 2$ output tokens it covers, which we rearrange onto the full grid:
\begin{equation}
    \emaphat = \mathbf{1}\!\left[\sigma\!\left(\mapnet\!\left(\cat{\txt, \noiselow, \xreflow}\right)\right) > \tfrac{1}{2}\right] \in \{0, 1\}^{\nimg},
    \label{eq:map}
\end{equation}
where $\sigma$ is the sigmoid and $\activeset = \{i : \emaphat_i = 1\}$.
We train $\mapnet$ with the binary cross-entropy $\cL_{\mathrm{map}} = \BCE\!\left(\sigma(\mapnet(\cdot)), \emap\right)$ against the label $\emap$ (Sec.~\ref{sec:labels}).

\paragraph{Noise-specific maps.}
Instructions are often ambiguous: ``add a cat'' does not say where, and the base model places the cat differently for different noise.
Each label is computed for one noise sample, so given $\noiselow$, $\mapnet$ predicts the map of the edit this noise leads to (Fig.~\ref{fig:seed}).
The sparse editor then starts from the same noise $\noise$.

\subsection{Sparse Token Editing}
\label{sec:sparse}

Given the map, tokens outside it are already known: they are the input.
Running the frozen DiT on the active tokens alone fails, because it relies on the missing output tokens for context.
Fine-tuning teaches it to take this context from the reference tokens instead.

\paragraph{Sparse denoising.}
The sparse editor $\sparsenet$ updates only the active tokens, starting from $\xout^{\activeset}_1 = \noise^{\activeset}$:
\begin{equation}
    \xout^{\activeset}_{t'} = \xout^{\activeset}_t + (t' - t)\,\sparsenet\!\left(\cat{\txt, \xout^{\activeset}_t, \xrefmix}, t\right).
    \label{eq:sparse}
\end{equation}
Active tokens keep their rotary position embeddings~\cite{su2024roformer} from the full grid, so each one retrieves the matching context from the reference.
After the last step, inactive tokens are copied from the input, $\xout_{0,i} = \xref_i$ for $i \notin \activeset$, and the full latent is decoded.

\paragraph{Mixed-resolution reference.}
With few active tokens, the reference dominates the sequence.
The editor needs full detail only near the edit, to blend it with its surroundings.
$\xrefmix$ therefore keeps full-resolution reference tokens inside the edit map, dilated by a small margin, and reuses the half-resolution tokens $\xreflow$ from the map predictor elsewhere.
The cost of each step then follows the edit size (Fig.~\ref{fig:plots}).

\paragraph{Reference caching.}
Reference features are stable across denoising steps~\cite{qin2026spotedit}.
We compute the reference keys and values once, in the first step, and cache them for the few-step models (\klein, \ltx).
For the 28-step \kontext, we recompute the cache at 4 of the steps: the first-step cache already provides the semantic context, and later refreshes improve blending.
All other steps process only the $\ntxt + |\activeset|$ text and active tokens, which attend to the cached reference.

\paragraph{Training.}
We distill $\sparsenet$ from the frozen base model.
The teacher runs Eq.~\eqref{eq:dense} on the full sequence, guided by the edit map: at every step, tokens outside the map are reset to the noisy input $(1 - t)\,\xref + t\,\noise$, which keeps the edit inside the map and blends it with the rest.
The student sees only the active tokens of the teacher's trajectory, with the same mixed-resolution reference and caching as at inference, and matches the teacher's velocity:
\begin{equation}
    \cL_{\mathrm{sparse}} = \left\lVert \sparsenet\!\left(\cat{\txt, \tilde{\xout}^{\activeset}_t, \xrefmix}, t\right) - \tilde{\vel}^{\activeset}_t \right\rVert_2^2,
    \label{eq:distill}
\end{equation}
where $\tilde{\xout}_t$ is the teacher's state and $\tilde{\vel}_t = \dit(\cat{\txt, \tilde{\xout}_t, \xref}, t)$ its velocity.
Predicted maps may be too large or too small at test time, so we perturb the label map in training.
The active set is sometimes a coherent part of the label, sometimes the label plus scattered outside tokens, and occasionally all tokens.
Combined with the map-guided teacher, this teaches the student to keep edits inside the map and blend them well, even when the map is smaller than the edit needs.

\subsection{Training and Data}
\label{sec:labels}

We train on Pico-Banana~\cite{qian2026pico} images and Ditto~\cite{bai2026scaling} source videos.
Rather than using human or external masks, we derive labels from the pretrained model itself.
They mark the tokens \emph{this} model changes for \emph{this} edit, which makes fine-tuning easier and lets us train the two modules separately yet run them end to end.

To label an edit, we run the base model twice with the same noise: once with the edit instruction, and once with a no-op instruction to keep the image unchanged.
A token is labeled as edited when the edit changes it by more than the no-op drift.
Since latent differences are noisy, image labels pass two additional gates: one on the decoded color change, and one on an early estimate of the final image.
Together, they keep the dominant edit region.
Per-model label rules are in \suppref{sec:supp_labels}.

\paragraph{Implementation details.}
Both LoRA adapters have rank 64.
The BCE weights edited tokens by $2\times$, since a missed token can break the edit while an extra token only costs compute.
Datasets, training steps, and hardware are listed in \suppref{sec:impl_detail}.
\section{Experiments}
\label{sec:experiments}

\subsection{Setup}
\paragraph{Baselines.}
We compare with the base models: \klein~\cite{flux-2-2025}, \kontext~\cite{labs2025flux} and \editanything~\cite{dosanjos2026editanything} on \ltx~\cite{hacohen2026ltx}. 
Specifically, \kontext~\cite{labs2025flux} is a 28-step image editing model; \klein~\cite{flux-2-2025} is a distilled 4-step image editing model, and \editanything~\cite{dosanjos2026editanything} is a distilled 8-step video editing model.
For image editing, we additionally compare with RegionE~\cite{chen2025regione} and SpotEdit~\cite{qin2026spotedit}.
All methods are compared on the same base model and the same number of steps.

\begin{figure}[t]
    \centering
    \setlength{\tabcolsep}{0.5pt}
    \renewcommand{\arraystretch}{0.5}
    \begin{tabular}{ccccc}
    \scriptsize ``Add a cat'' &
    &
    \scriptsize Seed 0 &
    \scriptsize Seed 4 &
    \scriptsize Seed 7 \\[2pt]
    \frame{\includegraphics[width=0.236\columnwidth]{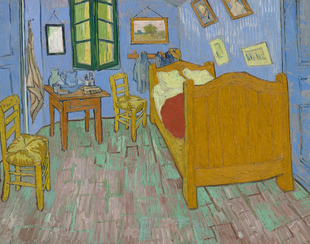}} &
    \raisebox{0.089\columnwidth}[0pt][0pt]{\rotatebox[origin=c]{90}{\scriptsize Ours edit \& map}} &
    \frame{\includegraphics[width=0.236\columnwidth]{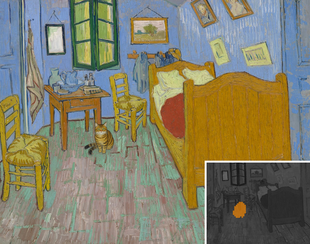}} &
    \frame{\includegraphics[width=0.236\columnwidth]{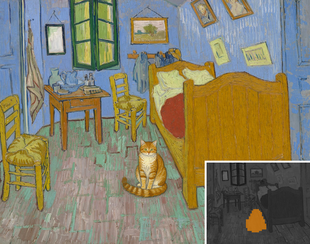}} &
    \frame{\includegraphics[width=0.236\columnwidth]{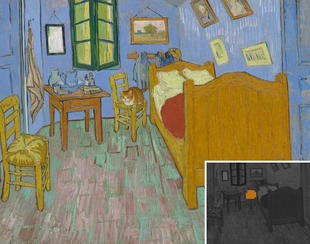}} \\
    \end{tabular}
    \vspace{-2mm}
    \caption{\textbf{Seed-dependent edits.} 
    Given the same input and ambiguous instruction, 
    predicted map marks cat locations according to the seed, and only those tokens are computed.}
    \label{fig:seed}
    \vspace{-3mm}
\end{figure}

\paragraph{Benchmarks and Metrics.}
We evaluate image editing on three benchmarks:
ImgEdit-Bench~\cite{ye2026imgedit}, Kontext-Bench~\cite{labs2025flux}, and MagicBrush~\cite{Zhang2023MagicBrush}.
We use 520 local editing samples across diverse tasks from ImgEdit-Bench~\cite{ye2026imgedit}, and follow the official quality evaluation.
For Kontext-Bench~\cite{labs2025flux}, we use 508 local and text editing samples, and follow the quality evaluation protocol in~\cite{ku2024viescore, chen2025regione}.
MagicBrush~\cite{Zhang2023MagicBrush} contains 1{,}053 editing samples with human-annotated edit maps.

All quality metrics are measured with GPT-4o~\cite{hurst2024gpt}. 
To evaluate the preservation in~\cite{ye2026imgedit, labs2025flux}, we first estimate the unedited pixels from the difference between the input and edited results. 
For MagicBrush~\cite{Zhang2023MagicBrush}, we use the human-annotated maps for evaluating both preservation and edit map accuracy.
We calculate PSNR between the unedited pixels of the input and the edited output. 
To evaluate the efficiency, we exclude the overhead shared by all methods: VAE, text encoding, and only measure the DiT computation, including map estimation. 
We evaluate runtime (s), TFLOPs, and the speed-up from the base model. We also report the geometric mean (GM) of per-sample speed-up.
Please refer to \supprefs{sec:add_results}{sec:supp_metrics} for additional results and metric details.

\begin{figure}[t]
    \centering
    \setlength{\tabcolsep}{0.5pt}
    \renewcommand{\arraystretch}{0.5}
    \begin{tabular}{cccccc}
    \parbox[b]{0.188\columnwidth}{\centering\scriptsize Input} &
    &
    \parbox[b]{0.188\columnwidth}{\centering\scriptsize ``Add a snowman''} &
    \parbox[b]{0.188\columnwidth}{\centering\scriptsize ``Remove the skis''} &
    \parbox[b]{0.188\columnwidth}{\centering\scriptsize ``Make the house wooden''} &
    \parbox[b]{0.188\columnwidth}{\centering\scriptsize ``Make it night time''} \\[2pt]
    \frame{\includegraphics[width=0.188\columnwidth]{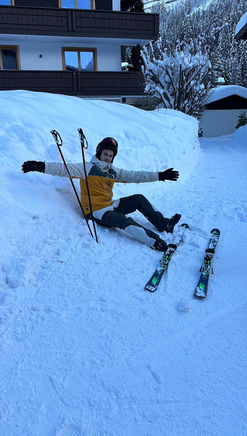}} &
    \raisebox{0.162\columnwidth}[0pt][0pt]{\rotatebox[origin=c]{90}{\scriptsize Ours edit \& map}} &
    \frame{\includegraphics[width=0.188\columnwidth]{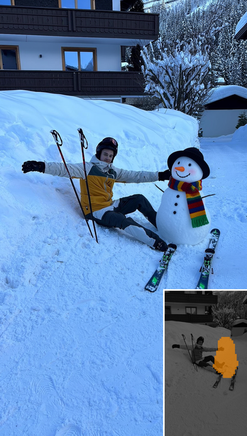}} &
    \frame{\includegraphics[width=0.188\columnwidth]{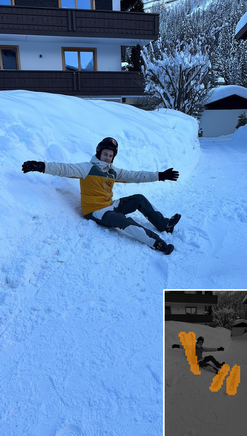}} &
    \frame{\includegraphics[width=0.188\columnwidth]{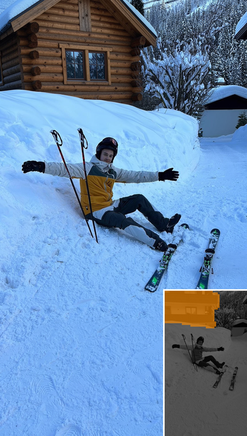}} &
    \frame{\includegraphics[width=0.188\columnwidth]{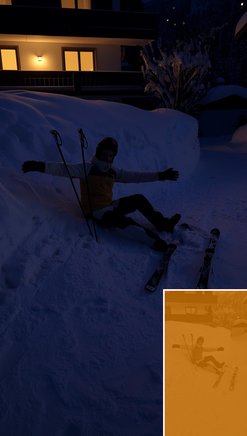}} \\
    \end{tabular}
    \vspace{-2mm}
    \caption{\textbf{Instruction-dependent edit maps.} 
    The predicted edit map (bottom row) follows the instruction, from small local edits to global image relighting. 
    }
    \label{fig:diverse}
    \vspace{-5mm}
\end{figure}

\subsection{Qualitative Results}

\begin{figure*}[t]
    \centering
    \setlength{\tabcolsep}{0.5pt}
    \renewcommand{\arraystretch}{0.5}
    \begin{tabular}{ccc@{\hspace{3pt}}cc@{\hspace{3pt}}cc@{\hspace{3pt}}cc@{\hspace{3pt}}cc}
     &
    \multicolumn{2}{c}{\parbox[b]{0.215\textwidth}{\centering\scriptsize (A) ``Make the person raise his right arm''}} &
    \multicolumn{2}{c}{\parbox[b]{0.129\textwidth}{\centering\scriptsize (B) ``Edit 8pm to 10pm''}} &
    \multicolumn{2}{c}{\parbox[b]{0.215\textwidth}{\centering\scriptsize (C) ``Change the bird's blue feathers to a brighter shade of turquoise''}} &
    \multicolumn{2}{c}{\parbox[b]{0.215\textwidth}{\centering\scriptsize (D) ``Add a small vintage house in the background behind the car''}} &
    \multicolumn{2}{c}{\parbox[b]{0.167\textwidth}{\centering\scriptsize (E) ``remove the rose''}} \\[2pt]
    \raisebox{0.050\textwidth}[0pt][0pt]{\rotatebox[origin=c]{90}{\scriptsize Input}} &
    \frame{\includegraphics[height=0.107\textwidth]{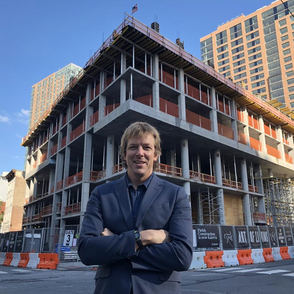}} &
    \frame{\includegraphics[height=0.107\textwidth]{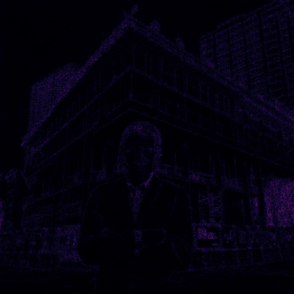}} &
    \frame{\includegraphics[height=0.107\textwidth]{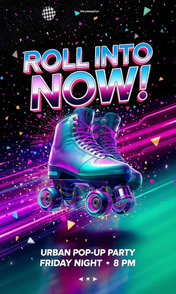}} &
    \frame{\includegraphics[height=0.107\textwidth]{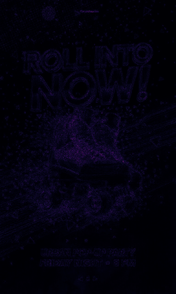}} &
    \frame{\includegraphics[height=0.107\textwidth]{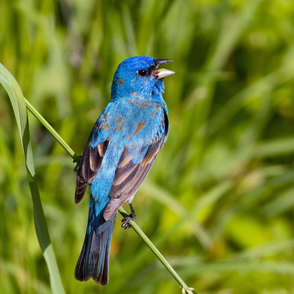}} &
    \frame{\includegraphics[height=0.107\textwidth]{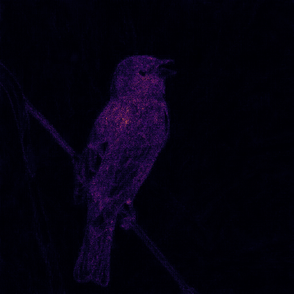}} &
    \frame{\includegraphics[height=0.107\textwidth]{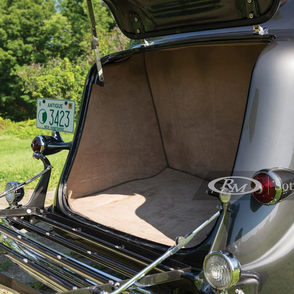}} &
    \frame{\includegraphics[height=0.107\textwidth]{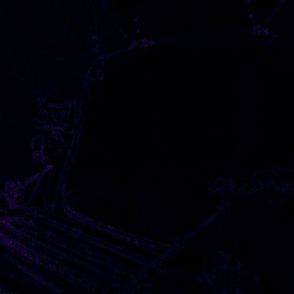}} &
    \frame{\includegraphics[height=0.107\textwidth]{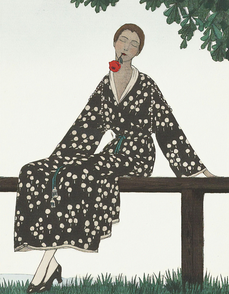}} &
    \frame{\includegraphics[height=0.107\textwidth]{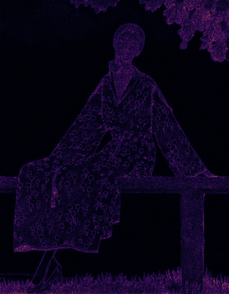}} \\
    \raisebox{0.050\textwidth}[0pt][0pt]{\rotatebox[origin=c]{90}{\scriptsize Klein-9B~\cite{flux-2-2025}}} &
    \frame{\includegraphics[height=0.107\textwidth]{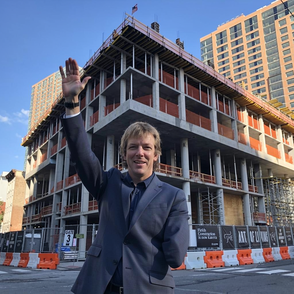}} &
    \frame{\includegraphics[height=0.107\textwidth]{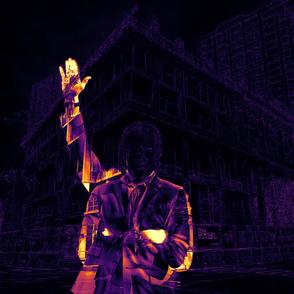}} &
    \frame{\includegraphics[height=0.107\textwidth]{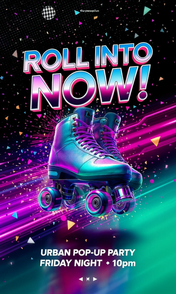}} &
    \frame{\includegraphics[height=0.107\textwidth]{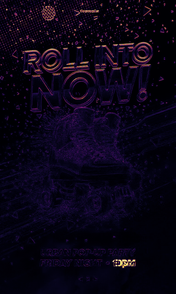}} &
    \frame{\includegraphics[height=0.107\textwidth]{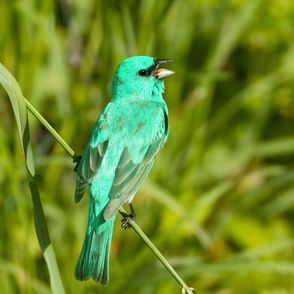}} &
    \frame{\includegraphics[height=0.107\textwidth]{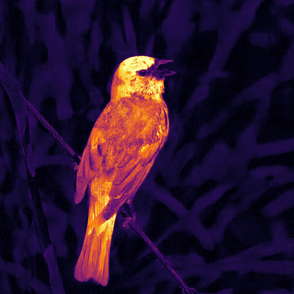}} &
    \frame{\includegraphics[height=0.107\textwidth]{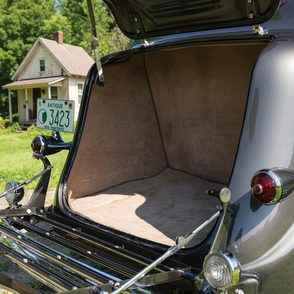}} &
    \frame{\includegraphics[height=0.107\textwidth]{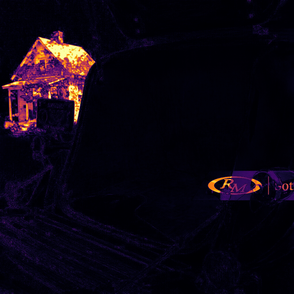}} &
    \frame{\includegraphics[height=0.107\textwidth]{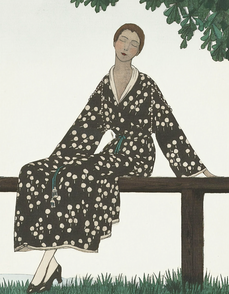}} &
    \frame{\includegraphics[height=0.107\textwidth]{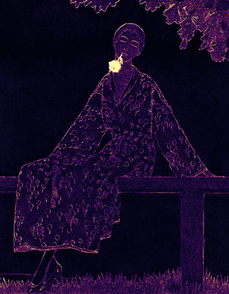}} \\
     &
    \multicolumn{2}{l}{\tiny\textcolor{gray}{2.290\,s / 645\,TF}} &
    \multicolumn{2}{l}{\tiny\textcolor{gray}{2.127\,s / 598\,TF}} &
    \multicolumn{2}{l}{\tiny\textcolor{gray}{2.284\,s / 645\,TF}} &
    \multicolumn{2}{l}{\tiny\textcolor{gray}{2.248\,s / 645\,TF}} &
    \multicolumn{2}{l}{\tiny\textcolor{gray}{2.238\,s / 633\,TF}} \\[1pt]
    \raisebox{0.050\textwidth}[0pt][0pt]{\rotatebox[origin=c]{90}{\scriptsize RegionE~\cite{chen2025regione}}} &
    \frame{\includegraphics[height=0.107\textwidth]{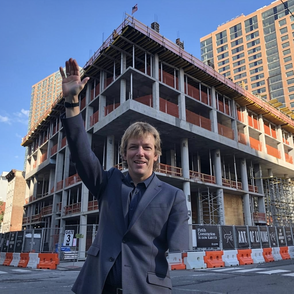}} &
    \frame{\includegraphics[height=0.107\textwidth]{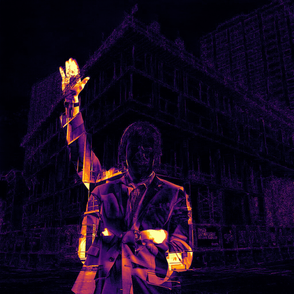}} &
    \frame{\includegraphics[height=0.107\textwidth]{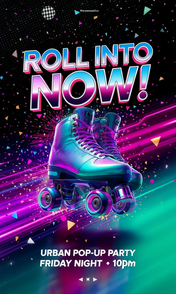}} &
    \frame{\includegraphics[height=0.107\textwidth]{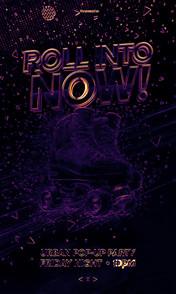}} &
    \frame{\includegraphics[height=0.107\textwidth]{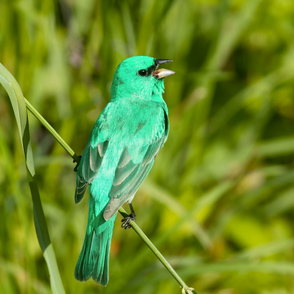}} &
    \frame{\includegraphics[height=0.107\textwidth]{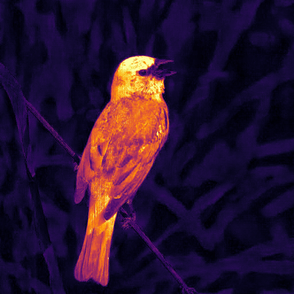}} &
    \frame{\includegraphics[height=0.107\textwidth]{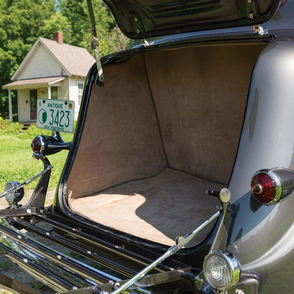}} &
    \frame{\includegraphics[height=0.107\textwidth]{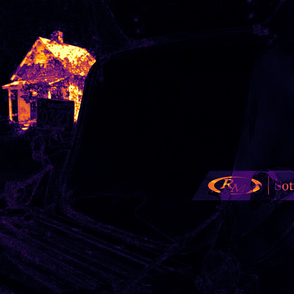}} &
    \frame{\includegraphics[height=0.107\textwidth]{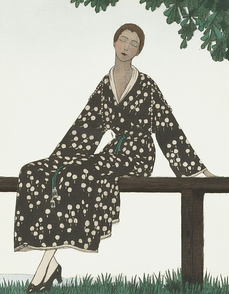}} &
    \frame{\includegraphics[height=0.107\textwidth]{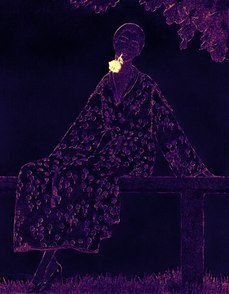}} \\
     &
    \multicolumn{2}{l}{\tiny\textcolor{gray}{1.388\,s / 376\,TF / 1.71$\times$}} &
    \multicolumn{2}{l}{\tiny\textcolor{gray}{1.245\,s / 340\,TF / 1.76$\times$}} &
    \multicolumn{2}{l}{\tiny\textcolor{gray}{1.306\,s / 354\,TF / 1.82$\times$}} &
    \multicolumn{2}{l}{\tiny\textcolor{gray}{1.314\,s / 358\,TF / 1.80$\times$}} &
    \multicolumn{2}{l}{\tiny\textcolor{gray}{1.237\,s / 338\,TF / 1.87$\times$}} \\[1pt]
    \raisebox{0.050\textwidth}[0pt][0pt]{\rotatebox[origin=c]{90}{\scriptsize SpotEdit~\cite{qin2026spotedit}}} &
    \frame{\includegraphics[height=0.107\textwidth]{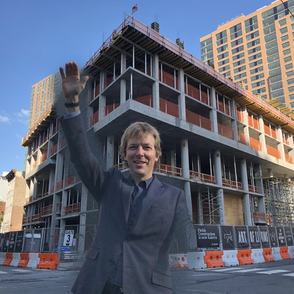}} &
    \frame{\includegraphics[height=0.107\textwidth]{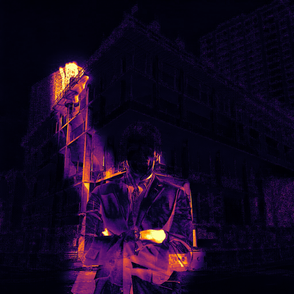}} &
    \frame{\includegraphics[height=0.107\textwidth]{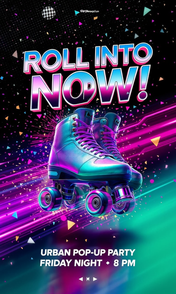}} &
    \frame{\includegraphics[height=0.107\textwidth]{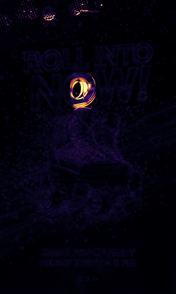}} &
    \frame{\includegraphics[height=0.107\textwidth]{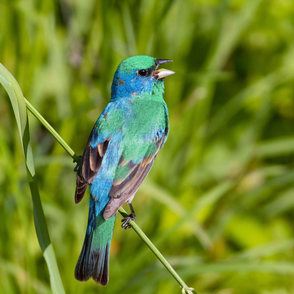}} &
    \frame{\includegraphics[height=0.107\textwidth]{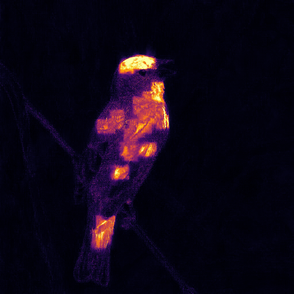}} &
    \frame{\includegraphics[height=0.107\textwidth]{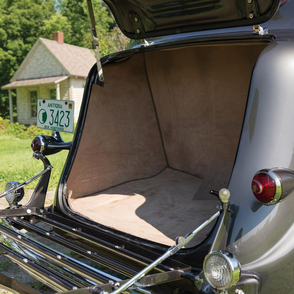}} &
    \frame{\includegraphics[height=0.107\textwidth]{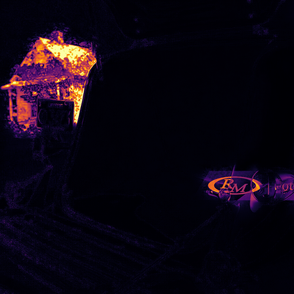}} &
    \frame{\includegraphics[height=0.107\textwidth]{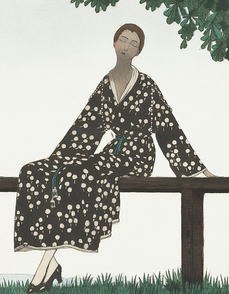}} &
    \frame{\includegraphics[height=0.107\textwidth]{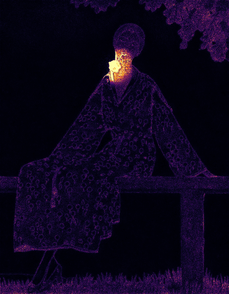}} \\
     &
    \multicolumn{2}{l}{\tiny\textcolor{gray}{0.969\,s / 247\,TF / 2.61$\times$}} &
    \multicolumn{2}{l}{\tiny\textcolor{gray}{0.751\,s / 190\,TF / 3.15$\times$}} &
    \multicolumn{2}{l}{\tiny\textcolor{gray}{0.844\,s / 209\,TF / 3.09$\times$}} &
    \multicolumn{2}{l}{\tiny\textcolor{gray}{0.880\,s / 222\,TF / 2.91$\times$}} &
    \multicolumn{2}{l}{\tiny\textcolor{gray}{0.785\,s / 196\,TF / 3.23$\times$}} \\[1pt]
    \raisebox{0.050\textwidth}[0pt][0pt]{\rotatebox[origin=c]{90}{\scriptsize Ours}} &
    \frame{\includegraphics[height=0.107\textwidth]{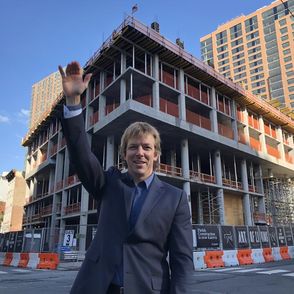}} &
    \frame{\includegraphics[height=0.107\textwidth]{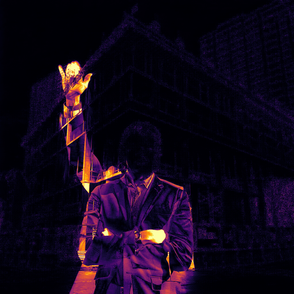}} &
    \frame{\includegraphics[height=0.107\textwidth]{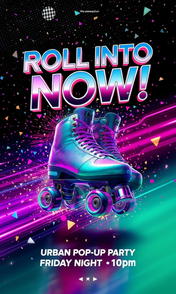}} &
    \frame{\includegraphics[height=0.107\textwidth]{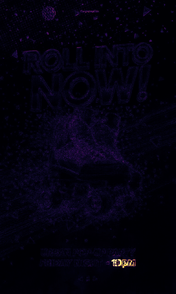}} &
    \frame{\includegraphics[height=0.107\textwidth]{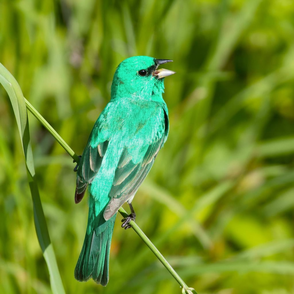}} &
    \frame{\includegraphics[height=0.107\textwidth]{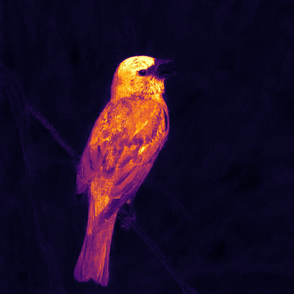}} &
    \frame{\includegraphics[height=0.107\textwidth]{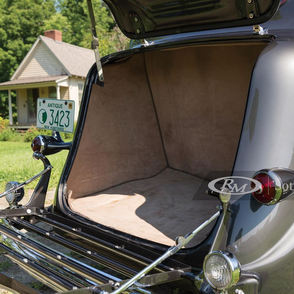}} &
    \frame{\includegraphics[height=0.107\textwidth]{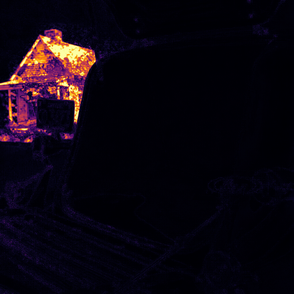}} &
    \frame{\includegraphics[height=0.107\textwidth]{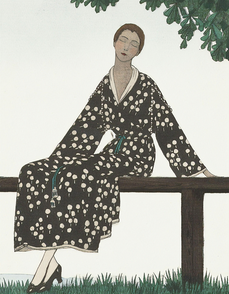}} &
    \frame{\includegraphics[height=0.107\textwidth]{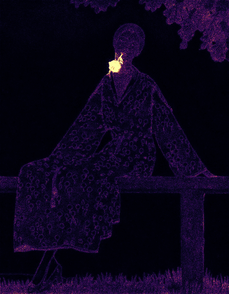}} \\
     &
    \multicolumn{2}{l}{\tiny\textcolor{gray}{0.721\,s / 164\,TF / 3.94$\times$}} &
    \multicolumn{2}{l}{\tiny\textcolor{gray}{0.572\,s / 133\,TF / 4.50$\times$}} &
    \multicolumn{2}{l}{\tiny\textcolor{gray}{0.596\,s / 140\,TF / 4.60$\times$}} &
    \multicolumn{2}{l}{\tiny\textcolor{gray}{0.546\,s / 122\,TF / 5.27$\times$}} &
    \multicolumn{2}{l}{\tiny\textcolor{gray}{0.414\,s / 89\,TF / 7.13$\times$}} \\[1pt]
     &
    \scriptsize Edit &
    \scriptsize RGB $L_2$ diff &
    \scriptsize Edit &
    \scriptsize RGB $L_2$ diff &
    \scriptsize Edit &
    \scriptsize RGB $L_2$ diff &
    \scriptsize Edit &
    \scriptsize RGB $L_2$ diff &
    \scriptsize Edit &
    \scriptsize RGB $L_2$ diff \\
    \end{tabular}
    \caption{\textbf{Qualitative comparison on Klein-9B.} For each example, the edit (left) and its per-pixel RGB $L_2$ distance to the input (right; black 0, yellow at a per-example maximum shared by all rows). The input row shows the VAE round-trip error $|\mathrm{VAE}(\text{input})-\text{input}|$ on the same scale. Grey: DiT runtime, DiT TFLOPs and TFLOPs speed-up over Klein-9B (4 steps), as in the tables.}
    \label{fig:qual_klein}
\end{figure*}

\begin{figure*}[t]
    \centering
    \setlength{\tabcolsep}{0.5pt}
    \renewcommand{\arraystretch}{0.5}
    \begin{tabular}{ccc@{\hspace{3pt}}cc@{\hspace{3pt}}cc@{\hspace{3pt}}cc@{\hspace{3pt}}cc}
     &
    \multicolumn{2}{c}{\parbox[b]{0.174\textwidth}{\centering\scriptsize (A) ``Remove the man in a black coat with a priest collar''}} &
    \multicolumn{2}{c}{\parbox[b]{0.174\textwidth}{\centering\scriptsize (B) ``Place a bicycle in the flower field''}} &
    \multicolumn{2}{c}{\parbox[b]{0.148\textwidth}{\centering\scriptsize (C) ``Remove the plate fully. The man is now holding an espresso cup''}} &
    \multicolumn{2}{c}{\parbox[b]{0.261\textwidth}{\centering\scriptsize (D) ``change the text to `Sumith's drum kit'''}} &
    \multicolumn{2}{c}{\parbox[b]{0.174\textwidth}{\centering\scriptsize (E) ``Change the animal's fur color to a light brown shade''}} \\[2pt]
    \raisebox{0.039\textwidth}[0pt][0pt]{\rotatebox[origin=c]{90}{\scriptsize Input}} &
    \frame{\includegraphics[height=0.087\textwidth]{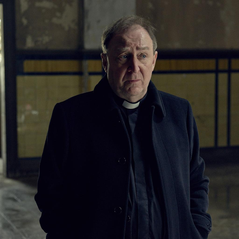}} &
    \frame{\includegraphics[height=0.087\textwidth]{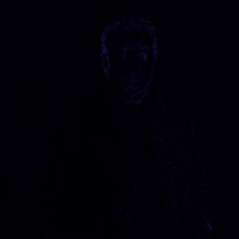}} &
    \frame{\includegraphics[height=0.087\textwidth]{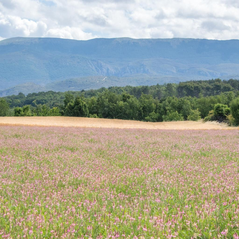}} &
    \frame{\includegraphics[height=0.087\textwidth]{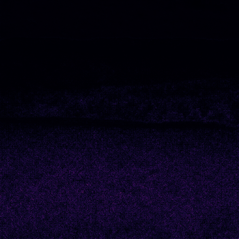}} &
    \frame{\includegraphics[height=0.087\textwidth]{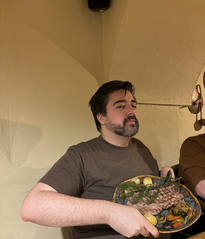}} &
    \frame{\includegraphics[height=0.087\textwidth]{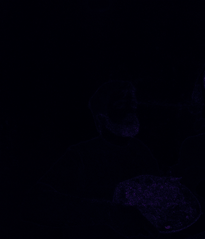}} &
    \frame{\includegraphics[height=0.087\textwidth]{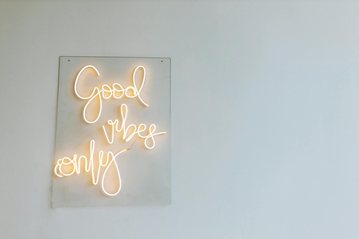}} &
    \frame{\includegraphics[height=0.087\textwidth]{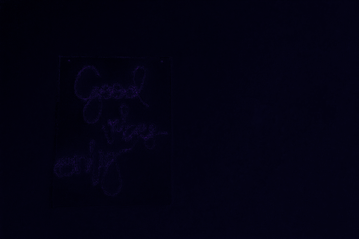}} &
    \frame{\includegraphics[height=0.087\textwidth]{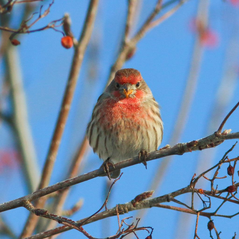}} &
    \frame{\includegraphics[height=0.087\textwidth]{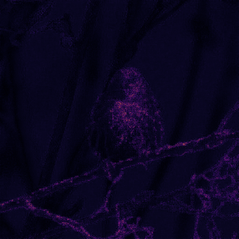}} \\
    \raisebox{0.039\textwidth}[0pt][0pt]{\rotatebox[origin=c]{90}{\scriptsize Kontext~\cite{labs2025flux}}} &
    \frame{\includegraphics[height=0.087\textwidth]{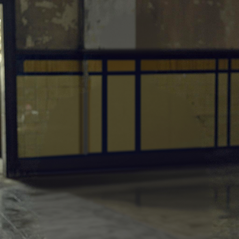}} &
    \frame{\includegraphics[height=0.087\textwidth]{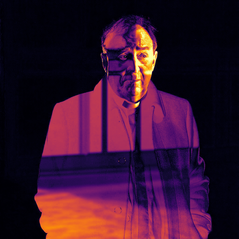}} &
    \frame{\includegraphics[height=0.087\textwidth]{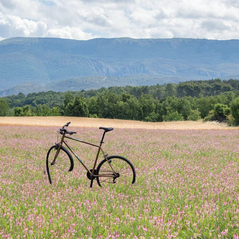}} &
    \frame{\includegraphics[height=0.087\textwidth]{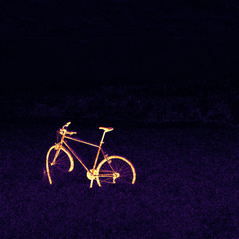}} &
    \frame{\includegraphics[height=0.087\textwidth]{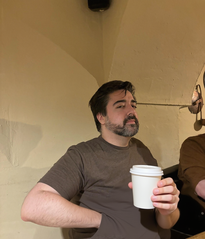}} &
    \frame{\includegraphics[height=0.087\textwidth]{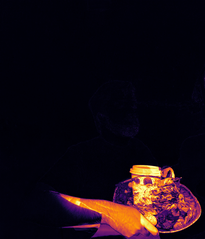}} &
    \frame{\includegraphics[height=0.087\textwidth]{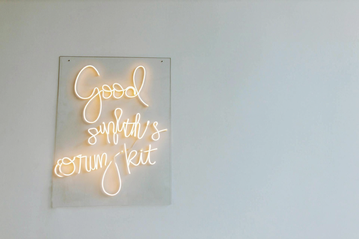}} &
    \frame{\includegraphics[height=0.087\textwidth]{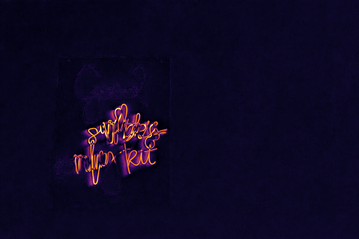}} &
    \frame{\includegraphics[height=0.087\textwidth]{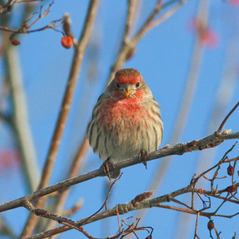}} &
    \frame{\includegraphics[height=0.087\textwidth]{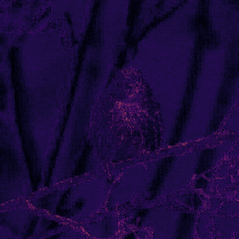}} \\
     &
    \multicolumn{2}{l}{\tiny\textcolor{gray}{17.80\,s / 4633\,TF}} &
    \multicolumn{2}{l}{\tiny\textcolor{gray}{17.83\,s / 4633\,TF}} &
    \multicolumn{2}{l}{\tiny\textcolor{gray}{17.83\,s / 4598\,TF}} &
    \multicolumn{2}{l}{\tiny\textcolor{gray}{17.82\,s / 4577\,TF}} &
    \multicolumn{2}{l}{\tiny\textcolor{gray}{17.85\,s / 4633\,TF}} \\[1pt]
    \raisebox{0.039\textwidth}[0pt][0pt]{\rotatebox[origin=c]{90}{\scriptsize RegionE~\cite{chen2025regione}}} &
    \frame{\includegraphics[height=0.087\textwidth]{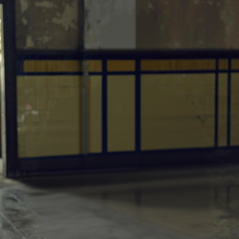}} &
    \frame{\includegraphics[height=0.087\textwidth]{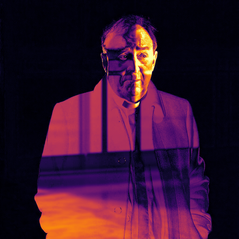}} &
    \frame{\includegraphics[height=0.087\textwidth]{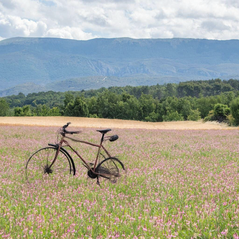}} &
    \frame{\includegraphics[height=0.087\textwidth]{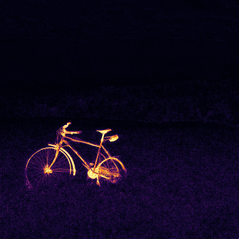}} &
    \frame{\includegraphics[height=0.087\textwidth]{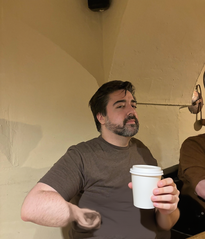}} &
    \frame{\includegraphics[height=0.087\textwidth]{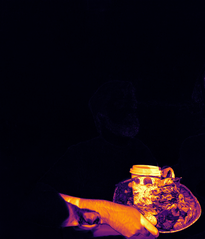}} &
    \frame{\includegraphics[height=0.087\textwidth]{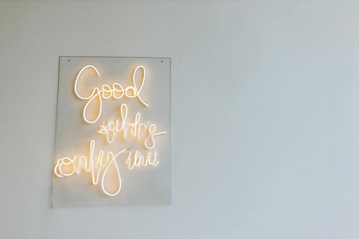}} &
    \frame{\includegraphics[height=0.087\textwidth]{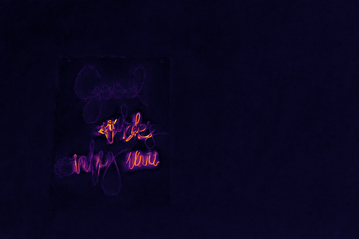}} &
    \frame{\includegraphics[height=0.087\textwidth]{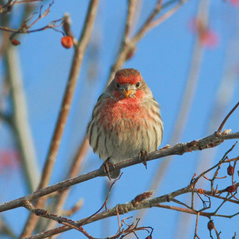}} &
    \frame{\includegraphics[height=0.087\textwidth]{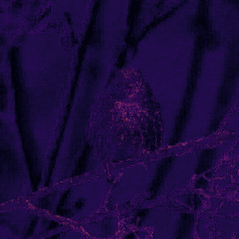}} \\
     &
    \multicolumn{2}{l}{\tiny\textcolor{gray}{7.128\,s / 1713\,TF / 2.70$\times$}} &
    \multicolumn{2}{l}{\tiny\textcolor{gray}{6.677\,s / 1571\,TF / 2.95$\times$}} &
    \multicolumn{2}{l}{\tiny\textcolor{gray}{6.722\,s / 1585\,TF / 2.90$\times$}} &
    \multicolumn{2}{l}{\tiny\textcolor{gray}{6.463\,s / 1528\,TF / 3.00$\times$}} &
    \multicolumn{2}{l}{\tiny\textcolor{gray}{6.417\,s / 1534\,TF / 3.02$\times$}} \\[1pt]
    \raisebox{0.039\textwidth}[0pt][0pt]{\rotatebox[origin=c]{90}{\scriptsize SpotEdit~\cite{qin2026spotedit}}} &
    \frame{\includegraphics[height=0.087\textwidth]{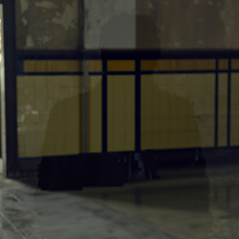}} &
    \frame{\includegraphics[height=0.087\textwidth]{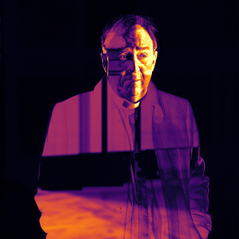}} &
    \frame{\includegraphics[height=0.087\textwidth]{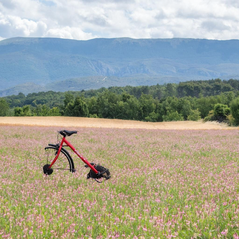}} &
    \frame{\includegraphics[height=0.087\textwidth]{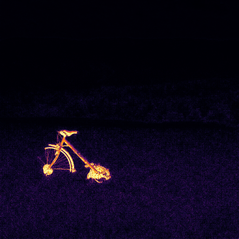}} &
    \frame{\includegraphics[height=0.087\textwidth]{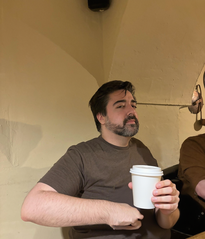}} &
    \frame{\includegraphics[height=0.087\textwidth]{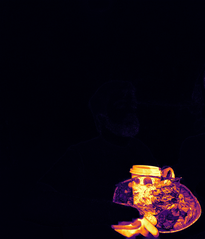}} &
    \frame{\includegraphics[height=0.087\textwidth]{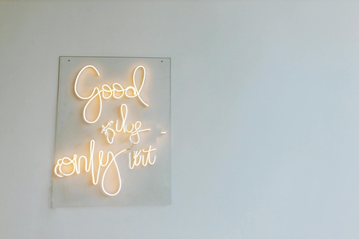}} &
    \frame{\includegraphics[height=0.087\textwidth]{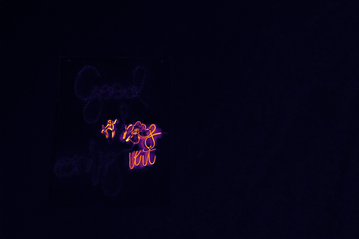}} &
    \frame{\includegraphics[height=0.087\textwidth]{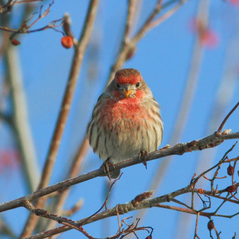}} &
    \frame{\includegraphics[height=0.087\textwidth]{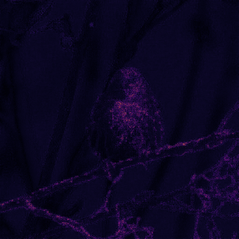}} \\
     &
    \multicolumn{2}{l}{\tiny\textcolor{gray}{10.99\,s / 2152\,TF / 2.15$\times$}} &
    \multicolumn{2}{l}{\tiny\textcolor{gray}{8.267\,s / 1381\,TF / 3.35$\times$}} &
    \multicolumn{2}{l}{\tiny\textcolor{gray}{8.995\,s / 1488\,TF / 3.09$\times$}} &
    \multicolumn{2}{l}{\tiny\textcolor{gray}{8.100\,s / 1340\,TF / 3.42$\times$}} &
    \multicolumn{2}{l}{\tiny\textcolor{gray}{9.181\,s / 1455\,TF / 3.18$\times$}} \\[1pt]
    \raisebox{0.039\textwidth}[0pt][0pt]{\rotatebox[origin=c]{90}{\scriptsize Ours}} &
    \frame{\includegraphics[height=0.087\textwidth]{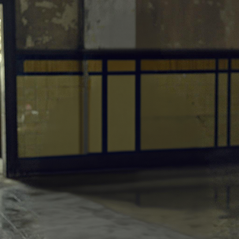}} &
    \frame{\includegraphics[height=0.087\textwidth]{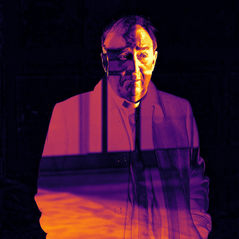}} &
    \frame{\includegraphics[height=0.087\textwidth]{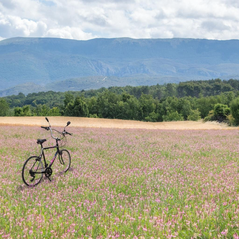}} &
    \frame{\includegraphics[height=0.087\textwidth]{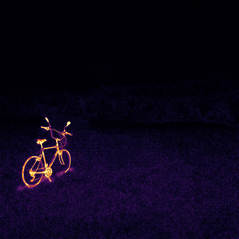}} &
    \frame{\includegraphics[height=0.087\textwidth]{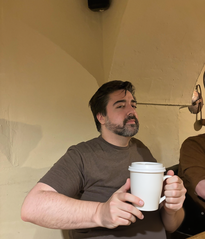}} &
    \frame{\includegraphics[height=0.087\textwidth]{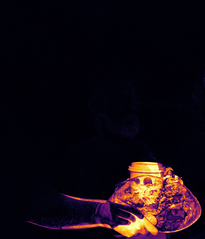}} &
    \frame{\includegraphics[height=0.087\textwidth]{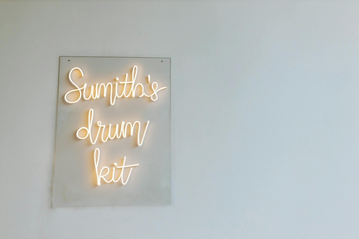}} &
    \frame{\includegraphics[height=0.087\textwidth]{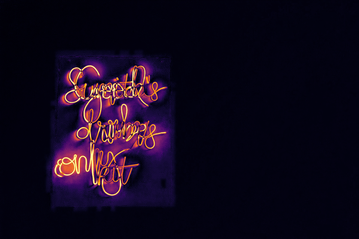}} &
    \frame{\includegraphics[height=0.087\textwidth]{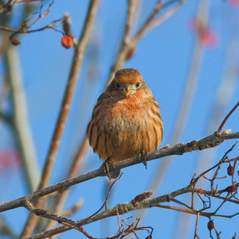}} &
    \frame{\includegraphics[height=0.087\textwidth]{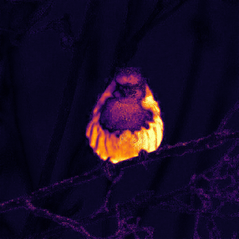}} \\
     &
    \multicolumn{2}{l}{\tiny\textcolor{gray}{9.913\,s / 2442\,TF / 1.90$\times$}} &
    \multicolumn{2}{l}{\tiny\textcolor{gray}{3.831\,s / 854\,TF / 5.42$\times$}} &
    \multicolumn{2}{l}{\tiny\textcolor{gray}{3.756\,s / 813\,TF / 5.66$\times$}} &
    \multicolumn{2}{l}{\tiny\textcolor{gray}{3.580\,s / 758\,TF / 6.04$\times$}} &
    \multicolumn{2}{l}{\tiny\textcolor{gray}{2.817\,s / 525\,TF / 8.83$\times$}} \\[1pt]
     &
    \scriptsize Edit &
    \scriptsize RGB $L_2$ diff &
    \scriptsize Edit &
    \scriptsize RGB $L_2$ diff &
    \scriptsize Edit &
    \scriptsize RGB $L_2$ diff &
    \scriptsize Edit &
    \scriptsize RGB $L_2$ diff &
    \scriptsize Edit &
    \scriptsize RGB $L_2$ diff \\
    \end{tabular}
    \caption{\textbf{Qualitative comparison on Kontext.} For each example, the edit (left) and its per-pixel RGB $L_2$ distance to the input (right; black 0, yellow at a per-example maximum shared by all rows). The input row shows the VAE round-trip error $|\mathrm{VAE}(\text{input})-\text{input}|$ on the same scale. Grey: DiT runtime, DiT TFLOPs and TFLOPs speed-up over Kontext (28 steps), as in the tables.}
    \label{fig:qual_kontext}
\end{figure*}

\begin{figure*}[t]
    \centering
    \setlength{\tabcolsep}{0.5pt}
    \renewcommand{\arraystretch}{0.5}
    \begin{tabular}{ccccc@{\hspace{2pt}}ccccc}
    \multicolumn{10}{c}{\small ``Add a round ceramic bowl resting on the floor in front of the sofa.''} \\[2pt]
    \raisebox{1.3\normalbaselineskip}[0pt][0pt]{\rotatebox[origin=c]{90}{\tiny Input}} &
    \frame{\includegraphics[width=0.118\textwidth]{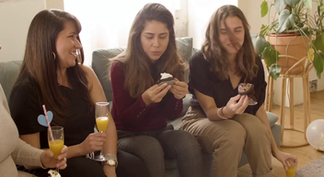}} &
    \frame{\includegraphics[width=0.118\textwidth]{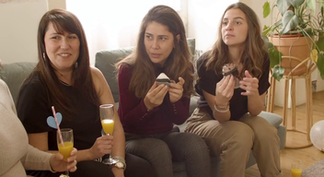}} &
    \frame{\includegraphics[width=0.118\textwidth]{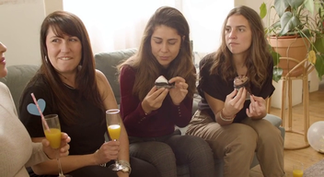}} &
    \frame{\includegraphics[width=0.118\textwidth]{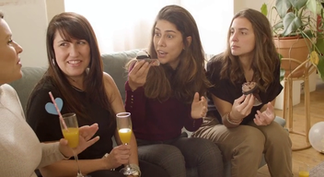}} &
    \raisebox{1.3\normalbaselineskip}[0pt][0pt]{\rotatebox[origin=c]{90}{\tiny Ours map}} &
    \frame{\includegraphics[width=0.118\textwidth]{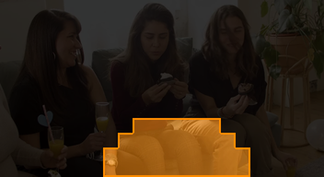}} &
    \frame{\includegraphics[width=0.118\textwidth]{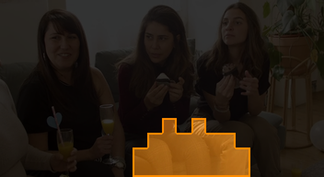}} &
    \frame{\includegraphics[width=0.118\textwidth]{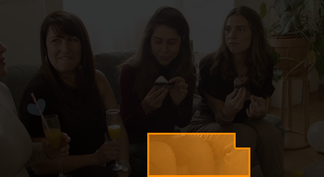}} &
    \frame{\includegraphics[width=0.118\textwidth]{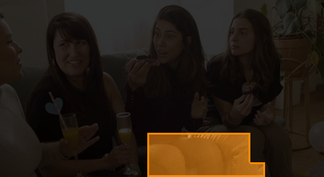}} \\

    \raisebox{1.3\normalbaselineskip}[0pt][0pt]{\rotatebox[origin=c]{90}{\tiny EA edit}} &
    \frame{\includegraphics[width=0.118\textwidth]{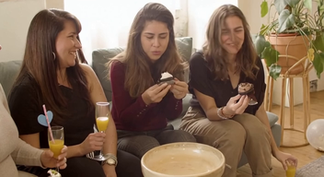}} &
    \frame{\includegraphics[width=0.118\textwidth]{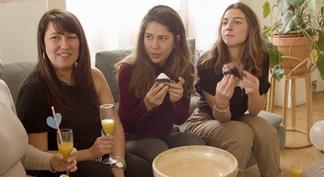}} &
    \frame{\includegraphics[width=0.118\textwidth]{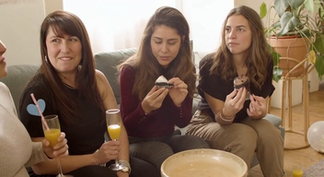}} &
    \frame{\includegraphics[width=0.118\textwidth]{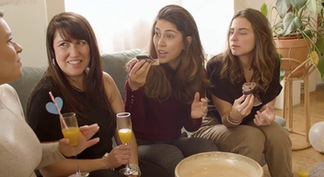}} &
    \raisebox{1.3\normalbaselineskip}[0pt][0pt]{\rotatebox[origin=c]{90}{\tiny Ours edit}} &
    \frame{\includegraphics[width=0.118\textwidth]{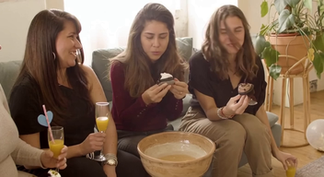}} &
    \frame{\includegraphics[width=0.118\textwidth]{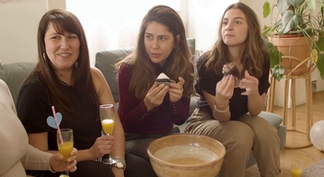}} &
    \frame{\includegraphics[width=0.118\textwidth]{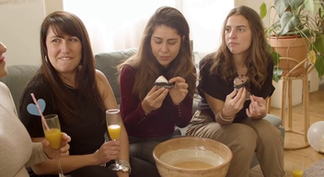}} &
    \frame{\includegraphics[width=0.118\textwidth]{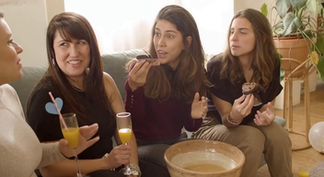}} \\

    \raisebox{1.3\normalbaselineskip}[0pt][0pt]{\rotatebox[origin=c]{90}{\tiny EA $L_2$ diff}} &
    \frame{\includegraphics[width=0.118\textwidth]{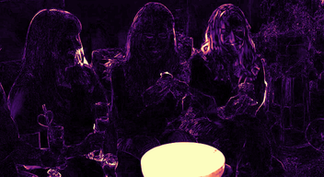}} &
    \frame{\includegraphics[width=0.118\textwidth]{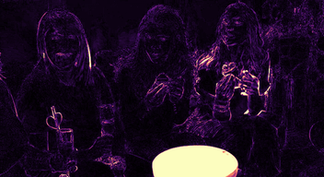}} &
    \frame{\includegraphics[width=0.118\textwidth]{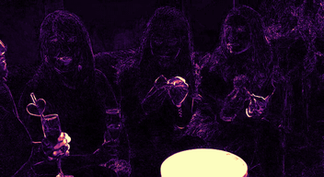}} &
    \frame{\includegraphics[width=0.118\textwidth]{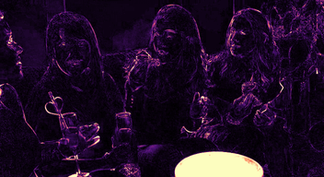}} &
    \raisebox{1.3\normalbaselineskip}[0pt][0pt]{\rotatebox[origin=c]{90}{\tiny Ours $L_2$ diff}} &
    \frame{\includegraphics[width=0.118\textwidth]{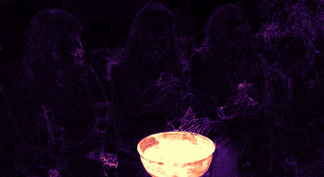}} &
    \frame{\includegraphics[width=0.118\textwidth]{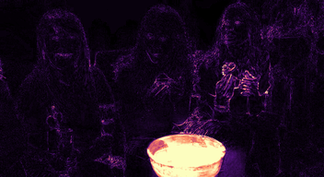}} &
    \frame{\includegraphics[width=0.118\textwidth]{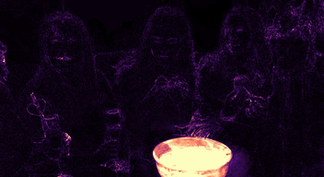}} &
    \frame{\includegraphics[width=0.118\textwidth]{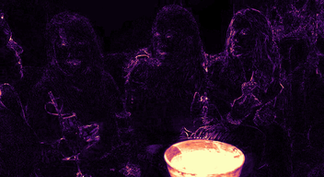}} \\
    \end{tabular}
    \caption{\textbf{Video Editing Results.} Base model: EditAnything (EA)~\cite{dosanjos2026editanything}.}
    \label{fig:video_76}
    \vspace{-5mm}
\end{figure*}

In Figs.~\ref{fig:seed} and~\ref{fig:diverse}, \method follows various editing instructions and seeds, and edits precisely, without regenerating the whole image. 
We compare with baselines in Fig.~\ref{fig:qual_klein}, Fig.~\ref{fig:qual_kontext}.
For each edit sample, we visualize the $L_2$ distance map between the edit and input, showing the preservation quality of unedited regions.
The input row shows the VAE round-trip error, where no tokens are edited, and serves as a reference for all methods.
\method not only performs high-quality editing, but it also preserves unedited regions better than the base model and baselines. 
Specifically, \method is the only method that successfully adds a house in the background without removing the logo (Fig.~\ref{fig:qual_klein}D), and changes the color of the bird's feathers without changing the background texture (Fig.~\ref{fig:qual_klein}C and Fig.~\ref{fig:qual_kontext}E).
The text editing cases in Fig.~\ref{fig:qual_klein}B and Fig.~\ref{fig:qual_kontext}D show that \method successfully adds or edits the text, while the baselines~\cite{chen2025regione, qin2026spotedit} either fail to edit or change image parts that should stay intact.
The video results are in Fig.~\ref{fig:video_76}. 
\method successfully identifies the spatial and temporal edit map and inserts the bowl.
The $L_2$ diff comparison shows that the edit is local and preserves the unedited region much better than the base model~\cite{dosanjos2026editanything}.

\subsection{Quantitative Results}

\begin{table*}[t]
    \centering\setlength{\tabcolsep}{3pt}
    \setlength{\aboverulesep}{0pt}\setlength{\belowrulesep}{0pt}\setlength{\extrarowheight}{1pt}
    \caption{
        \textbf{Quantitative comparison.} Base model: Klein-9B~\cite{flux-2-2025}. Best in \textbf{bold}, second best \underline{underlined}.
    }
    \label{tab:quantitative}
    \resizebox{1.0\linewidth}{!}{%
    \begin{tabular}{l|ccccccc|ccccccccc}
    \hline
    \multirow{3}{*}{Method} & \multicolumn{7}{c|}{ImgEdit-Bench~\cite{ye2026imgedit}} & \multicolumn{9}{c}{Kontext-Bench~\cite{labs2025flux}} \\
     & \multicolumn{1}{c}{Quality} & \multicolumn{2}{c}{Preservation} & \multicolumn{4}{c|}{Efficiency (DiT)} & \multicolumn{3}{c}{Quality} & \multicolumn{2}{c}{Preservation} & \multicolumn{4}{c}{Efficiency (DiT)} \\
    \cmidrule(lr){2-2}\cmidrule(lr){3-4}\cmidrule(lr){5-8}\cmidrule(lr){9-11}\cmidrule(lr){12-13}\cmidrule(lr){14-17}
     & GPT-4o$\uparrow$ & Unedited (\%) & PSNR$\uparrow$ & Time (s)$\downarrow$ & TFLOPs$\downarrow$ & Speed-up$\uparrow$ & GM$\uparrow$ & SC$\uparrow$ & PQ$\uparrow$ & O$\uparrow$ & Unedited (\%)& PSNR$\uparrow$ & Time (s)$\downarrow$ & TFLOPs$\downarrow$ & Speed-up$\uparrow$ & GM$\uparrow$ \\
    \hline
    Klein-9B~\cite{flux-2-2025}      & \textbf{4.585} & 58.56 & 30.06 & 2.244 & 634.2 & 1.000$\times$ & 1.000$\times$ & \textbf{8.257} & 6.808 & \underline{7.120} & 63.92 & 30.85 & 2.085 & 586.3 & 1.000$\times$ & 1.000$\times$ \\
    RegionE~\cite{chen2025regione}   & 4.572 & 58.77 & 30.11 & 1.405 & 387.5 & 1.637$\times$ & 1.646$\times$ & \underline{8.213} & \textbf{6.851} & \textbf{7.136} & 63.02 & 30.89 & 1.299 & 355.9 & 1.647$\times$ & 1.652$\times$ \\
    SpotEdit~\cite{qin2026spotedit}  & 4.274 & \textbf{61.86} & \textbf{31.59} & \underline{1.017} & \underline{266.8} & \underline{2.377$\times$} & \underline{2.445$\times$} & 7.889 & 6.710 & 6.794 & \textbf{73.16} & \textbf{34.13} & \underline{0.882} & \underline{226.1} & \underline{2.593$\times$} & \underline{2.611$\times$} \\
    Ours                             & \underline{4.578} & \underline{61.13} & \underline{31.15} & \textbf{0.792} & \textbf{216.1} & \textbf{2.934$\times$} & \textbf{3.335$\times$} & 8.035 & \underline{6.822} & 6.983 & \underline{71.03} & \underline{33.56} & \textbf{0.686} & \textbf{185.9} & \textbf{3.154$\times$} & \textbf{3.458$\times$} \\
    \hline
    \end{tabular}%
    }
\end{table*}

\begin{figure}[t]
    \centering
    \includegraphics[width=\linewidth]{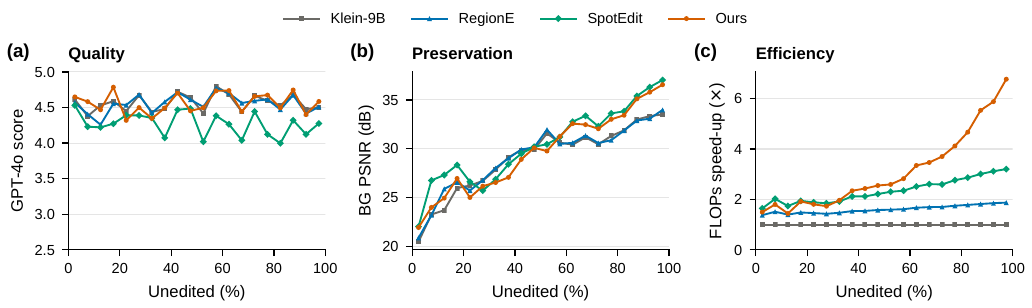}
    \vspace{-5mm}
    \caption{\textbf{Larger gains on smaller edits.} (a)~Quality, (b)~Preservation, and (c)~Efficiency
     on ImgEdit-Bench against the unedited area of the edit (higher = smaller edit). 
     Items are grouped into 5\% intervals; each point is the mean over the interval.}
    \label{fig:plots}
    \vspace{-5mm}
\end{figure}

\begin{table}[t]
    \centering\setlength{\tabcolsep}{3pt}
    \setlength{\aboverulesep}{0pt}\setlength{\belowrulesep}{0pt}\setlength{\extrarowheight}{1pt}
    \caption{
        \textbf{Quantitative evaluation of video editing.} Best in \textbf{bold}.
    }
    \vspace{-2mm}
    \label{tab:video_quant}
    \resizebox{1.0\linewidth}{!}{%
    \begin{tabular}{l|ccccccc}
    \hline
    \multirow{2}{*}{Method} & \multicolumn{1}{c}{Quality} & \multicolumn{2}{c}{Preservation} & \multicolumn{4}{c}{Efficiency (DiT)} \\
    \cmidrule(lr){2-2}\cmidrule(lr){3-4}\cmidrule(lr){5-8}
     & GPT-4o$\uparrow$ & Unedited (\%)$\uparrow$ & PSNR$\uparrow$ & Time (s)$\downarrow$ & TFLOPs$\downarrow$ & Speed-up$\uparrow$ & GM$\uparrow$ \\
    \hline
    EditAnything~\cite{dosanjos2026editanything} & \textbf{4.174} & 61.94 & 31.26 & 5.265 & 1338.1 & 1.000$\times$ & 1.000$\times$ \\
    Ours                                         & 4.172 & \textbf{67.89} & \textbf{32.75} & \textbf{2.093} & \textbf{405.6} & \textbf{3.299$\times$} & \textbf{3.357$\times$} \\
    \hline
    \end{tabular}%
    \vspace{-5mm}
    }
\end{table}

In Fig.~\ref{fig:qual_klein} and Fig.~\ref{fig:qual_kontext}, we provide efficiency metrics under each edit.
While RegionE~\cite{chen2025regione} and SpotEdit~\cite{qin2026spotedit} are faster than the base model, the gain for small edits is limited.
On the other hand, our input token length is roughly proportional to the edit map size, and achieves 7.1$\times$ and 8.8$\times$ TFLOPs speed-ups for tiny edits (Fig.~\ref{fig:qual_klein}E and Fig.~\ref{fig:qual_kontext}E).

The quantitative metrics are shown in Tab.~\ref{tab:quantitative} and Tab.~\ref{tab:video_quant}.
Our method achieves comparable quality with the base model, showing that the reduced computation does not lead to quality loss.
In terms of preservation quality, our method keeps the unedited tokens intact, therefore guaranteeing better PSNR than the base model.
Please note that while SpotEdit~\cite{qin2026spotedit} enforces constant unedited tokens, it often performs weaker edits, deviating less from the input, leading to lower quality metrics but higher PSNR.
We split the test samples in ImgEdit~\cite{ye2026imgedit} according to the unedited area of the base model, from 0\% (large edit) to 100\% (tiny edit), and plot the quality, preservation, and efficiency metrics in Fig.~\ref{fig:plots}.
We show that \method's quality is comparable to or better than the baselines across all edit sizes. 
The preservation outperforms the base model and~\cite{chen2025regione} steadily for small edits (i.e., unedited $\geq 60\%$).
Crucially, \method's efficiency scales significantly better than baselines~\cite{qin2026spotedit, chen2025regione} for small edits (Fig.~\ref{fig:plots}(c)), supported by the larger efficiency gain in speed-up geometric mean (GM) (Tab.~\ref{tab:quantitative}).

\subsection{Creative Editing Applications}

\paragraph{Multi-turn Editing.}

\begin{figure*}[t]
    \centering
    \setlength{\tabcolsep}{0.5pt}
    \renewcommand{\arraystretch}{0.5}
    \begin{tabular}{c@{\hspace{3pt}}ccccccccc}
    \scriptsize Input &
     &
    \scriptsize Iter 1 &
    \scriptsize Iter 2 &
    \scriptsize Iter 3 &
    \scriptsize Iter 8 &
    \scriptsize Iter 13 &
    \scriptsize Iter 18 &
    \scriptsize Iter 23 &
    \scriptsize Iter 28 \\[2pt]
    \frame{\includegraphics[width=0.105\textwidth]{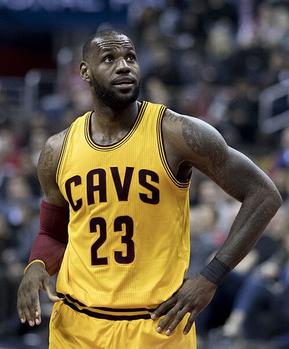}} &
    \raisebox{0.059\textwidth}[0pt][0pt]{\rotatebox[origin=c]{90}{\scriptsize Klein-9B~\cite{flux-2-2025}}} &
    \frame{\includegraphics[width=0.105\textwidth]{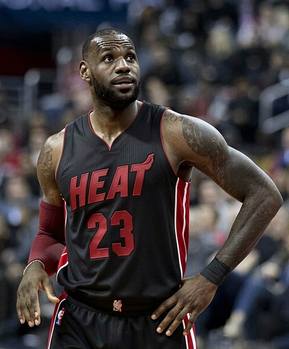}} &
    \frame{\includegraphics[width=0.105\textwidth]{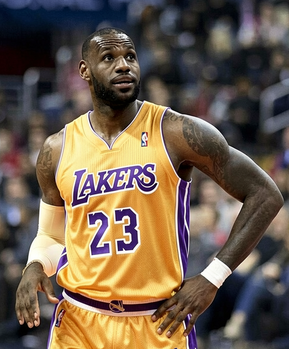}} &
    \frame{\includegraphics[width=0.105\textwidth]{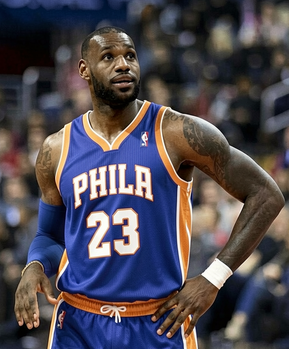}} &
    \frame{\includegraphics[width=0.105\textwidth]{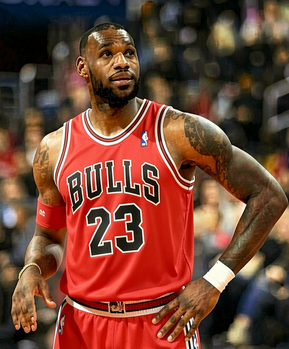}} &
    \frame{\includegraphics[width=0.105\textwidth]{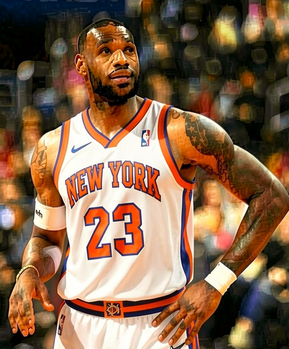}} &
    \frame{\includegraphics[width=0.105\textwidth]{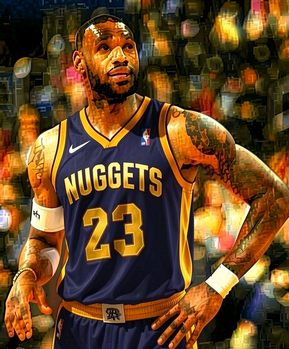}} &
    \frame{\includegraphics[width=0.105\textwidth]{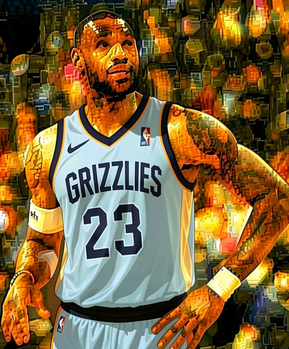}} &
    \frame{\includegraphics[width=0.105\textwidth]{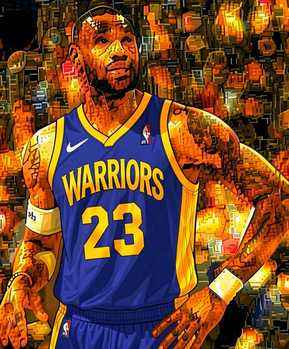}} \\

    \raisebox{0.119\textwidth}[0pt][0pt]{\parbox[t]{0.105\textwidth}{\raggedright\tiny ``Change his basketball jersey and shorts to a $\langle$\textit{team}$\rangle$ uniform: a $\langle$\textit{colour}$\rangle$ jersey with ``$\langle$\textit{WORD}$\rangle$'' across the chest in $\langle$\textit{colour}$\rangle$ letters above the number 23. Keep his face, pose, arms, and the background unchanged.''}} &
    \raisebox{0.059\textwidth}[0pt][0pt]{\rotatebox[origin=c]{90}{\scriptsize Ours}} &
    \frame{\includegraphics[width=0.105\textwidth]{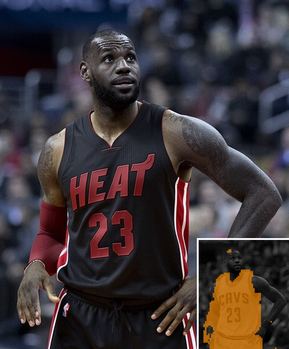}} &
    \frame{\includegraphics[width=0.105\textwidth]{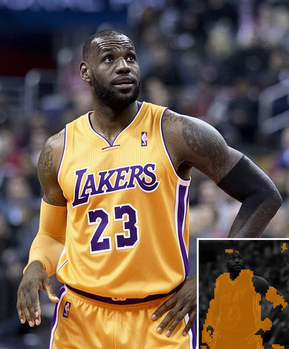}} &
    \frame{\includegraphics[width=0.105\textwidth]{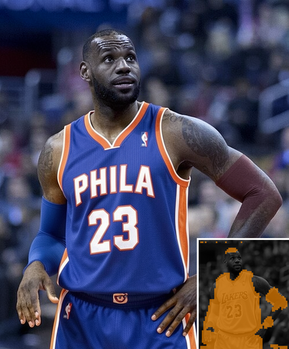}} &
    \frame{\includegraphics[width=0.105\textwidth]{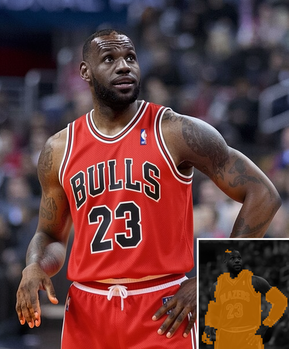}} &
    \frame{\includegraphics[width=0.105\textwidth]{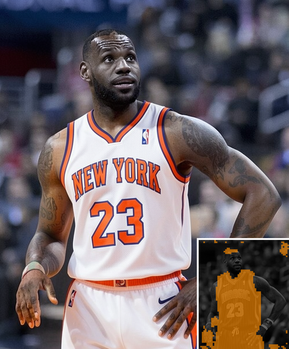}} &
    \frame{\includegraphics[width=0.105\textwidth]{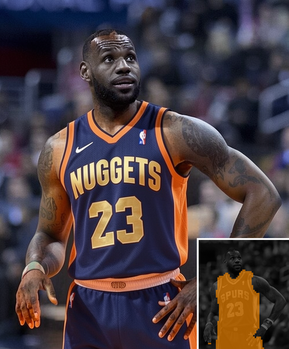}} &
    \frame{\includegraphics[width=0.105\textwidth]{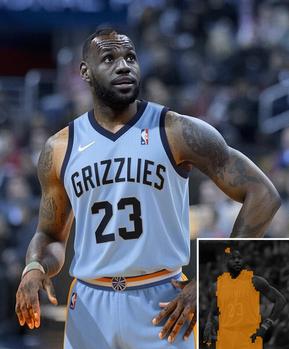}} &
    \frame{\includegraphics[width=0.105\textwidth]{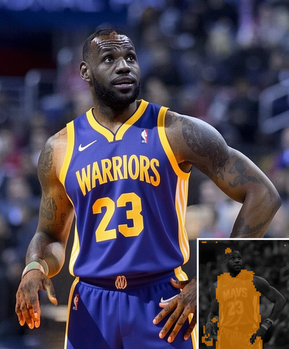}} \\
    \end{tabular}
    \caption{\textbf{Multi-turn editing.} 
    Thirty successive edits of the input photo change the jersey to every NBA team (Heat, Lakers, 76ers, \ldots; turns up to 28 shown), 
    each applied to the previous turn's latents without a VAE round trip. Klein-9B regenerates the whole image every turn and drifts (oversaturated background, over-sharpened skin); 
    ours recomputes only the tokens in its predicted map (bottom right corners, \multiTurnTokenPct{}\% of the tokens per turn on average) and leaves the others untouched, 
    with \multiTurnSpeedup lower DiT time per turn (0.871\,s vs.\ 2.253\,s).}
    \label{fig:multi_turn}
\end{figure*}

Precise editing is crucial for multi-turn editing. 
In Fig.~\ref{fig:multi_turn}, we apply successive edits to change the basketball player's jersey to different teams. 
The base model~\cite{flux-2-2025} succeeds in the first few rounds, but the error accumulates in later edits, degrading image quality greatly after the 13th iteration. 
In contrast, since \method restricts the edit to the identified region (see maps, \multiTurnTokenPct{}\% tokens), the background tokens remain intact across all thirty edits, maintaining the image quality and player identity throughout.
Furthermore, the edit takes 0.87 seconds, a \multiTurnSpeedup speedup.
The model is never trained on such multi-turn editing tasks or datasets; the results show the effectiveness of our design for precise, multi-turn editing.

\paragraph{Controllable Map-guided Editing.}

\begin{figure}[t]
    \centering
    \setlength{\tabcolsep}{0.5pt}
    \renewcommand{\arraystretch}{0.5}
    \resizebox{1.0\linewidth}{!}{%
    \begin{tabular}{ccccc}

    \frame{\includegraphics[width=0.4\linewidth]{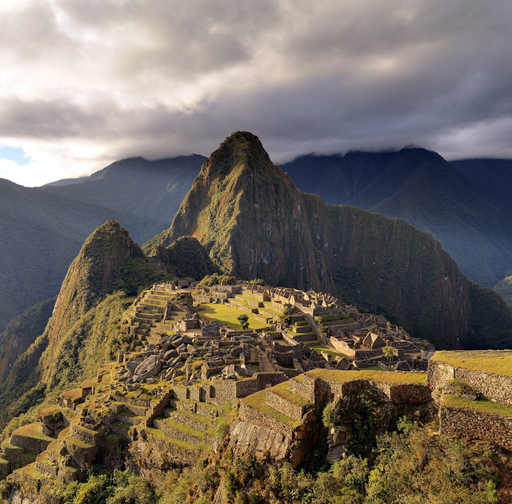}} &
    \frame{\includegraphics[width=0.4\linewidth]{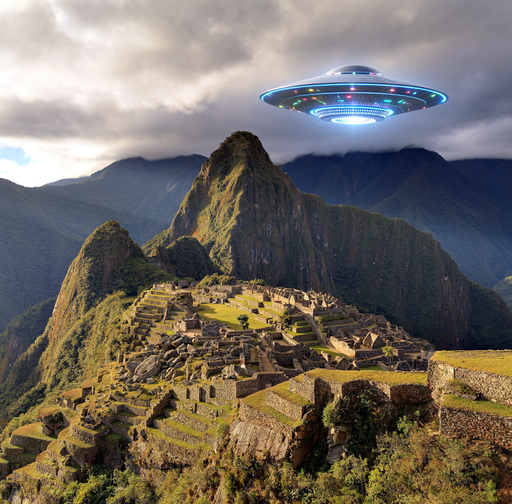}} &
    \frame{\includegraphics[width=0.4\linewidth]{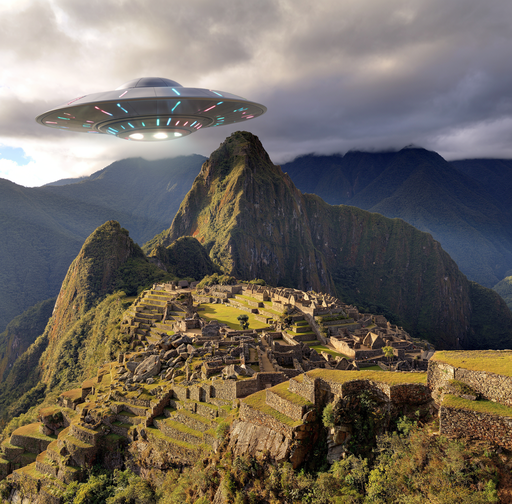}} &
    \frame{\includegraphics[width=0.4\linewidth]{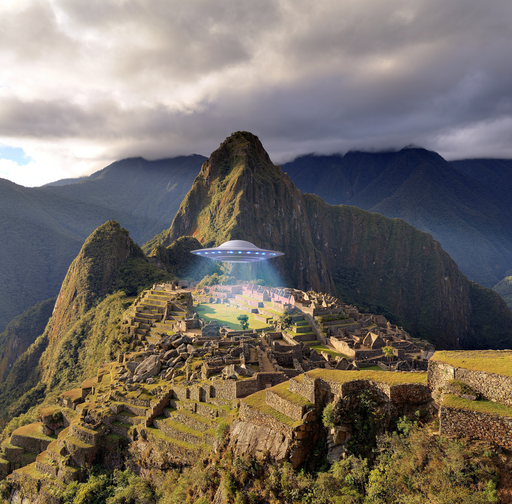}} &
    \frame{\includegraphics[width=0.4\linewidth]{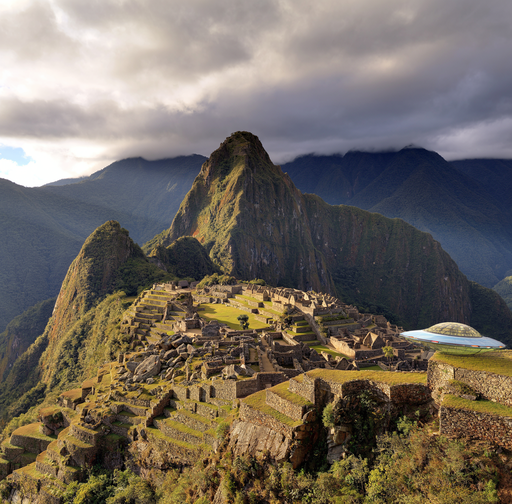}}\\
    
    \raisebox{0.055\textwidth}[0pt][0pt]{\parbox{0.112\textwidth}{\centering ``Add a UFO''}} &
    \frame{\includegraphics[width=0.4\linewidth]{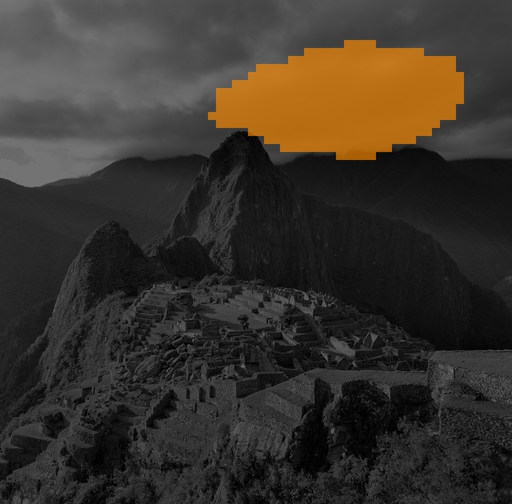}} &
    \frame{\includegraphics[width=0.4\linewidth]{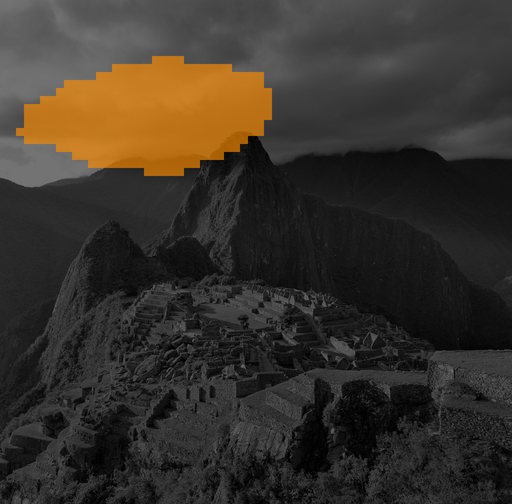}} &
    \frame{\includegraphics[width=0.4\linewidth]{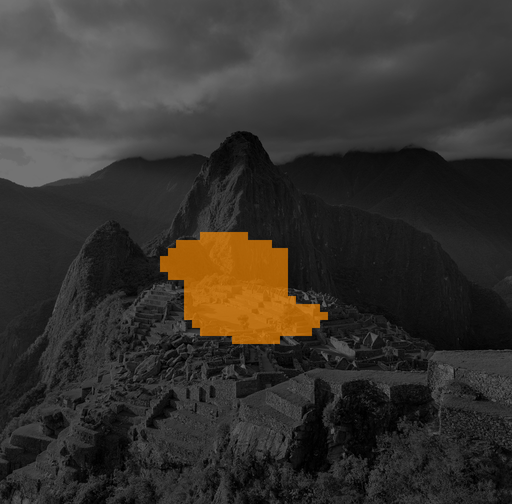}} &
    \frame{\includegraphics[width=0.4\linewidth]{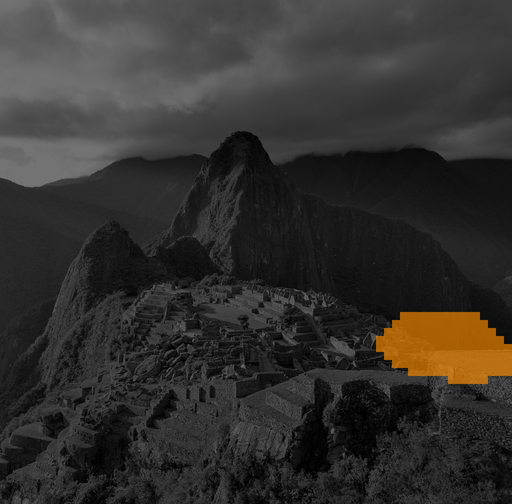}} \\[1pt]
    \parbox[t]{0.112\textwidth}{\centering Input} &
    \parbox[t]{0.112\textwidth}{\centering Predicted} &
    \parbox[t]{0.112\textwidth}{\centering Move left} &
    \parbox[t]{0.112\textwidth}{\centering Hover} &
    \parbox[t]{0.112\textwidth}{\centering On terrace} \\
    \end{tabular}
    }
    \caption{\textbf{Controlling the edit through the map.} Replacing the predicted map with a user-edited one steers the sparse editor, with the same instruction and seed. Moving and resizing the map places the UFO elsewhere, and on the ground it emits a light beam or rests on the terrace with a contact shadow. 
    }
    \label{fig:control}
    \vspace{-2mm}
\end{figure}
In Fig.~\ref{fig:control}, we show that \method allows users to change editing results by directly controlling the edit maps.
For instance, if the user is not satisfied with the predicted map (Fig.~\ref{fig:control}), the user can directly relocate, resize, or redraw the edit map, and the sparse editor produces results that follow both prompt and map guidance. 
Please see \suppref{sec:supp_map_guided} for more results.
Although the model is never trained to follow mask guidance with mask tokens, the sparse editor learns to follow editing instructions by editing the given sparse tokens, which is a new capacity that the base model lacks.

\subsection{Ablation Study}
We perform an ablation study on ImgEdit-Bench in Tab.~\ref{tab:ablation}, and compare with two variants: 
(1) \emph{w/ step-0 map}: removes the map predictor and follows SpotEdit~\cite{qin2026spotedit} to select edit tokens. 
(2) \emph{w/ frozen editor}: uses the frozen base model for sparse editing with KV cache. 
While (1) increases the PSNR with input, its lower quality score shows that the step-0 map is inaccurate and does not cover all necessary tokens for the edit. 
The step-0 map is also more expensive than our map prediction, damaging efficiency. 
The observation aligns with Tab.~\ref{tab:quantitative}.
(2) shares the same model architecture and inference procedure as the full pipeline. 
Without distillation, the sparse token inputs and cached KV in early steps are never seen during training, leading to low-quality metrics and poor preservation.
The ablation study demonstrates that properly distilling the map predictor and sparse editor is essential for our method.

\begin{table}[t]
    \centering\setlength{\tabcolsep}{3pt}
    \setlength{\aboverulesep}{0pt}\setlength{\belowrulesep}{0pt}\setlength{\extrarowheight}{1pt}
    \caption{
        \textbf{Ablation study}. \emph{w/ step-0 map}: the edit map comes from a full-resolution base-model step at $t = 1$, thresholded with SpotEdit's criterion~\cite{qin2026spotedit} (LPIPS between the predicted clean latent and the input), instead of our map predictor; our sparse editor then edits it. \emph{w/ frozen editor}: our predicted map, edited by the base model without fine-tuning (same mixed reference and K/V cache). Best in \textbf{bold}, second best \underline{underlined}.
    }
    \vspace{-2mm}
    \label{tab:ablation}
    \resizebox{1.0\linewidth}{!}{%
    \begin{tabular}{l|ccccccc}
    \hline
    \multirow{2}{*}{Method} & \multicolumn{1}{c}{Quality} & \multicolumn{2}{c}{Preservation} & \multicolumn{4}{c}{Efficiency (DiT)} \\
    \cmidrule(lr){2-2}\cmidrule(lr){3-4}\cmidrule(lr){5-8}
     & GPT-4o$\uparrow$ & Unedited (\%)$\uparrow$ & PSNR$\uparrow$ & Time (s)$\downarrow$ & TFLOPs$\downarrow$ & Speed-up$\uparrow$ & GM$\uparrow$ \\
    \hline
    w/ step-0 map                & \underline{4.494} & \textbf{63.21} & \textbf{31.97} & 1.174 & \underline{321.7} & \underline{1.971$\times$} & \underline{2.065$\times$} \\
    w/ frozen editor             & 3.962 & 59.18 & 31.04 & \textbf{0.790} & \textbf{216.1} & \textbf{2.934$\times$} & \textbf{3.335$\times$} \\
    Ours                         & \textbf{4.578} & \underline{61.13} & \underline{31.15} & \underline{0.792} & \textbf{216.1} & \textbf{2.934$\times$} & \textbf{3.335$\times$} \\
    \hline
    \end{tabular}%
    \vspace{-5mm}
    }
\end{table}
\section{Conclusion and Limitations}
\label{sec:conclusion}

We present \method, an editing framework that regenerates only the tokens an edit changes.
The map predictor, repurposed from the pretrained editing DiT, predicts the edit map in a single forward pass. 
The sparse editor denoises only the tokens in the map and copies the rest from the input.
Both modules are trained on edit maps that the pretrained model itself produces, so no annotated masks are needed.
As a result, the compute follows the size of the edit and the unedited tokens are kept exactly, producing high-quality, precise, efficient, and controllable editing.
The model enables map-guided and multi-turn editing.

\paragraph{Limitations.}
The efficiency gain depends on the size of the edit.
For an edit that changes the whole image, such as a style transfer, the edit map covers nearly all tokens, so the sparse editor processes almost the full sequence and \method gains little efficiency over the base model.
We analyze failure cases and future work in \suppref{sec:future}.

\paragraph{Acknowledgment}
This project is supported by NSF Awards 2331878, 2340254, 2312102, 2414227, and 2404385. 
We greatly appreciate the NCSA for providing computing resources, and Airbrush (Pixocial) for the gifts.

{
    \small
    \bibliographystyle{ieeenat_fullname}
    \bibliography{main}
}

\clearpage
\maketitlesupplementary
\appendix
\setcounter{figure}{0}
\setcounter{table}{0}
\setcounter{equation}{0}
\renewcommand{\thefigure}{S\arabic{figure}}
\renewcommand{\thetable}{S\arabic{table}}
\renewcommand{\theequation}{S\arabic{equation}}
\renewcommand{\theHfigure}{S\arabic{figure}}
\renewcommand{\theHtable}{S\arabic{table}}
\renewcommand{\theHequation}{S\arabic{equation}}

In the supplementary material, we provide an evaluation of edit map prediction in Sec.~\ref{sec:edit_map}. 
We include additional results on multi-turn editing, map-guided editing, and quantitative evaluation in Sec.~\ref{sec:add_results}. 
In Sec.~\ref{sec:impl_detail}, we describe the implementation details of edit map labels, training, and evaluation metrics. 
In Sec.~\ref{sec:future}, we analyze some failure cases and future directions. 

\section{Evaluation of Edit Map Prediction}
\label{sec:edit_map}

\begin{figure*}[t]
    \centering
    \setlength{\tabcolsep}{0.5pt}
    \renewcommand{\arraystretch}{0.5}
    \begin{tabular}{ccc@{\hspace{3pt}}cc@{\hspace{3pt}}cc@{\hspace{3pt}}cc}
     &
    \multicolumn{2}{c}{\parbox[b]{0.235\textwidth}{\centering\scriptsize ``replace the mouse with a hamster''}} &
    \multicolumn{2}{c}{\parbox[b]{0.235\textwidth}{\centering\scriptsize ``Add a boat''}} &
    \multicolumn{2}{c}{\parbox[b]{0.235\textwidth}{\centering\scriptsize ``Let the water tank have a lid''}} &
    \multicolumn{2}{c}{\parbox[b]{0.235\textwidth}{\centering\scriptsize ``Let's add a hat to the boy''}} \\[2pt]
    \raisebox{0.04\textwidth}[0pt][0pt]{\rotatebox[origin=c]{90}{\scriptsize \shortstack{Input \&\\Annotated mask}}} &
    \frame{\includegraphics[height=0.117\textwidth]{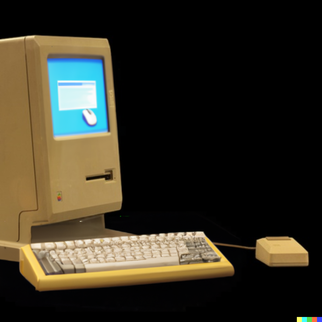}} &
    \frame{\includegraphics[height=0.117\textwidth]{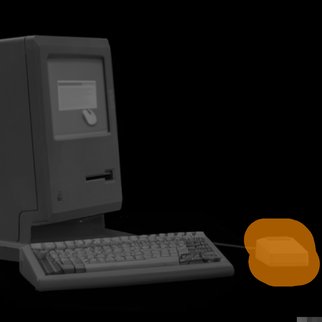}} &
    \frame{\includegraphics[height=0.117\textwidth]{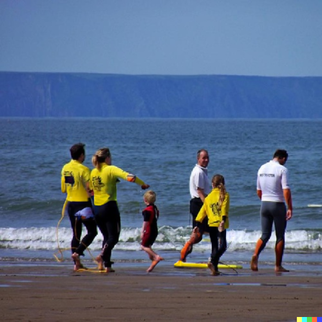}} &
    \frame{\includegraphics[height=0.117\textwidth]{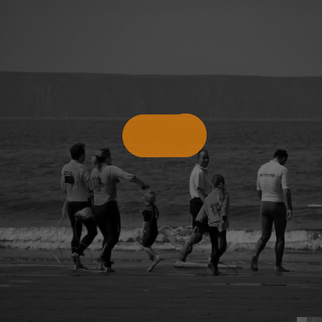}} &
    \frame{\includegraphics[height=0.117\textwidth]{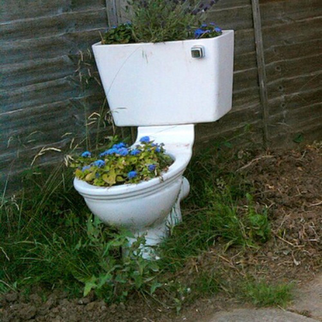}} &
    \frame{\includegraphics[height=0.117\textwidth]{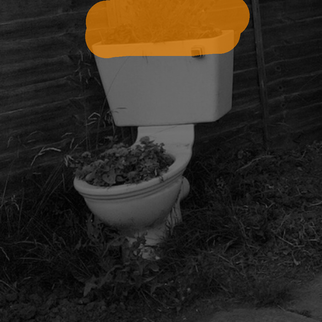}} &
    \frame{\includegraphics[height=0.117\textwidth]{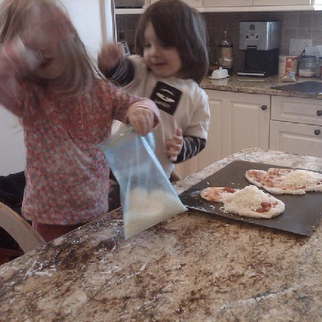}} &
    \frame{\includegraphics[height=0.117\textwidth]{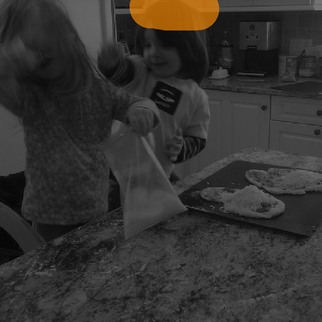}} \\
    \raisebox{0.055\textwidth}[0pt][0pt]{\rotatebox[origin=c]{90}{\scriptsize RegionE~\cite{chen2025regione}}} &
    \frame{\includegraphics[height=0.117\textwidth]{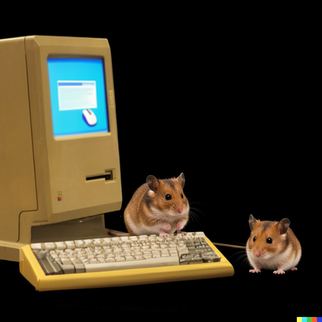}} &
    \frame{\includegraphics[height=0.117\textwidth]{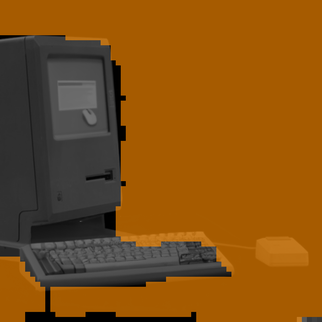}} &
    \frame{\includegraphics[height=0.117\textwidth]{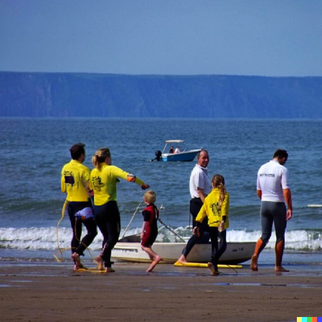}} &
    \frame{\includegraphics[height=0.117\textwidth]{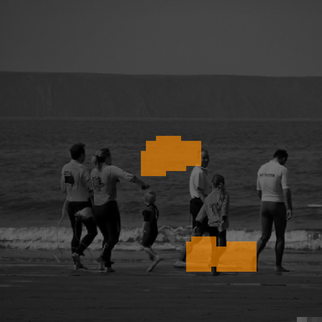}} &
    \frame{\includegraphics[height=0.117\textwidth]{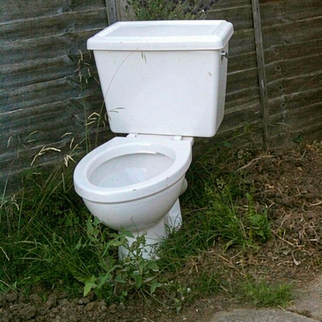}} &
    \frame{\includegraphics[height=0.117\textwidth]{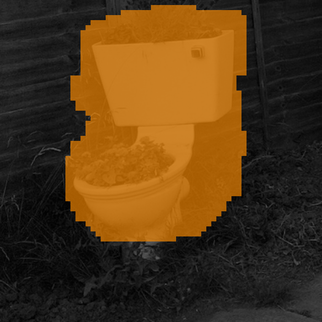}} &
    \frame{\includegraphics[height=0.117\textwidth]{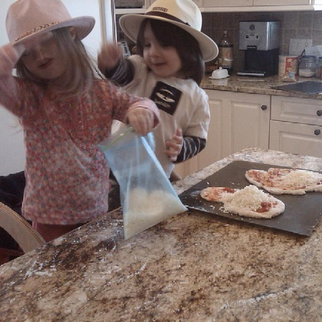}} &
    \frame{\includegraphics[height=0.117\textwidth]{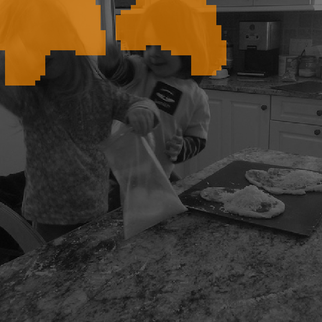}} \\
    \raisebox{0.055\textwidth}[0pt][0pt]{\rotatebox[origin=c]{90}{\scriptsize SpotEdit~\cite{qin2026spotedit}}} &
    \frame{\includegraphics[height=0.117\textwidth]{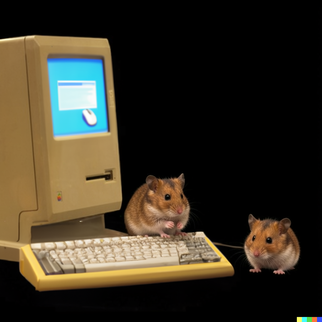}} &
    \frame{\includegraphics[height=0.117\textwidth]{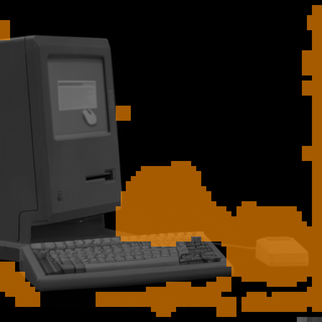}} &
    \frame{\includegraphics[height=0.117\textwidth]{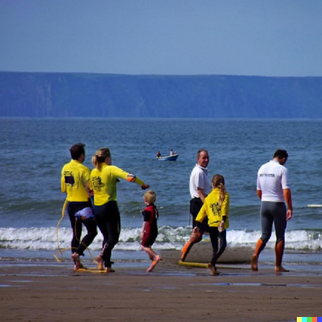}} &
    \frame{\includegraphics[height=0.117\textwidth]{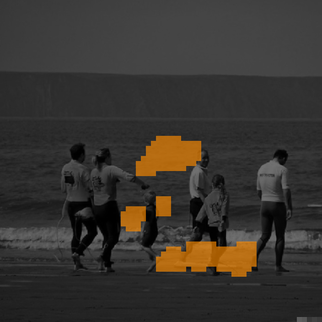}} &
    \frame{\includegraphics[height=0.117\textwidth]{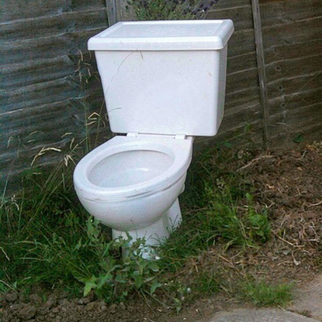}} &
    \frame{\includegraphics[height=0.117\textwidth]{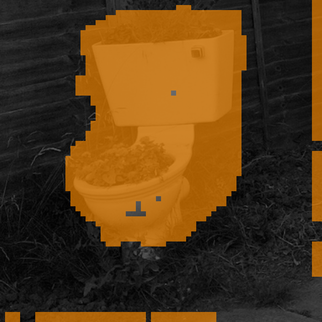}} &
    \frame{\includegraphics[height=0.117\textwidth]{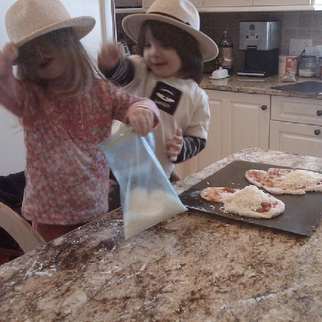}} &
    \frame{\includegraphics[height=0.117\textwidth]{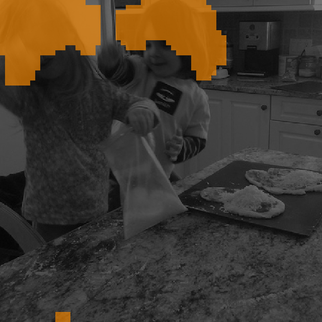}} \\
    \raisebox{0.055\textwidth}[0pt][0pt]{\rotatebox[origin=c]{90}{\scriptsize \method (Ours)}} &
    \frame{\includegraphics[height=0.117\textwidth]{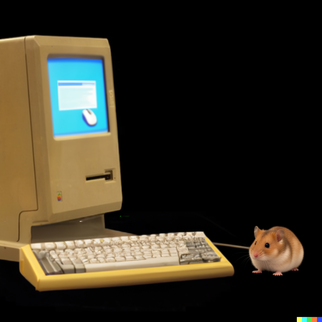}} &
    \frame{\includegraphics[height=0.117\textwidth]{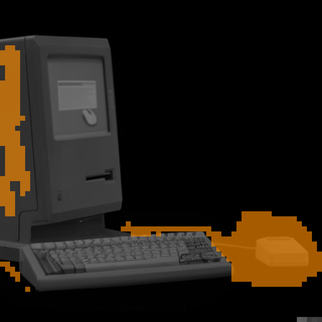}} &
    \frame{\includegraphics[height=0.117\textwidth]{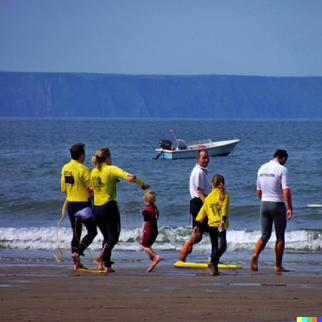}} &
    \frame{\includegraphics[height=0.117\textwidth]{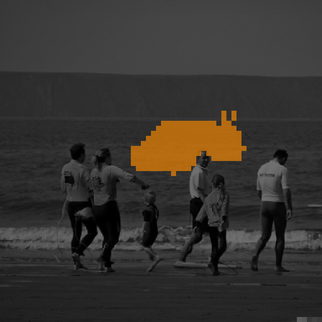}} &
    \frame{\includegraphics[height=0.117\textwidth]{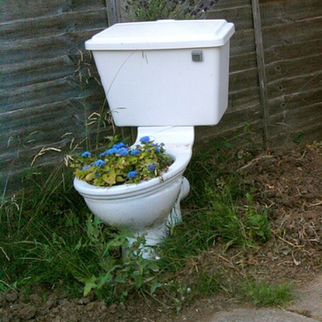}} &
    \frame{\includegraphics[height=0.117\textwidth]{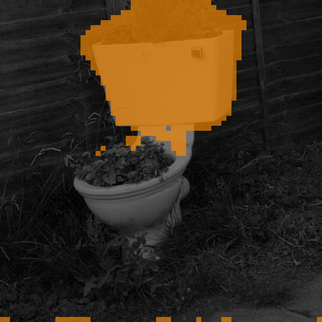}} &
    \frame{\includegraphics[height=0.117\textwidth]{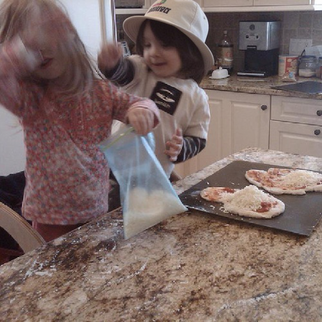}} &
    \frame{\includegraphics[height=0.117\textwidth]{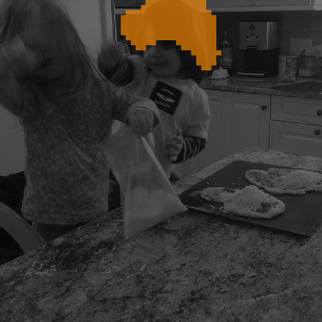}} \\
     &
    \scriptsize Edit &
    \scriptsize Map &
    \scriptsize Edit &
    \scriptsize Map &
    \scriptsize Edit &
    \scriptsize Map &
    \scriptsize Edit &
    \scriptsize Map \\
    \end{tabular}
    \caption{\textbf{Edit maps on MagicBrush.} Top: the input and MagicBrush's annotated edit mask. Below, per method: the edit (left) and the region it computes (right, orange). The baselines' regions spread beyond the target, and their edits add a second object or change a neighbor (a second hamster, a boat on the beach, a hat on the girl, the flowers removed from the bowl); our map stays on the target, which keeps the rest of the image intact.}
    \label{fig:magicbrush}
\end{figure*}

To evaluate the edit map prediction accuracy, we compare our method with baselines~\cite{qin2026spotedit, chen2025regione} on MagicBrush benchmark~\cite{Zhang2023MagicBrush}, which includes human-annotated edit masks for image editing.
All methods run on the test split, which contains 1{,}053 tuples of input, output, and mask. 
On average, the annotated mask covers around 15.2\% of the image. 
The same random seeds are used for all methods, ensuring fair comparison.

\paragraph{Qualitative Results.}
Fig.~\ref{fig:magicbrush} compares the edit map prediction and editing quality. 
RegionE~\cite{chen2025regione} and SpotEdit~\cite{qin2026spotedit} estimate the edit region from the early denoising steps. While their maps roughly cover the edit region, the maps also tend to include unedited regions.
This guides the model to accidentally insert a second object or remove existing content.
By comparison, \method estimates accurate edit maps with the proposed map predictor. 
The predicted map also aligns better with the human-annotated ones. 
Therefore, the sparse editor precisely edits the image by following the prompt, without changing unedited regions.

\paragraph{Quantitative Results.}
Tab.~\ref{tab:quant_magicbrush} evaluates and compares the quality, edit map accuracy, preservation, and efficiency. 
The map accuracy is calculated with the human-annotated edit mask in MagicBrush~\cite{Zhang2023MagicBrush}, which is independent of the method. 
\method estimates the most accurate edit maps, achieving best mIoU and F1 score, indicating better alignment with human intention for image editing.
Additionally, our map predictor is the most efficient. 
The map is predicted at low resolution with a single forward pass, achieving the lowest map TFLOPs.
The advantage is even stronger with a multi-step editing model (Kontext~\cite{labs2025flux}, 28 steps). 
While baselines~\cite{qin2026spotedit, chen2025regione} require a few denoising steps, \method predicts more accurately with only 4.67\% or less compute.  

We evaluate the preservation quality by calculating the PSNR and SSIM outside the human-annotated masks, which are the same pixels for every method.
On all edits, \method achieves the best preservation on \klein and the second best on \kontext, with comparable editing quality (GPT-4o score).
However, a method can also preserve more pixels by leaving part of an edit undone, which lowers its quality instead.
Tab.~\ref{tab:pres_magicbrush} therefore repeats the comparison on the edits that every method completes successfully (\presSuccessKlein edits on \klein and \presSuccessKontext on \kontext).
On these edits, \method achieves the best PSNR on both base models, showing that its preservation does not come from weaker edits.
Furthermore, \method achieves the best efficiency, evaluated by DiT TFLOPs, DiT runtime, and end-to-end (E2E) runtime. The speed-up from the base model ranges from 2.8$\times$ to 4.67$\times$, outperforming baselines by a large margin.

\begin{table}[t]
    \centering\setlength{\tabcolsep}{4pt}
    \setlength{\aboverulesep}{0pt}\setlength{\belowrulesep}{0pt}\setlength{\extrarowheight}{1pt}
    \caption{
        \textbf{Preservation on MagicBrush.} PSNR (dB) and SSIM of the edit against the input outside MagicBrush's annotated edit mask, the same pixels for every method. All edits: the 1{,}053 test edits. Successful edits: the edits that every method of the block completes successfully (GPT-4o score of at least 4 of 5, mean of three judge runs), 666 edits for Klein-9B and 365 for Kontext, so a method cannot gain preservation by leaving an edit undone. Per base model, best in \textbf{bold}, second best \underline{underlined}.
    }
    \label{tab:pres_magicbrush}
    \resizebox{0.8\linewidth}{!}{%
    \begin{tabular}{l|cc|cc}
    \hline
    \multirow{2}{*}{Method} & \multicolumn{2}{c}{All edits} & \multicolumn{2}{c}{Successful edits} \\
     & PSNR$\uparrow$ & SSIM$\uparrow$ & PSNR$\uparrow$ & SSIM$\uparrow$ \\
    \hline
    Klein-9B~\cite{flux-2-2025} & 25.11 & 0.895 & 25.34 & 0.894 \\
    RegionE~\cite{chen2025regione} & 25.77 & 0.903 & 25.99 & 0.901 \\
    SpotEdit~\cite{qin2026spotedit} & \underline{27.55} & \underline{0.925} & \underline{27.72} & \underline{0.924} \\
    Ours & \textbf{28.14} & \textbf{0.930} & \textbf{28.28} & \textbf{0.929} \\
    \hline
    Kontext~\cite{labs2025flux} & 26.70 & 0.908 & 26.74 & 0.922 \\
    RegionE~\cite{chen2025regione} & 26.68 & 0.909 & 26.70 & 0.922 \\
    SpotEdit~\cite{qin2026spotedit} & \textbf{27.95} & \textbf{0.920} & \underline{27.98} & \textbf{0.934} \\
    Ours & \underline{27.62} & \underline{0.917} & \textbf{28.17} & \underline{0.933} \\
    \hline
    \end{tabular}%
    }
\end{table}

\begin{table*}[t]
    \centering\setlength{\tabcolsep}{3pt}
    \setlength{\aboverulesep}{0pt}\setlength{\belowrulesep}{0pt}\setlength{\extrarowheight}{1pt}
    \caption{
        \textbf{Quantitative comparison on MagicBrush.} MagicBrush test set, 1,053 edits, on Klein-9B (top) and Kontext (bottom). Quality: GPT-4o (1--5), mean of three judge runs, averaged over edits. Edit map: each method's edit map against MagicBrush's annotated edit mask (per-edit IoU and F1). Preservation: PSNR (dB) and SSIM of the edit against the input outside the annotated mask (the same pixels for every method). Efficiency: Map TFLOPs = compute spent until the edit region is decided (RegionE and SpotEdit: their dense steps before the region is fixed, Klein-9B: the first step, Kontext: RegionE's six warm-up steps and SpotEdit's four initial steps; ours: the map predictor); DiT runtime and TFLOPs per edit (text encoder and VAE excluded); end-to-end runtime from input image to output image; in parentheses, the speed-up = base model's mean / method's mean. Per base model, best in \textbf{bold}, second best \underline{underlined}.
    }
    \label{tab:quant_magicbrush}
    \resizebox{1.0\linewidth}{!}{%
    \begin{tabular}{l|ccccccccc}
    \hline
    \multirow{2}{*}{Method} & \multicolumn{1}{c}{Quality} & \multicolumn{2}{c}{Edit map vs.\ GT mask} & \multicolumn{2}{c}{Preservation} & \multicolumn{4}{c}{Efficiency} \\
    \cmidrule(lr){2-2}\cmidrule(lr){3-4}\cmidrule(lr){5-6}\cmidrule(lr){7-10}
     & GPT-4o$\uparrow$ & mIoU$\uparrow$ & F1$\uparrow$ & PSNR$\uparrow$ & SSIM$\uparrow$ & Map TFLOPs$\downarrow$ & DiT TFLOPs$\downarrow$ & DiT Time (s)$\downarrow$ & E2E Time (s)$\downarrow$ \\
    \hline
    Klein-9B~\cite{flux-2-2025}     & \underline{4.467} & --                & --                & 25.11             & 0.895             & --                & 645.1 (1.00$\times$)              & 2.282 (1.00$\times$)             & 2.545 (1.00$\times$)             \\
    RegionE~\cite{chen2025regione}  & \textbf{4.476}    & \underline{0.402} & \underline{0.520} & 25.77             & 0.903             & \underline{161.3} & 377.0 (1.71$\times$)              & 1.374 (1.66$\times$)             & 1.639 (1.55$\times$)             \\
    SpotEdit~\cite{qin2026spotedit} & 4.185             & 0.398             & 0.516             & \underline{27.55} & \underline{0.925} & 168.0             & \underline{245.4 (2.63$\times$)}  & \underline{0.952 (2.40$\times$)} & \underline{1.219 (2.09$\times$)} \\
    \method (Ours)                            & 4.409             & \textbf{0.406}    & \textbf{0.522}    & \textbf{28.14}    & \textbf{0.930}    & \textbf{39.23}    & \textbf{165.1 (3.91$\times$)}     & \textbf{0.616 (3.71$\times$)}    & \textbf{0.910 (2.80$\times$)}    \\
    \hline
    Kontext~\cite{labs2025flux}     & \textbf{3.749}    & --                & --                & 26.70             & 0.908             & --                & 4632.8 (1.00$\times$)             & 17.84 (1.00$\times$)             & 18.11 (1.00$\times$)             \\
    RegionE~\cite{chen2025regione}  & 3.709             & \underline{0.318} & \underline{0.412} & 26.68             & 0.909             & 992.8             & \underline{1605.6 (2.89$\times$)} & \underline{6.728 (2.65$\times$)} & \underline{7.005 (2.59$\times$)} \\
    SpotEdit~\cite{qin2026spotedit} & 3.706             & 0.306             & 0.398             & \textbf{27.95}    & \textbf{0.920}    & \underline{806.6} & 1642.4 (2.82$\times$)             & 9.389 (1.90$\times$)             & 9.674 (1.87$\times$)             \\
    \method (Ours)                            & \underline{3.722} & \textbf{0.324}    & \textbf{0.436}    & \underline{27.62} & \underline{0.917} & \textbf{37.66}    & \textbf{991.9 (4.67$\times$)}     & \textbf{4.411 (4.04$\times$)}    & \textbf{4.696 (3.86$\times$)}    \\
    \hline
    \end{tabular}%
    }
\end{table*}

\section{Additional Results}
\label{sec:add_results}

\subsection{Multi-Turn Image Editing}

\begin{figure*}[t]
    \centering
    \setlength{\tabcolsep}{0.5pt}
    \renewcommand{\arraystretch}{0.5}
    \begin{tabular}{ccccc@{\hspace{6pt}}ccccc}
    \raisebox{0.067\textwidth}[0pt][0pt]{\rotatebox[origin=c]{90}{\scriptsize Input}} &
    \multicolumn{4}{c}{\frame{\includegraphics[width=0.101\textwidth]{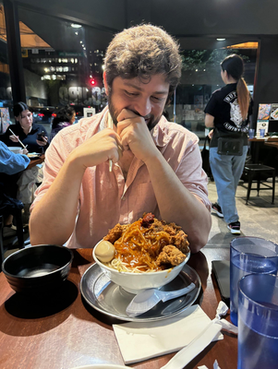}}} &
    \raisebox{0.067\textwidth}[0pt][0pt]{\rotatebox[origin=c]{90}{\scriptsize Input}} &
    \multicolumn{4}{c}{\frame{\includegraphics[width=0.134\textwidth]{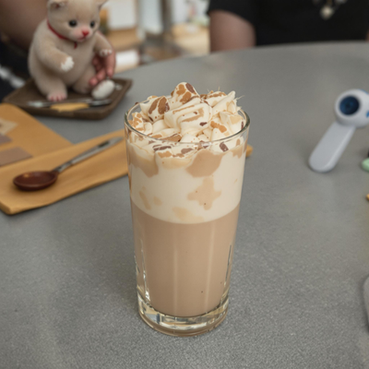}}} \\
     &
    \scriptsize Iter 5 &
    \scriptsize Iter 10 &
    \scriptsize Iter 15 &
    \scriptsize Iter 20 &
     &
    \scriptsize Iter 5 &
    \scriptsize Iter 10 &
    \scriptsize Iter 15 &
    \scriptsize Iter 20 \\[2pt]
    \raisebox{0.067\textwidth}[0pt][0pt]{\rotatebox[origin=c]{90}{\scriptsize Klein-9B~\cite{flux-2-2025}}} &
    \frame{\includegraphics[width=0.101\textwidth]{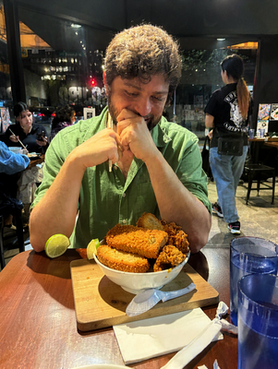}} &
    \frame{\includegraphics[width=0.101\textwidth]{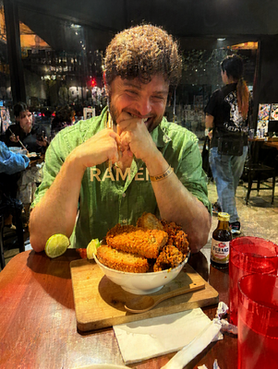}} &
    \frame{\includegraphics[width=0.101\textwidth]{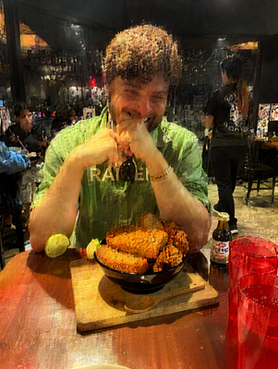}} &
    \frame{\includegraphics[width=0.101\textwidth]{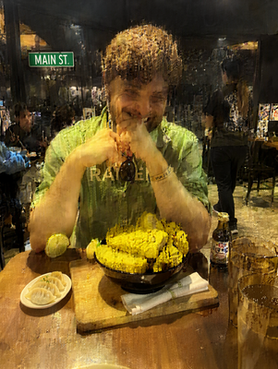}} &
    \raisebox{0.067\textwidth}[0pt][0pt]{\rotatebox[origin=c]{90}{\scriptsize Klein-9B~\cite{flux-2-2025}}} &
    \frame{\includegraphics[width=0.134\textwidth]{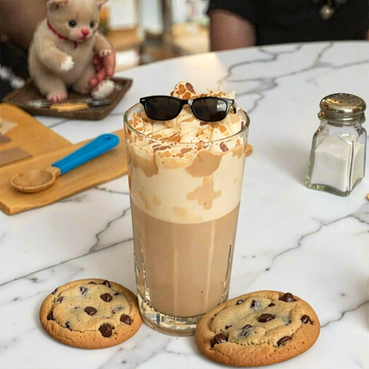}} &
    \frame{\includegraphics[width=0.134\textwidth]{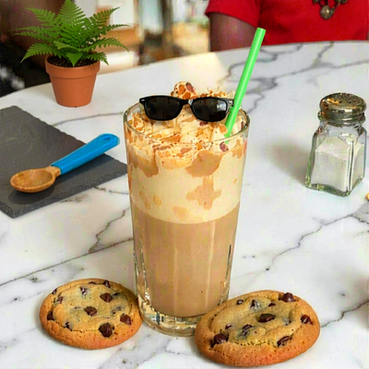}} &
    \frame{\includegraphics[width=0.134\textwidth]{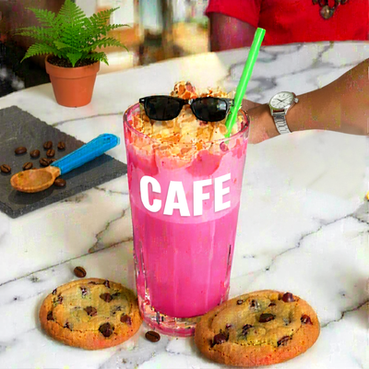}} &
    \frame{\includegraphics[width=0.134\textwidth]{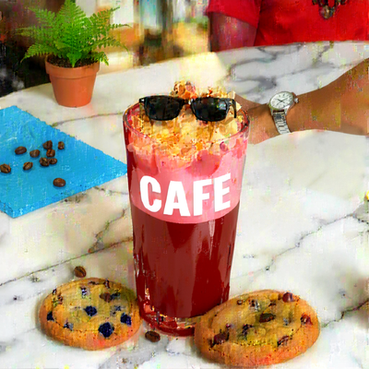}} \\
    \raisebox{0.067\textwidth}[0pt][0pt]{\rotatebox[origin=c]{90}{\scriptsize RegionE~\cite{chen2025regione}}} &
    \frame{\includegraphics[width=0.101\textwidth]{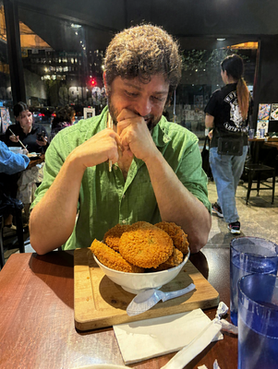}} &
    \frame{\includegraphics[width=0.101\textwidth]{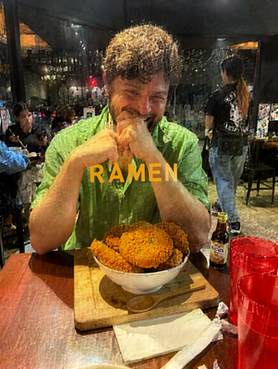}} &
    \frame{\includegraphics[width=0.101\textwidth]{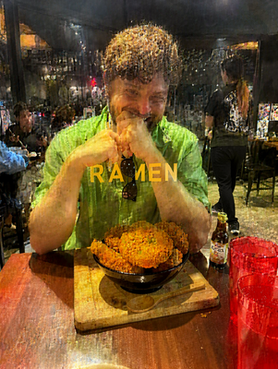}} &
    \frame{\includegraphics[width=0.101\textwidth]{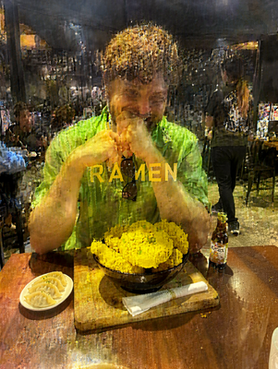}} &
    \raisebox{0.067\textwidth}[0pt][0pt]{\rotatebox[origin=c]{90}{\scriptsize RegionE~\cite{chen2025regione}}} &
    \frame{\includegraphics[width=0.134\textwidth]{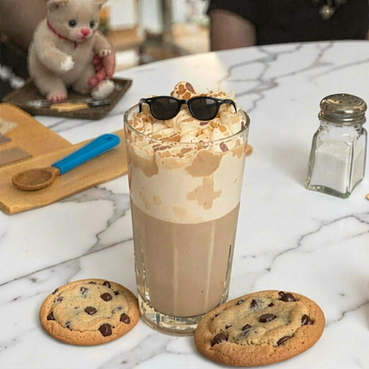}} &
    \frame{\includegraphics[width=0.134\textwidth]{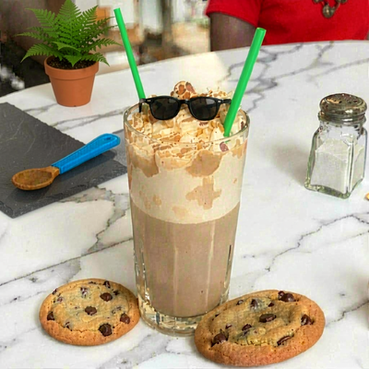}} &
    \frame{\includegraphics[width=0.134\textwidth]{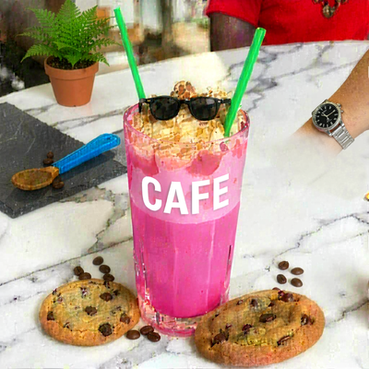}} &
    \frame{\includegraphics[width=0.134\textwidth]{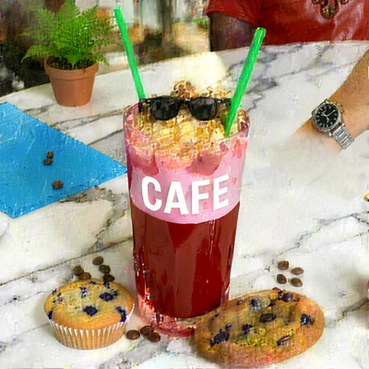}} \\
    \raisebox{0.067\textwidth}[0pt][0pt]{\rotatebox[origin=c]{90}{\scriptsize SpotEdit~\cite{qin2026spotedit}}} &
    \frame{\includegraphics[width=0.101\textwidth]{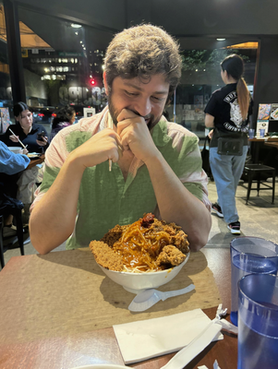}} &
    \frame{\includegraphics[width=0.101\textwidth]{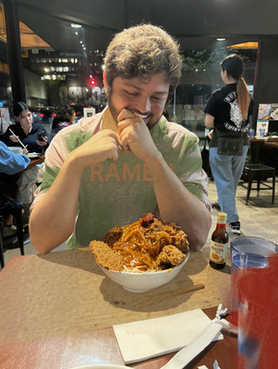}} &
    \frame{\includegraphics[width=0.101\textwidth]{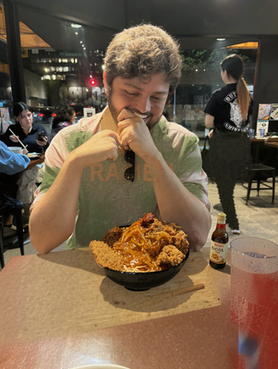}} &
    \frame{\includegraphics[width=0.101\textwidth]{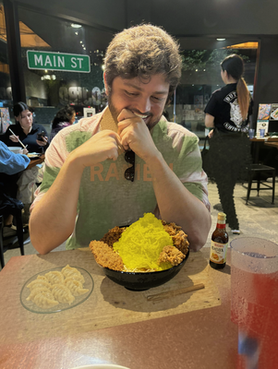}} &
    \raisebox{0.067\textwidth}[0pt][0pt]{\rotatebox[origin=c]{90}{\scriptsize SpotEdit~\cite{qin2026spotedit}}} &
    \frame{\includegraphics[width=0.134\textwidth]{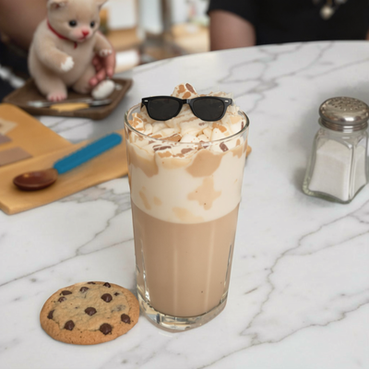}} &
    \frame{\includegraphics[width=0.134\textwidth]{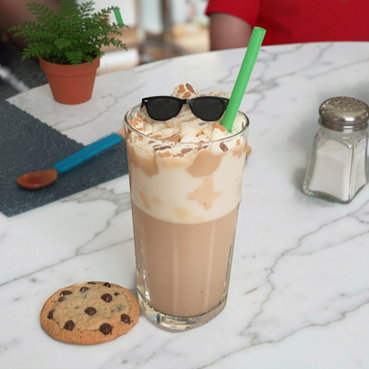}} &
    \frame{\includegraphics[width=0.134\textwidth]{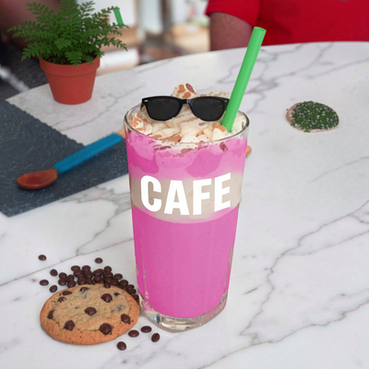}} &
    \frame{\includegraphics[width=0.134\textwidth]{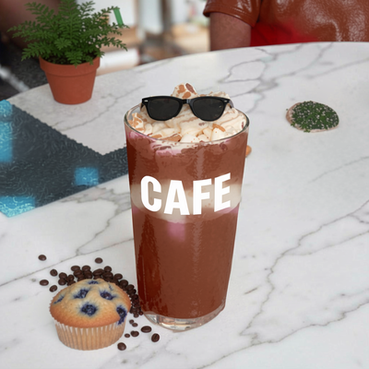}} \\
    \raisebox{0.067\textwidth}[0pt][0pt]{\rotatebox[origin=c]{90}{\scriptsize \method (Ours)}} &
    \frame{\includegraphics[width=0.101\textwidth]{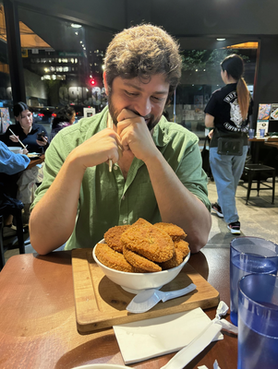}} &
    \frame{\includegraphics[width=0.101\textwidth]{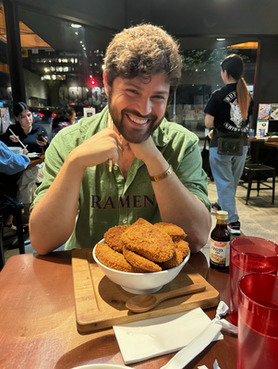}} &
    \frame{\includegraphics[width=0.101\textwidth]{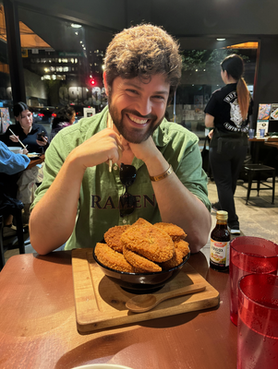}} &
    \frame{\includegraphics[width=0.101\textwidth]{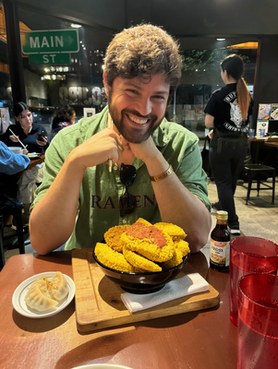}} &
    \raisebox{0.067\textwidth}[0pt][0pt]{\rotatebox[origin=c]{90}{\scriptsize \method (Ours)}} &
    \frame{\includegraphics[width=0.134\textwidth]{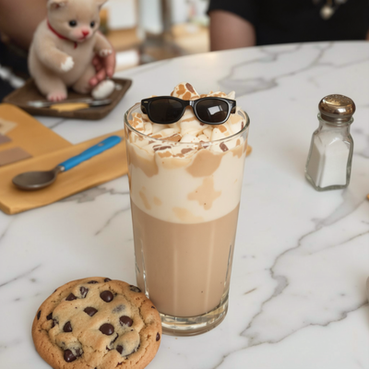}} &
    \frame{\includegraphics[width=0.134\textwidth]{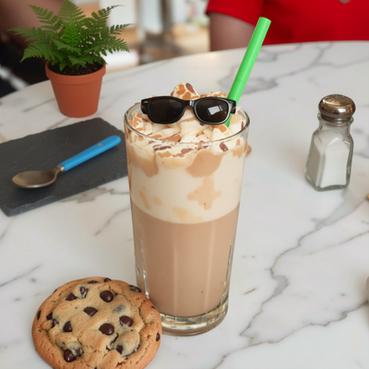}} &
    \frame{\includegraphics[width=0.134\textwidth]{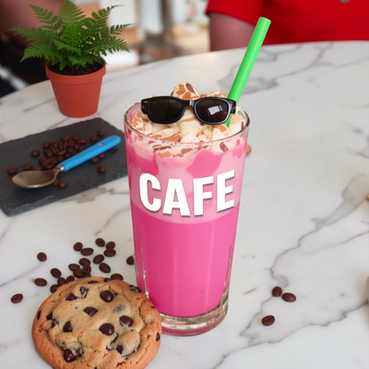}} &
    \frame{\includegraphics[width=0.134\textwidth]{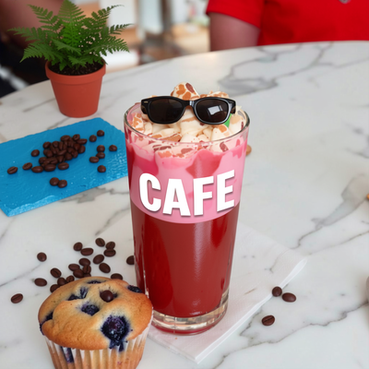}} \\
    \end{tabular}
    \caption{\textbf{Long multi-turn editing.} Two of the 10 sessions of 20 sequential local edits (each turn edits the previous result), shown after turns 5, 10, 15 and 20. Klein-9B and RegionE accumulate a color cast and texture artifacts over the whole image, SpotEdit gradually blurs and drifts, while ours keeps the unedited regions intact. The complete instructions of every session are in the project page.}
    \label{fig:multi_turn_qual}
\end{figure*}

\begin{figure*}[t]
    \centering
    \includegraphics[width=\linewidth]{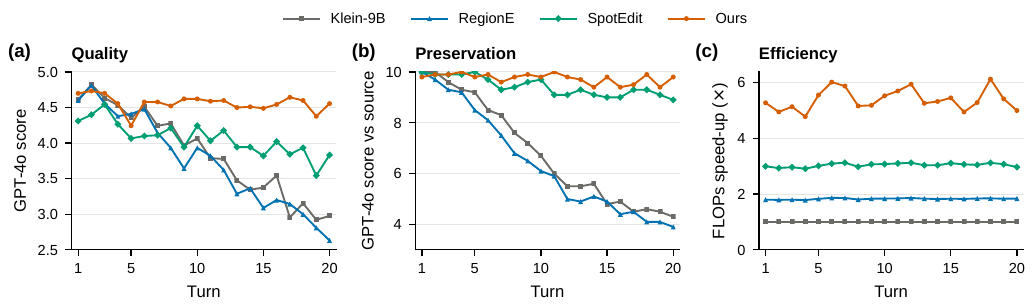}
    \caption{\textbf{Long multi-turn editing.} (a)~Quality (GPT-4o, ImgEdit-Bench protocol on the source, the current
    result and all instructions so far), (b)~preservation of the unedited regions against the source (GPT-4o) and
    (c)~DiT FLOPs speed-up per turn, over 20 sequential local edits on 10 images; each turn edits the previous
    result. Each point is the mean over the 10 sessions.}
    \label{fig:multi_turn_plots}
  \end{figure*}

To evaluate the multi-turn editing qualitatively and quantitatively, we select 10 images from Kontext-Bench~\cite{labs2025flux} and generate 20-turn editing prompts with Gemini-3.1-pro, covering diverse local editing types. 
All methods perform edits by taking the latent from the previous turns, avoiding degradation from VAE encoding and decoding.
Two of the multi-turn editing samples are visualized in Fig.~\ref{fig:multi_turn_qual}.
Base model~\cite{flux-2-2025} and RegionE~\cite{chen2025regione} regenerate every token in every turn, and the image quality deteriorates significantly after the 10th turn. 
SpotEdit~\cite{qin2026spotedit} maintains quality slightly better by keeping unedited tokens constant, but severe artifacts are produced and propagated through the 20 turns. 
\method precisely edits partial regions while keeping the rest intact, producing the highest image quality after 20 turns. 

Furthermore, the line plots in Fig.~\ref{fig:multi_turn_plots} show the quality, preservation, and efficiency metrics across each iteration.
The quality and preservation are scored by GPT-4o, which considers the initial input image, editing prompts, and the current edit.
\method consistently maintains high editing quality and preserves original content, while being the most efficient across all methods. 
The advantage of precise editing becomes larger with more edit turns, which is critical for content creation applications.

\subsection{Controllable Map-Guided Editing}
\label{sec:supp_map_guided}

\begin{figure*}[t]
    \centering
    \setlength{\tabcolsep}{0.5pt}
    \renewcommand{\arraystretch}{0.5}
    \begin{tabular}{ccccc@{\hspace{4pt}}cccc}
     &
    \parbox[b]{0.136\textwidth}{\centering\scriptsize ``Add a white egret bird.''} &
    \parbox[b]{0.136\textwidth}{\centering\scriptsize sky left map} &
    \parbox[b]{0.136\textwidth}{\centering\scriptsize lake center map} &
    \parbox[b]{0.136\textwidth}{\centering\scriptsize tree low map} &
    \parbox[b]{0.101\textwidth}{\centering\scriptsize ``Turn it into a color photo''} &
    \parbox[b]{0.101\textwidth}{\centering\scriptsize keep man map} &
    \parbox[b]{0.101\textwidth}{\centering\scriptsize keep both map} &
    \parbox[b]{0.101\textwidth}{\centering\scriptsize people only map} \\[2pt]
    \raisebox{2.85\normalbaselineskip}[0pt][0pt]{\rotatebox[origin=c]{90}{\scriptsize Input / maps}} &
    \frame{\includegraphics[height=0.136\textwidth]{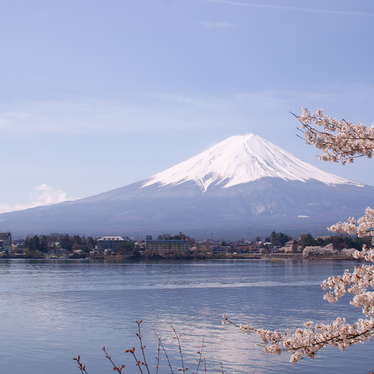}} &
    \frame{\includegraphics[height=0.136\textwidth]{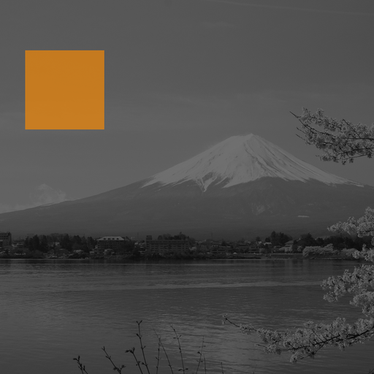}} &
    \frame{\includegraphics[height=0.136\textwidth]{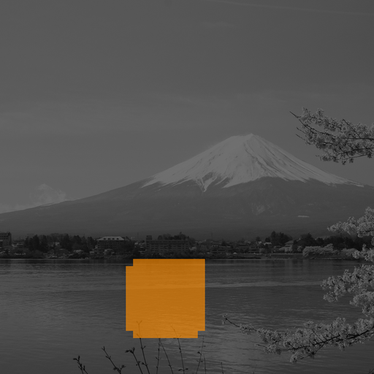}} &
    \frame{\includegraphics[height=0.136\textwidth]{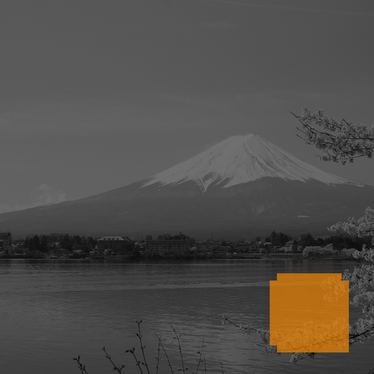}} &
    \frame{\includegraphics[height=0.136\textwidth]{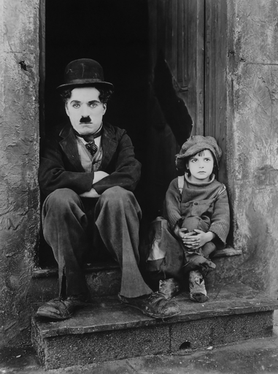}} &
    \frame{\includegraphics[height=0.136\textwidth]{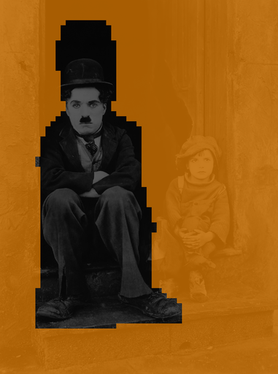}} &
    \frame{\includegraphics[height=0.136\textwidth]{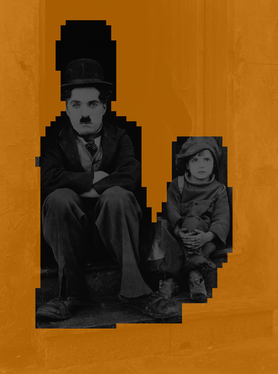}} &
    \frame{\includegraphics[height=0.136\textwidth]{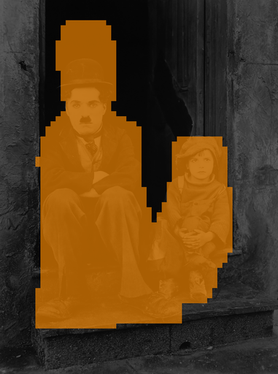}} \\
    \raisebox{2.85\normalbaselineskip}[0pt][0pt]{\rotatebox[origin=c]{90}{\scriptsize Klein + DD~\cite{levin2025differential}}} &
     &
    \frame{\includegraphics[height=0.136\textwidth]{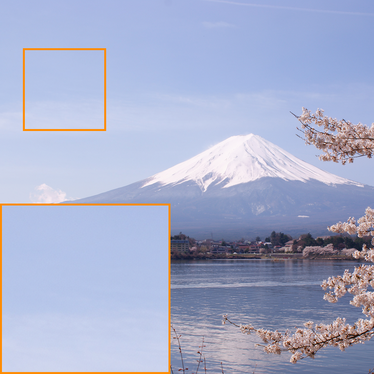}} &
    \frame{\includegraphics[height=0.136\textwidth]{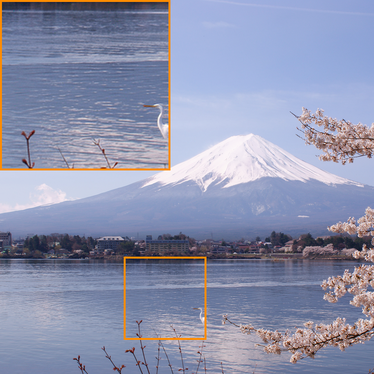}} &
    \frame{\includegraphics[height=0.136\textwidth]{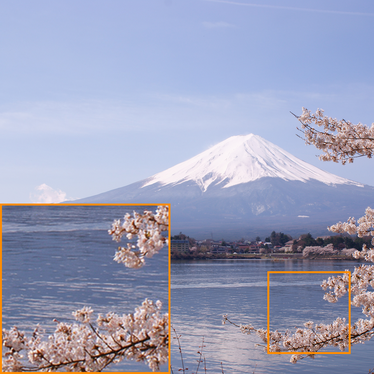}} &
     &
    \frame{\includegraphics[height=0.136\textwidth]{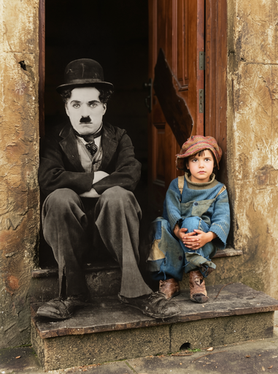}} &
    \frame{\includegraphics[height=0.136\textwidth]{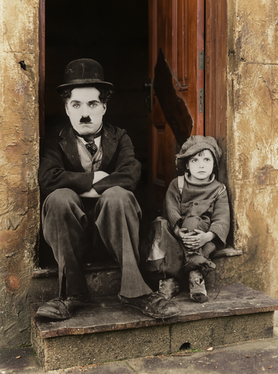}} &
    \frame{\includegraphics[height=0.136\textwidth]{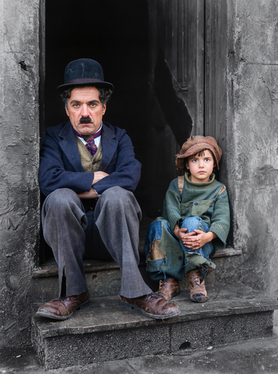}} \\
    \raisebox{2.85\normalbaselineskip}[0pt][0pt]{\rotatebox[origin=c]{90}{\scriptsize \method (Ours)}} &
     &
    \frame{\includegraphics[height=0.136\textwidth]{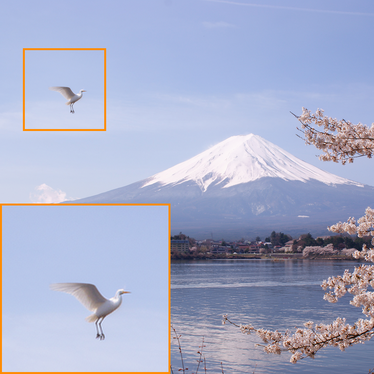}} &
    \frame{\includegraphics[height=0.136\textwidth]{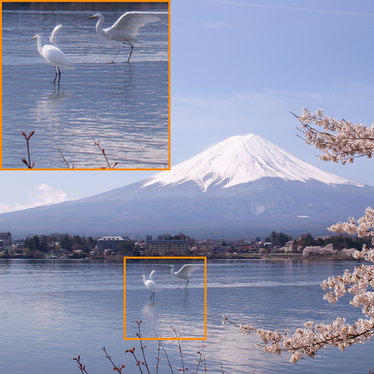}} &
    \frame{\includegraphics[height=0.136\textwidth]{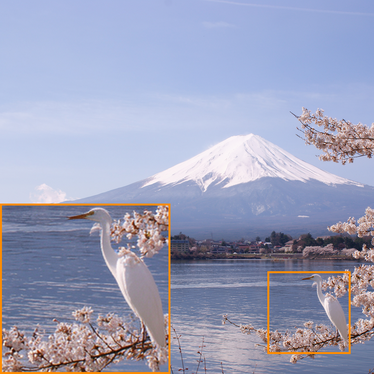}} &
     &
    \frame{\includegraphics[height=0.136\textwidth]{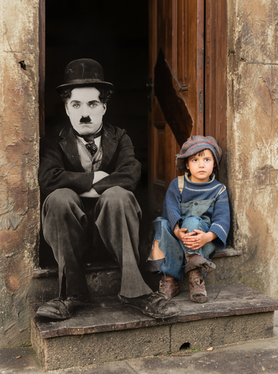}} &
    \frame{\includegraphics[height=0.136\textwidth]{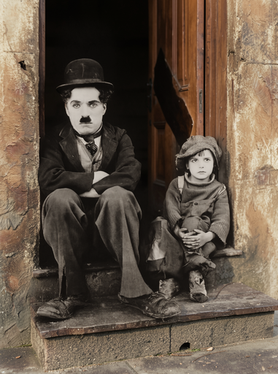}} &
    \frame{\includegraphics[height=0.136\textwidth]{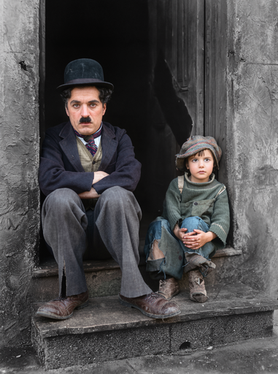}} \\
    \end{tabular}
    \caption{\textbf{User-drawn maps: ours vs.\ the base editor with Differential Diffusion~\cite{levin2025differential}.} Klein + DD runs Klein-9B with the same map, seed and noise as ours: tokens outside the map are held at the noised input at every step and pasted back. Left: square maps in the sky, on the lake and on a branch; the insets enlarge the map region (orange box). Klein + DD leaves the boxes nearly unchanged, ours inserts the egret where the map is. Right: maps that keep the people unchanged, or edit only them.}
    \label{fig:control_supp}
\end{figure*}

We provide additional map-guided editing results in Fig.~\ref{fig:control_supp}, and compare with the baseline. 
By integrating Differential Diffusion~\cite{levin2025differential} techniques into the base model~\cite{flux-2-2025}, the baseline iteratively denoises the mask region and replaces regions outside the mask with renoised input tokens, ensuring preservation.  
Given the same image, prompt, and seed, the baseline fails to add the white egret bird in the specified map region (Fig.~\ref{fig:control_supp}, left). 
\method successfully follows the map and inserts the egret birds, producing plausible interactions in the specified region: flying in the sky, water reflection, resting on trees.
Besides, changing edit mask values makes the model edit the image without touching specified regions
(Fig.~\ref{fig:control_supp}, right). This is especially important for cases where users want to preserve structure and identity (e.g., human photos), and can be integrated with multi-turn editing to improve quality and controllability.

\subsection{Sparse Video Editing}

\begin{figure*}[t]
    \centering
    \setlength{\tabcolsep}{0.5pt}
    \renewcommand{\arraystretch}{0.5}
    \begin{tabular}{ccccc@{\hspace{2pt}}ccccc}
    \raisebox{1.3\normalbaselineskip}[0pt][0pt]{\rotatebox[origin=c]{90}{\tiny Input}} &
    \frame{\includegraphics[width=0.118\textwidth]{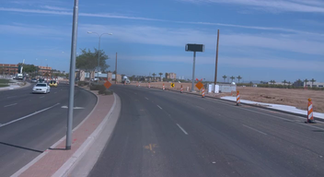}} &
    \frame{\includegraphics[width=0.118\textwidth]{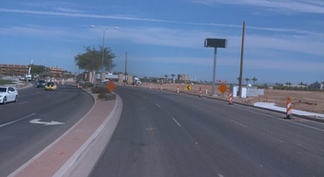}} &
    \frame{\includegraphics[width=0.118\textwidth]{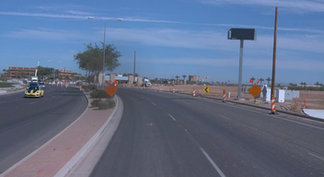}} &
    \frame{\includegraphics[width=0.118\textwidth]{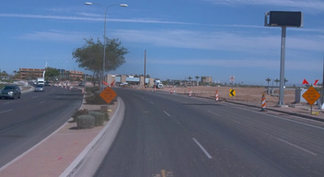}} &
     &
     &
     &
     &
     \\

    \multicolumn{10}{c}{\small ``Add a police car with flashing lights driving forward in the middle lane away from the camera.''} \\[2pt]
    \raisebox{1.3\normalbaselineskip}[0pt][0pt]{\rotatebox[origin=c]{90}{\tiny Ours edit}} &
    \frame{\includegraphics[width=0.118\textwidth]{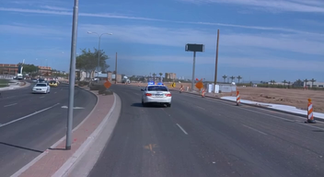}} &
    \frame{\includegraphics[width=0.118\textwidth]{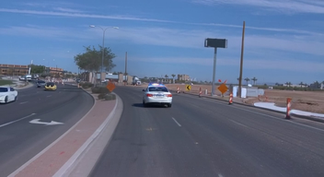}} &
    \frame{\includegraphics[width=0.118\textwidth]{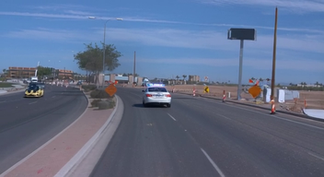}} &
    \frame{\includegraphics[width=0.118\textwidth]{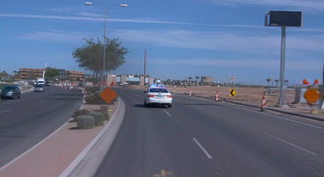}} &
    \raisebox{1.3\normalbaselineskip}[0pt][0pt]{\rotatebox[origin=c]{90}{\tiny Ours map}} &
    \frame{\includegraphics[width=0.118\textwidth]{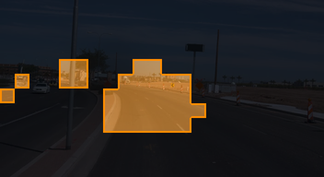}} &
    \frame{\includegraphics[width=0.118\textwidth]{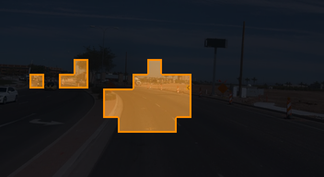}} &
    \frame{\includegraphics[width=0.118\textwidth]{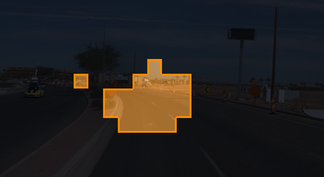}} &
    \frame{\includegraphics[width=0.118\textwidth]{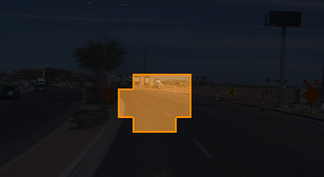}} \\

    \multicolumn{10}{c}{\small ``Make the road surface wet like after rain, with puddles reflecting the sky.''} \\[2pt]
    \raisebox{1.3\normalbaselineskip}[0pt][0pt]{\rotatebox[origin=c]{90}{\tiny Ours edit}} &
    \frame{\includegraphics[width=0.118\textwidth]{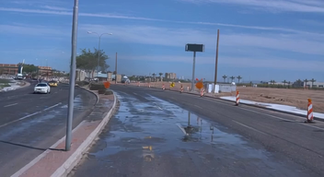}} &
    \frame{\includegraphics[width=0.118\textwidth]{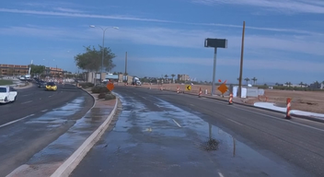}} &
    \frame{\includegraphics[width=0.118\textwidth]{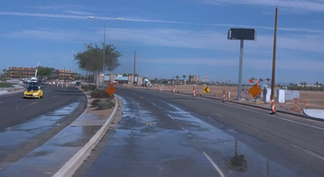}} &
    \frame{\includegraphics[width=0.118\textwidth]{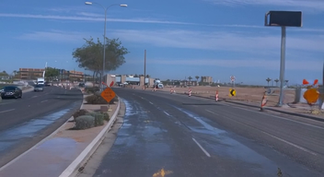}} &
    \raisebox{1.3\normalbaselineskip}[0pt][0pt]{\rotatebox[origin=c]{90}{\tiny Ours map}} &
    \frame{\includegraphics[width=0.118\textwidth]{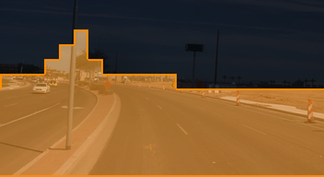}} &
    \frame{\includegraphics[width=0.118\textwidth]{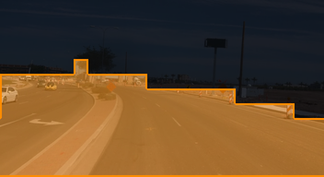}} &
    \frame{\includegraphics[width=0.118\textwidth]{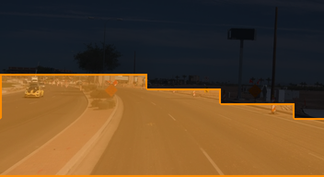}} &
    \frame{\includegraphics[width=0.118\textwidth]{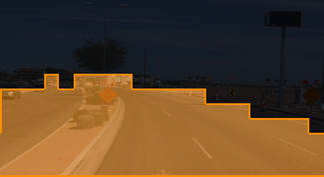}} \\

    \multicolumn{10}{c}{\small ``Change the sky to an evening sky at sunset.''} \\[2pt]
    \raisebox{1.3\normalbaselineskip}[0pt][0pt]{\rotatebox[origin=c]{90}{\tiny Ours edit}} &
    \frame{\includegraphics[width=0.118\textwidth]{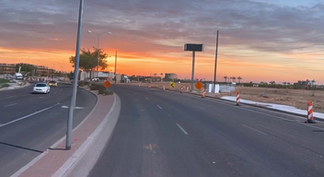}} &
    \frame{\includegraphics[width=0.118\textwidth]{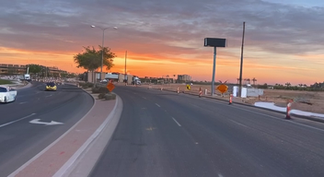}} &
    \frame{\includegraphics[width=0.118\textwidth]{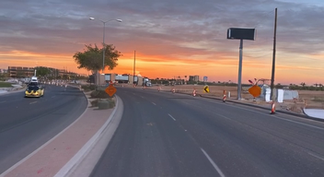}} &
    \frame{\includegraphics[width=0.118\textwidth]{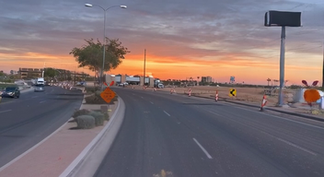}} &
    \raisebox{1.3\normalbaselineskip}[0pt][0pt]{\rotatebox[origin=c]{90}{\tiny Ours map}} &
    \frame{\includegraphics[width=0.118\textwidth]{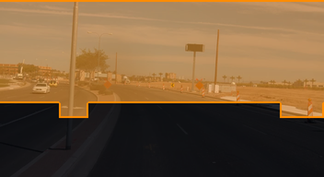}} &
    \frame{\includegraphics[width=0.118\textwidth]{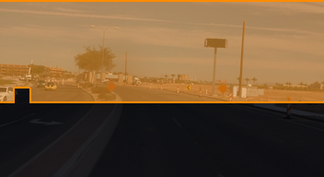}} &
    \frame{\includegraphics[width=0.118\textwidth]{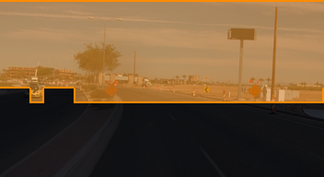}} &
    \frame{\includegraphics[width=0.118\textwidth]{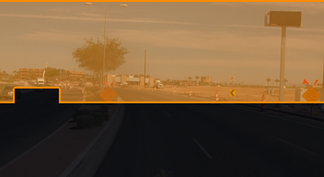}} \\
    \end{tabular}
    \caption{\textbf{Video editing on a driving clip.} Our EditAnything pipeline on one Waymo clip, frames 0, 12, 24 and 36 of 73. Top: input. Below, for three prompts (an insertion, a surface change, a sky change): our edit (left) and our predicted edit map (orange, right).}
    \label{fig:video_supp}
\end{figure*}

In Fig.~\ref{fig:video_supp}, we provide more qualitative results of sparse video editing. 
Given the same driving video from the Waymo Open Dataset~\cite{sun2020scalability}, \method predicts edit maps and edits accordingly, producing diverse results of dynamic car insertion, road condition, and sky lighting editing. 
With the sparse edit map, our method is faster than the base model~\cite{dosanjos2026editanything} by more than 2 times.
As a result, \method can be used for simulating diverse driving scenarios of autonomous vehicles. 

\subsection{Quantitative Evaluation}

\begin{table*}[t]
    \centering\setlength{\tabcolsep}{3pt}
    \setlength{\aboverulesep}{0pt}\setlength{\belowrulesep}{0pt}\setlength{\extrarowheight}{1pt}
    \caption{
        \textbf{Quantitative comparison.} Base model: Kontext~\cite{labs2025flux}. Best in \textbf{bold}, second best \underline{underlined}.
    }
    \label{tab:quant_kontext}
    \resizebox{1.0\linewidth}{!}{%
    \begin{tabular}{l|ccccccc|ccccccccc}
    \hline
    \multirow{3}{*}{Method} & \multicolumn{7}{c|}{ImgEdit-Bench~\cite{ye2026imgedit}} & \multicolumn{9}{c}{Kontext-Bench~\cite{labs2025flux}} \\
     & \multicolumn{1}{c}{Quality} & \multicolumn{2}{c}{Preservation} & \multicolumn{4}{c|}{Efficiency (DiT)} & \multicolumn{3}{c}{Quality} & \multicolumn{2}{c}{Preservation} & \multicolumn{4}{c}{Efficiency (DiT)} \\
    \cmidrule(lr){2-2}\cmidrule(lr){3-4}\cmidrule(lr){5-8}\cmidrule(lr){9-11}\cmidrule(lr){12-13}\cmidrule(lr){14-17}
     & GPT-4o$\uparrow$ & Unedited (\%)$\uparrow$ & PSNR$\uparrow$ & Time (s)$\downarrow$ & TFLOPs$\downarrow$ & Speed-up$\uparrow$ & GM$\uparrow$ & SC$\uparrow$ & PQ$\uparrow$ & O$\uparrow$ & Unedited (\%)$\uparrow$ & PSNR$\uparrow$ & Time (s)$\downarrow$ & TFLOPs$\downarrow$ & Speed-up$\uparrow$ & GM$\uparrow$ \\
    \hline
    Kontext~\cite{labs2025flux}      & \underline{4.012} & 54.55 & 30.34 & 17.83 & 4630.7 & 1.000$\times$ & 1.000$\times$ & \underline{7.035} & 6.556 & \underline{5.970} & 69.35 & 33.18 & 17.84 & 4611.1 & 1.000$\times$ & 1.000$\times$ \\
    RegionE~\cite{chen2025regione}   & 3.971 & 54.63 & 30.29 & \underline{6.985} & \underline{1675.0} & \underline{2.765$\times$} & \underline{2.772$\times$} & \textbf{7.070} & 6.461 & 5.949 & 69.26 & 33.23 & \underline{6.827} & \underline{1621.0} & \underline{2.845$\times$} & \underline{2.850$\times$} \\
    SpotEdit~\cite{qin2026spotedit}  & 3.964 & \textbf{55.95} & \textbf{32.06} & 10.78 & 2091.7 & 2.214$\times$ & 2.374$\times$ & 6.912 & \underline{6.564} & 5.924 & \underline{70.23} & \textbf{35.18} & 9.808 & 1767.9 & 2.608$\times$ & 2.722$\times$ \\
    Ours                             & \textbf{4.013} & \underline{54.82} & \underline{31.09} & \textbf{6.752} & \textbf{1638.1} & \textbf{2.827$\times$} & \textbf{3.488$\times$} & 7.027 & \textbf{6.578} & \textbf{6.042} & \textbf{71.12} & \underline{34.57} & \textbf{5.048} & \textbf{1174.0} & \textbf{3.928$\times$} & \textbf{5.067$\times$} \\
    \hline
    \end{tabular}%
    }
\end{table*}

We provide additional quantitative results in 
Tab.~\ref{tab:quant_kontext}, where all methods are built on top of the 28-step image editing model~\cite{labs2025flux}. 
\method keeps the editing quality of the base model (GPT-4o, O) and achieves the second-best preservation (PSNR), while being consistently more efficient than all baselines (lowest Time, TFLOPs, highest speed-ups).
SpotEdit~\cite{qin2026spotedit} preserves slightly more pixels at a lower editing quality, and on the MagicBrush edits that every method completes successfully, \method achieves the best PSNR (Tab.~\ref{tab:pres_magicbrush}). 

\section{Implementation Details}
\label{sec:impl_detail}

\klein is FLUX.2 [klein] 9B~\cite{flux-2-2025}, the 9-billion-parameter, 4-step distilled editor of the FLUX.2 family, and \kontext is FLUX.1 Kontext [dev]~\cite{labs2025flux}, a 28-step editor.

\subsection{Edit Map Labels}
\label{sec:supp_labels}

All three label rules follow the recipe of Sec.~\ref{sec:labels}: the base model edits the input once with the edit instruction and once with the no-op instruction ``Keep the image exactly the same. Do not change anything.'', with the same noise, and a token is labeled as edited when the edit changes it by more than the no-op run does.
The rules differ in how they measure the change and in the gates that remove spurious changes.
All labels are binary.

\paragraph{\klein.}
For each token, we measure the latent distance between the edited output and the input, and the same distance for the no-op output.
The no-op distance, spatially smoothed, sets a per-token tolerance, and tokens whose edit distance exceeds it form the initial label.
The latent difference is noisy, so two gates keep the dominant edit region and filter out the label noise.
The color gate keeps a token only when the decoded color change exceeds a tolerance set by the color change of the no-op run.
The early gate keeps a token only when it also lies in the changed region of the first step's estimate of the final image.
A global guard skips the gates when the median color change over the image exceeds a threshold, as for a global edit, and keeps the ungated label.

\paragraph{\kontext.}
The rule follows the \klein rule, with the color gate measured on color differences and an additional color support that adds tokens with a clear color change but a small latent change.
The early gate uses the estimate of the final image at step 6 of 28.

\paragraph{\editanything.}
For video, we compare the edited output directly with the no-op output instead of with the input.
A token is labeled as edited when either its latent distance or its color distance to the no-op output exceeds a threshold, and a closing of one token fills small holes in the label.

\subsection{Video Model}
\label{sec:supp_video}

\editanything~\cite{dosanjos2026editanything} is built on \ltx~\cite{hacohen2026ltx}, which is an 8-step model, and its DiT differs from the image models in two ways.
The text enters through cross-attention instead of the token sequence, so self-attention runs over the output and reference tokens, and an audio stream runs alongside the video tokens.
The \ltx latent is also already coarse: a 73-frame $704 \times 384$ video becomes $10 \times 12 \times 22$ latent tokens.
We therefore run the video map predictor at full resolution, without pooling the noise and the reference, and keep the full reference in the video sparse editor instead of the mixed-resolution reference.
The reference cache is computed at the first step, as for \klein.

\subsection{Sparse Editor Training}
\label{sec:supp_sparse}

\paragraph{Active tokens.}
For each training sample, the number of active tokens is $r$ times the number of tokens in the label, with $r \sim \mathcal{U}[0.5, 1.5]$.
When $r \le 1$, the active set is a spatially coherent part of the label, chosen by smooth random noise.
When $r > 1$, it is the whole label together with tokens scattered uniformly outside it.
With probability $0.02$, all tokens are active, so the student also matches the teacher on the dense input.

\paragraph{Training setup.}
Tab.~\ref{tab:impl} lists the training data, steps, batch size and learning rate of the map predictor and the sparse editor for each base model.
For video, we first train both modules on \vidClipsFirst Ditto~\cite{bai2026scaling} clips with insertion instructions.
These clips are nearly static and cover only insertions, so we then fine-tune both modules on \vidClipsFine new clips with insertion and replacement instructions: \vidClipsPool each from nearly static Ditto clips, Ditto clips with calm camera motion, Ditto clips with strong camera motion, and front-camera driving clips of the Waymo Open Dataset~\cite{sun2020scalability}.
The fine-tuning draws from both sets, and the labels of both follow the \editanything rule (Sec.~\ref{sec:supp_labels}).

\subsection{Evaluation Metrics}
\label{sec:supp_metrics}

\paragraph{Quality Evaluation Metrics.}
For ImgEdit-Bench~\cite{ye2026imgedit}, we use 520 local editing samples across diverse tasks: add, remove, replace, adjust, action, compose, and background.
We follow official evaluation and use GPT-4o~\cite{hurst2024gpt} to evaluate editing quality, and the score is between 1 and 5.
For Kontext-Bench~\cite{labs2025flux}, we use 508 local and text editing samples.
We follow~\cite{ku2024viescore, chen2025regione} and use GPT-4o~\cite{hurst2024gpt} to evaluate 
(1) semantic consistency (SC): whether the edit does what was asked, without changing other things, 
(2) perceptual quality (PQ): how good the edited image looks on its own, and
(3) overall (O): $\sqrt{\text{SC}\cdot\text{PQ}}$ per edit, the geometric mean of the two scores. 
For video editing, we use the Ditto~\cite{bai2026scaling} dataset and use a VLM to produce editing prompts, following the convention of the base model~\cite{dosanjos2026editanything}.
We adopt the same quality evaluation with~\cite{ye2026imgedit} and adapt the prompt for videos.

\paragraph{Preservation Evaluation Metrics.}
ImgEdit-Bench~\cite{ye2026imgedit} and Kontext-Bench~\cite{labs2025flux} provide no edit masks, so we estimate the edited region of each result from the result itself.
We take the per-pixel mean absolute RGB difference between the result and the input, smooth it with a Gaussian of $\sigma = 2$ pixels, and mark the pixels above $\max(8, 0.25\,d_{99.9})$ as edited, where $d_{99.9}$ is the 99.9th percentile of the smoothed difference.
The mask is then dilated by 32 pixels and its holes are filled.
Unedited (\%) is the share of the image outside this mask, and PSNR compares the result with the input over the same pixels.
Because the mask is estimated per method, a method that edits less obtains a larger unedited region, so these metrics are read together with the editing quality.
For a comparison on the same pixels for every method, we evaluate preservation outside the human-annotated masks of MagicBrush (Tab.~\ref{tab:quant_magicbrush} and Tab.~\ref{tab:pres_magicbrush}).
Note that \method copies the tokens outside the edit map from the input latent, so these tokens are exact in latent space, and the remaining pixel differences outside the map come from VAE encoding and decoding.

\begin{table}[t]
    \centering\setlength{\tabcolsep}{3pt}
    \caption{
        \textbf{Training setup} of the map predictor and the sparse editor for each base model, at the checkpoint used in the paper. Images: training images (videos for EditAnything); Instructions: distinct (image, instruction) pairs; Labels: labeled edits, one per image, instruction, resolution and noise sample. The sparse editor leaves out empty labels, and the video map predictor uses only the edits judged successful by a VLM. Steps: optimizer steps, summed over the training stages; Batch: samples per step, one per GPU with gradient accumulation; LR: learning rate of the first stage. 
        All modules: LoRA rank 64, AdamW with linear warmup and cosine decay, NVIDIA RTX PRO 6000 GPUs * 4.
    }
    \label{tab:impl}
    \resizebox{1.0\linewidth}{!}{%
    \begin{tabular}{ll|rrr|rrc}
    \hline
    Base model & Module & Images & Instructions & Labels & Steps & Batch & LR \\
    \hline
    \multirow{2}{*}{Klein-9B} & Map predictor & 108{,}713 & 306{,}139 & 564{,}579 & 62{,}000 & 12 & $10^{-4}$ \\
     & Sparse editor & 108{,}708 & 304{,}198 & 557{,}170 & 20{,}000 & 12 & $10^{-4}$ \\
    \hline
    \multirow{2}{*}{Kontext} & Map predictor & 33{,}676 & 78{,}800 & 139{,}315 & 22{,}000 & 12 & $10^{-4}$ \\
     & Sparse editor & 33{,}676 & 78{,}800 & 139{,}315 & 5{,}000 & 4 & $10^{-4}$ \\
    \hline
    \multirow{2}{*}{EditAnything} & Map predictor & 3{,}959 & 10{,}261 & 17{,}024 & 4{,}700 & 12 & $10^{-4}$ \\
     & Sparse editor & 4{,}200 & 16{,}670 & 33{,}206 & 4{,}750 & 6 & $10^{-4}$ \\
    \hline
    \end{tabular}%
    }
\end{table}

\section{Failure Cases and Future Work}
\label{sec:future}

\paragraph{Global edits.}
The speed-up of \method follows the size of the edit map, so the efficiency gain is smallest for global edits.
For a style transfer or a change of the whole scene, the map covers nearly all tokens.
The remaining gain then comes from the reference cache and the mixed-resolution reference (Sec.~\ref{sec:sparse}) instead of from sparsity, while the map predictor adds one forward pass.
On the image benchmarks, the quality of edits with near-full maps stays close to that of the base model.

\paragraph{Failures of the base model.}
The edit maps are labeled from the base model's own edits, and the sparse editor is distilled from the base model.
\method therefore inherits the base model's failures: when the base model edits the wrong object or ignores part of the instruction, the label marks the region it actually changed, and \method learns to reproduce that edit rather than correct it.
Filtering the labels by edit success can remove such edits from training.
On the other hand, the same property keeps the recipe free of annotation, so it applies unchanged to a stronger base model.

\paragraph{Future work.}
A binary map either regenerates a token at every step or copies it.
A graded map could give each token its own number of denoising steps, so that tokens which an edit changes only slightly also save compute, including in global edits.
Our video model is trained on a few thousand clips of insertions and replacements (Tab.~\ref{tab:impl}); larger and more dynamic video data, longer videos and more edit types would extend sparse video editing, for example to simulate driving scenarios.
Finally, autoregressive video models generate a video chunk by chunk for streaming; regenerating only the edited tokens of each chunk could bring such models closer to real-time video editing.

\end{document}